\documentclass{article}
\usepackage{iclr2027_conference,times}

\usepackage{amsmath,amsfonts,bm}

\def\eqref#1{equation~\ref{#1}}

\def\1{\bm{1}}

\DeclareMathAlphabet{\mathsfit}{\encodingdefault}{\sfdefault}{m}{sl}
\SetMathAlphabet{\mathsfit}{bold}{\encodingdefault}{\sfdefault}{bx}{n}

\DeclareMathOperator*{\argmax}{arg\,max}

\usepackage{hyperref}
\usepackage{url}
\usepackage{graphicx}
\usepackage{longtable}
\usepackage{booktabs}
\usepackage{amsmath,amssymb}
\usepackage{xcolor}
\hypersetup{hidelinks}

\title{{Generalization Beyond Coding:\\ An Empirical Comparison of Coding Agents and Purpose-Built Agents}}
\author{Jiacheng Sang$^{1}$ \hspace{2em} Shicheng Liu$^{2}$ \hspace{2em} Marquita Ellis$^{3}$ \hspace{2em} Monica S. Lam$^{2}$ \\
$^{1}$Duke University \\
$^{2}$Stanford University \\
$^{3}$IBM Research
}
\iclrfinalcopy %

\begin{document}
\maketitle
\lhead{Preprint} %
\begingroup\renewcommand\thefootnote{}\footnotetext{\raggedright\texttt{jiacheng.sang@duke.edu}, \texttt{sliu22@stanford.edu}, \texttt{lam@cs.stanford.edu}, \texttt{m.ellis@ibm.com}}\endgroup %

\begin{abstract}

Recent advances in large language models (LLMs) have enabled both general-purpose coding agents and highly specialized, purpose-built agents to tackle complex real-world tasks. This raises a key question: Are coding agents now advanced enough to render bespoke engineering obsolete, or do specialized agents still offer essential advantages? To address this, we introduce an AI-assisted procedure that systematically identifies, verifies, and standardizes state-of-the-art purpose-built agents, enabling rigorous, apples-to-apples comparison. Using this methodology, we present the first controlled evaluation of Codex—a frontier general-purpose coding agent—against specialized agents across 20 non-coding benchmarks in areas such as finance, clinical reasoning, data analysis, information retrieval, and scientific research. By holding the underlying language model and evaluation protocols constant, we find that Codex significantly outperforms purpose-built agents on 5 benchmarks, shows no statistically significant difference on 12, and significantly underperforms on only 3. To assess whether these findings generalize beyond Codex, we repeat the comparison with Claude Code on 9  benchmarks and observe a similar overall pattern. These findings reveal that many previously assumed benefits of bespoke engineering diminish under controlled conditions, and that in some cases, added system complexity can hinder performance compared to the end-to-end approach of general-purpose coding agents. However, specialized agents remain valuable for tasks requiring tailored tools or highly precise, verifiable procedures. Our work provides new empirical insights and an AI-assisted, reproducible framework for benchmarking and comparing AI agents across diverse domains.

\end{abstract}

\section{Introduction}
\label{sec:intro}

Solving a non-coding task with an LLM now involves an engineering choice: build a purpose-built
agent, or hand the task to an existing coding agent. The open problem is to know when a
purpose-built agent's extra structure improves performance enough to justify the effort of
building it, and when a general-purpose coding agent already suffices.

Purpose-built agents constructed atop Large Language Models (LLMs) have recently achieved remarkable success across a wide range of complex applications. Typically structured as modular pipelines, these agents decompose challenging workflows into sequential stages — such as retrieval, intermediate reasoning, planning, and verification — each powered by carefully designed LLM calls. This design paradigm leverages the adaptability and power of LLMs while preserving modularity: system builders can pinpoint and iteratively improve individual steps, target specific sources of error, and gain interpretability through transparent, stage-wise execution. As a result, LLM-based purpose-built agents have become the foundation for advanced solutions in domains from scientific literature review to complex decision support and data transformation~\citep{pan2026measuringagentsproduction}.

Meanwhile, general-purpose coding agents have matured. Agents such as Codex from OpenAI,
SWE-agent~\citep{yang2024sweagentagentcomputerinterfacesenable}, and OpenHands~\citep{wang2025openhandsopenplatformai} solve tasks by editing files and running
code in a workspace, and they are evaluated mainly on software engineering benchmarks such as
SWE-bench~\citep{jimenez2024swebenchlanguagemodelsresolve} and Terminal-Bench~\citep{merrill2026terminalbenchbenchmarkingagentshard}.
Writing and running code is also a general way to reason and act: programs can carry out the computation in math and
financial questions~\citep{gao2023palprogramaidedlanguagemodels,chen2023programthoughtspromptingdisentangling}, and executable code actions let an agent use tools more flexibly
than fixed action formats~\citep{wang2024executablecodeactionselicit}. A coding agent might therefore handle many non-coding tasks without
a task-specific pipeline.

This landscape raises a central question for both research and practice: \textit{How do these two paradigms compare when applied to difficult, real-world problems outside the domain of code?}
To address this, we focus on the following research questions:

\textbf{RQ1: Rigorous Comparative Evaluation.}
    How can we systematically and reproducibly evaluate these paradigms, ensuring fair comparison across heterogeneous tasks, consistent metrics, and auditable baselines, and how does a state-of-the-art coding agent such as Codex perform across a broad suite of non-coding benchmarks compared to purpose-built agents (Sections~\ref{sec:rigor} and~\ref{sec:main-results})?

\textbf{RQ2: Strengths of Purpose-Built Agents.}
    What are the distinctive strengths of purpose-built agents when applied to non-coding tasks, and do these strengths transfer to a general-purpose coding agent (Section~\ref{sec:analysis})?

\textbf{RQ3: Strengths of Coding Agents.}
    What are the distinctive strengths of coding agents when applied to non-coding tasks without task-specific engineering (Section~\ref{sec:codex-mechanisms})?

\begin{figure}[t]
  \centering
  \includegraphics[width=0.95\textwidth]{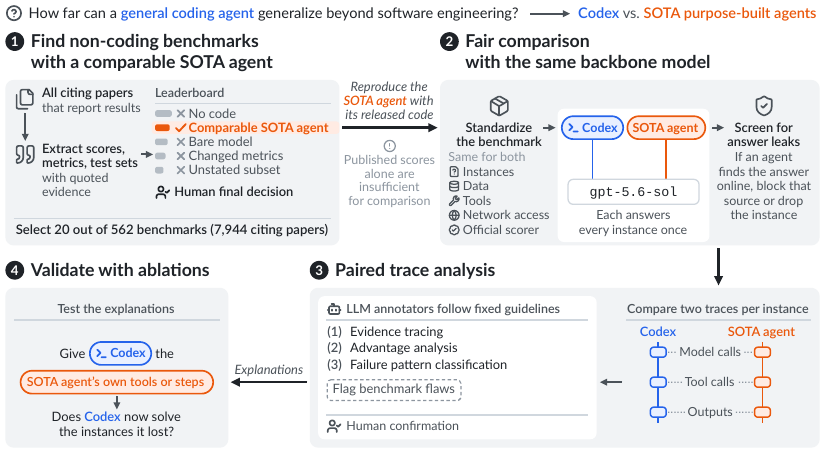}
  \caption{We compare a general coding agent Codex, with the comparable SOTA agent for each non-coding benchmark.
  (1)~Scores from the literature form a leaderboard, from which we select the strongest purpose-built agent with public code and a replaceable backbone.
  (2)~A published score is only a guide, so we re-run the SOTA agent using its released code alongside Codex on the same standardized task and backbone.
  (3)~LLM annotators compare the agents' traces for each instance to explain the differences, and a human confirms the labels.
  (4)~Ablations test these explanations, for example by giving Codex the SOTA agent's own tools or steps.}
  \label{fig:roadmap}
\end{figure}

This paper makes the following contributions:

\textbf{A reproducible, AI-assisted meta-analysis pipeline} that enables systematic comparison by (1) Identifying, for each benchmark, the comparable state-of-the-art (SOTA) purpose-built agent, that is, the highest-scoring published agent whose released code we can re-run with another backbone model on the benchmark's own instances, and verifying its reported results; (2)  Translating heterogeneous benchmark protocols into unified, executable tasks, carefully aligning evaluation data, metrics, and model configurations; and (3) Implementing both agent paradigms on a shared execution backbone, and capturing detailed execution traces to enable in-depth analysis of agent behaviors, decision processes, and outcomes (Figure~\ref{fig:roadmap}).

\textbf{An empirical comparison of Codex with comparable SOTA purpose-built agents on 20 non-coding benchmarks.} We select 20 challenging benchmarks from 562 public ones, spanning \mbox{areas} such as finance, clinical reasoning, data analysis, information retrieval, and scientific research. Their 17 purpose-built agents span a broad range of designs, from fixed pipelines to model-driven tool loops and multi-agent systems (Table~\ref{tab:harness-main}). On each benchmark, we compare Codex with \texttt{gpt-5.6-sol} against the comparable SOTA purpose-built agent, scoring both with the benchmark's own metric: first against the agent's published score (Figure~\ref{fig:main-results}), then with the agent re-run on Codex's model and the same instances, 4{,}647 in total (Table~\ref{tab:l4l}). Without any benchmark-specific workflow, Codex scores at or above the published score on 12 of the 20 benchmarks. On the same model and instances, it significantly exceeds the purpose-built agent on 5
of the 20 benchmarks, shows no significant difference on 12, and falls significantly behind on only 3, EarthBench, \mbox{OOLONG}, and InsightBench. A supplementary experiment with a second coding agent and backbone, Claude Code on Claude Opus 5.5, supports the robustness of these same-model results (Appendix~\ref{app:robustness}).

\textbf{A trace-level analysis of the performance differences.} We analyze the execution traces of the general coding agent and the purpose-built agents on all 4{,}647 instances, examining where the general coding agent and the purpose-built agents fail and why Codex succeeds where the purpose-built agents do not, or vice versa. Three findings emerge. (1) Fixed pipelines can discard decisive evidence: purpose-built agents that convert or filter the input in predetermined steps, such as rebuilding a table as a tree, can lose information the answer depends on, whereas Codex works on the full input. (2) Domain data and tools are portable: given these resources without the surrounding pipeline, Codex closes much of its gap to the purpose-built agents on the instances we tested. (3) Where purpose-built agents win through specific workflow steps, such as labeling each record before counting the labels, the gap lies largely in choosing these steps rather than in executing them: Codex can carry them out but seldom adopts them unprompted, and when instructed to follow them, it closes most of the gap on the instances we tested.

\section{Related Work}
\label{sec:related}

\subsection{Comparing general-purpose and purpose-built agent performance}
\label{sec:related:compare}

 Coding agents are increasingly evaluated outside software engineering, and studies show that coding is a useful abstraction beyond programming \citep{aryabumi2024codecodeexploringimpact}. Earlier evaluations favored specialized designs. For example, task-specific agents outperformed general-purpose agent frameworks on the Holistic Agent Leaderboard \citep{kapoor2025holisticagentleaderboardmissing}. More recent studies find coding agents competitive on tasks whose outcome is not code. For instance, they answer most questions on a computational-biology benchmark \citep{Nair2026.04.06.716850}, match specialized agents on general-assistant and workplace tasks \citep{soni2025codingagentsmultimodalbrowsing,mialon2023gaiabenchmarkgeneralai,xu2025theagentcompanybenchmarkingllmagents}, outperform the best published results on long-context benchmarks \citep{cao2026codingagentseffectivelongcontext} such as OOLONG \citep{bertsch2025oolongevaluatinglongcontext}, and match or outperform most scientific-visualization agents, except where a specialist's tools cover the task \citep{ai2026scivisagentbenchbenchmarkevaluatingscientific}. %

\begin{table}[t]
\caption{Harness designs of Codex and the 17 purpose-built agents; a dash means none. Coded steps, including checks before an
answer is delivered, are run by the code rather than chosen by the model, on every instance or when a coded condition
holds. Precomputed: material that models
produced before evaluation, such as an optimized instruction or a case memory. Design elements: the number of harness features the agent has and Codex lacks, such as stage prompts or worked examples.}
\label{tab:harness-main}
\centering
\scriptsize
\renewcommand{\arraystretch}{1.3}
\setlength{\tabcolsep}{1.5pt}
\newcommand{\hmcell}{\raggedright\hspace{0pt}}
\newcommand{\decell}{\raggedleft\hspace{0pt}}
\begin{tabular}{@{}lp{35.5pt}p{48.5pt}p{51.5pt}p{106.0pt}p{71.5pt}p{21.0pt}@{}}
\toprule
Agent & \hmcell Control flow & \hmcell Tools & \hmcell Agents and roles & \hmcell Coded steps & \multicolumn{2}{p{95.5pt}@{}}{Other models\hfill Design elements} \tabularnewline
\midrule
Codex & \hmcell model loop & \hmcell general & \hmcell single & \hmcell --- & \hmcell --- & \decell --- \tabularnewline
\midrule
FrontierAgent & \hmcell model loop & \hmcell general & \hmcell sub-agents & \hmcell process gate & \hmcell smaller & \decell 14 \tabularnewline
Earth-Agent & \hmcell model loop & \hmcell remote sensing & \hmcell single & \hmcell answer rewrite & \hmcell smaller, precomputed & \decell 7 \tabularnewline
ARK & \hmcell model loop & \hmcell knowledge graph & \hmcell merged copies & \hmcell vote & \hmcell --- & \decell 10 \tabularnewline
RARG & \hmcell model loop & \hmcell text corpus & \hmcell single & \hmcell --- & \hmcell embedding & \decell 7 \tabularnewline
S1-NexusAgent & \hmcell stages+loop & \hmcell science & \hmcell sub-agents & \hmcell planning & \hmcell --- & \decell 15 \tabularnewline
GSEM & \hmcell stages+loop & \hmcell medicine & \hmcell fixed roles, copies & \hmcell preprocessing & \hmcell embedding, precomputed & \decell 12 \tabularnewline
DataSTORM & \hmcell stages+loop & \hmcell general & \hmcell fixed roles & \hmcell planning, program run, re-check & \hmcell smaller & \decell 18 \tabularnewline
CacheRAG & \hmcell stages+loop & \hmcell knowledge graph & \hmcell fixed roles & \hmcell preprocessing, planning & \hmcell smaller, precomputed & \decell 18 \tabularnewline
SearchOS & \hmcell stages+loop & \hmcell general & \hmcell sub-agents & \hmcell preprocessing, answer rewrite & \hmcell smaller & \decell 21 \tabularnewline
REMem-I & \hmcell stages+loop & \hmcell temporal facts & \hmcell single & \hmcell preprocessing & \hmcell smaller, embedding & \decell 16 \tabularnewline
MoCA$^*$ & \hmcell pipeline & \hmcell --- & \hmcell fixed roles, judges & \hmcell planning, program run, repair & \hmcell --- & \decell 11 \tabularnewline
CRIT & \hmcell pipeline & \hmcell --- & \hmcell single & \hmcell confidence filter & \hmcell --- & \decell 4 \tabularnewline
ReLoop & \hmcell pipeline & \hmcell --- & \hmcell fixed roles & \hmcell preprocessing, program run, repair & \hmcell --- & \decell 12 \tabularnewline
EnSI-RAG & \hmcell pipeline & \hmcell --- & \hmcell single & \hmcell preprocessing & \hmcell smaller & \decell 8 \tabularnewline
AgentSPEX & \hmcell pipeline & \hmcell --- & \hmcell single & \hmcell preprocessing, re-check & \hmcell --- & \decell 9 \tabularnewline
ASTRA & \hmcell pipeline & \hmcell --- & \hmcell fixed roles & \hmcell preprocessing, program run, selection & \hmcell smaller, embedding & \decell 13 \tabularnewline
CoT+MIPROv2 & \hmcell pipeline & \hmcell --- & \hmcell single & \hmcell output check & \hmcell precomputed & \decell 6 \tabularnewline
\bottomrule
\end{tabular}
\end{table}

Since Codex is a frontier general coding agent, a meaningful comparison requires the strongest purpose-built agent published at the time. Finding that agent is hard because results are scattered across papers and few benchmarks maintain a leaderboard. Several lines of work collect published results without re-running the methods behind them. Methods for building leaderboards extract tasks, datasets, metrics, and scores from papers \citep{hou-etal-2019-identification,kardas-etal-2020-axcell,sahinuc-etal-2024-efficient,Timmer_2025}. LLM-based literature analyses compare reported results at scale \citep{park2025llmshelpuncoverinsights}. NatureBench compares coding agents with the state of the art reported in Nature-family papers \citep{wang2026naturebenchcodingagentsmatch}. Our pipeline builds a leaderboard for each benchmark from the papers that report on it. We select the strongest agent that meets our comparability criteria (Section~\ref{sec:method:collection}).

We want to measure the effect of agent design: the prompts, tools, and workflow built around the model.
 A fair comparison therefore requires both kinds of agents to use the same backbone model. The study most closely related to ours, \citet{bandel2026generalagentevaluation}, obtains scores for general-purpose coding agents by running them on the benchmarks. For purpose-built agents, it directly uses scores reported on the benchmarks' leaderboards. A gap relative to such a score mixes the effect of agent design with the effects of the backbone model and the evaluation setting. We instead re-run each purpose-built agent with the same backbone model as Codex and in the same evaluation setting. %

\subsection{Understanding performance differences}
\label{sec:related:explain}

Explaining why the general coding agent's or the purpose-built agent's design scores higher is a separate question. Prior work asks when workflow structure helps in general. In software engineering, prior work reports competitive results with a fixed workflow that locates a problem, repairs it, and validates the result \citep{xia2024agentlessdemystifyingllmbasedsoftware}. However, studies have shown that the benefit depends on task structure \citep{kim2026sciencescalingagentsystems}, shrinks with stronger models \citep{gao2025singleagentmultiagentsystemsboth}, and even reverses when messages between agents lose task-relevant information \citep{yu2026multiagentsystemshelpinformation}.

Existing failure analyses describe where agents fail, with each study covering only one system or one class of agents \citep{cemri2025multiagentllmsystemsfail,chen2026sandboxedcodingagentscompetitive}. \citet{bandel2026generalagentevaluation}, for instance, only analyze general agents and not the purpose-built ones. These studies rarely explain which component of a given purpose-built agent accounts for its wins or losses on a particular task. We pair the execution traces of the general coding agent and the purpose-built agent on every instance and attribute each outcome difference to the data, tools, or workflow steps behind it. We further test these attributions in ablations that give Codex the corresponding components.

\section{AI-assisted meta-analysis pipeline}
\label{sec:method}

\subsection{Identifying the comparable state of the art}
\label{sec:method:collection}

The first challenge in our AI-assisted meta-analysis pipeline (Figure~\ref{fig:roadmap}) is to reliably identify up-to-date state-of-the-art (SOTA) results for each benchmark. Such information is often scattered across papers~\citep{perevalov2022knowledgegraphquestionanswering,hou-etal-2019-identification,kardas-etal-2020-axcell,sahinuc-etal-2024-efficient}.
Very few benchmarks maintain a leaderboard (e.g., in our study, only about one in ten benchmarks maintains a leaderboard), and even when an official leaderboard is available, it may omit information needed to assess a result~\citep{kapoor2024aiagentsmatter}, such as whether the underlying system's code is publicly available or whether the evaluation covers only a subset of the benchmark.
For instance, the official leaderboard of BRIGHT~\citep{su2025brightrealisticchallengingbenchmark} is led by an entry with neither a paper nor a code repository.
To consolidate this evidence, we construct a leaderboard for each benchmark (Appendix~\ref{app:collection} gives
the details). Let $b$ be a benchmark and $p_b$ its defining paper.

\begin{enumerate}
    \item An LLM reads the official metrics $M_b$ from $p_b$.
    \item Let $P_b$ consist of $p_b$ and the papers, retrieved with Semantic Scholar~\citep{kinney2025semanticscholaropendata},
    that cite $p_b$ and whose text contains the name of $b$ or one of its aliases.
    \item From each $p \in P_b$, an LLM extracts results $(a, m, s, \delta)$ on $b$, where $a$ is a method
    (the one proposed by $p$ or, for $p_b$, every system in its results tables), $m$ the metric label, $s$ the
    reported score, and $\delta$ the deviations from the official metric definition or evaluation setting. Each score
    must have a verbatim quotation from $p$, and a second LLM pass checks that it belongs to $a$, $b$, and $m$. We also
    classify each method as a purpose-built agent, a standalone model, or a human baseline, and locate its code
    repository.
    \item An LLM maps each metric label to the corresponding official metric in $M_b$, if any, and keeps unmatched
    labels. Let $E_p$ be the resulting set of results from $p$.
\end{enumerate}

The leaderboard of $b$ is
\[
    L_b = \bigl\{ (p, a, m, s, \delta) \mid p \in P_b,\; (a, m, s, \delta) \in E_p \bigr\}.
\]
A record $(p, a, m, s, \delta) \in L_b$ is \emph{comparable} if (i) $a$ is a
purpose-built agent whose source code is publicly available; (ii) the backbone model of $a$ is replaceable, i.e., $a$
does not rely on a model trained by its authors; and (iii) if $s$ is reported on a subset of $b$, the exact subset is
documented. When a model trained by the authors is the core of a method, replacing it invalidates the comparison.
Let $C_b \subseteq L_b$ be the set of comparable records. For each official metric $m \in M_b$, the pipeline
proposes the highest-scoring records
\[
    C^\star_b(m) = \argmax_{\substack{(p, a, m', s, \delta) \in C_b\\ m'=m}} s,
\]
and an author of the paper selects the comparable SOTA agent after reviewing the source papers and records, checking
the reported evaluation settings, and cross-checking the results against the official leaderboard if one exists. For a
recent benchmark whose own paper introduces an agent, that agent is the comparable SOTA agent when it meets these
conditions and no stronger comparable agent has been published (Appendix~\ref{app:collection} gives an example).

\subsection{Aligning the general coding agent and the purpose-built agent on an executable task}
\label{sec:method:executable}
\label{sec:setup}

The next challenge in our pipeline is to compare Codex with the comparable SOTA agent $a$ under matched
conditions, so that a difference between their scores reflects their designs. Let $(p,a,m,s,\delta)\in L_b$ be the
record of $a$ that we compare with, where $m\in M_b$. The score $s$ was obtained under the authors' own conditions,
with their own backbone model and with the deviations $\delta$ from the official metric or setting of $b$, and the
released code of $a$ may lack components that $s$ relied on. We therefore align the general coding agent and the purpose-built agent with the following
procedure (Appendix~\ref{app:alignment} gives examples and details):
\label{sec:method:alignment}

\begin{enumerate}
    \item We implement $b$ as a task in Harbor~\citep{Harbor_Framework}, which gives an agent the instances of $b$
    (its test cases, such as questions) and the data, tools, and network access that $b$ provides to every
    entrant, and scores the agent's answers with the scorer of $b$. If $s$ covers a documented subset of $b$, we
    evaluate both kinds of agents on that subset;
    \item We set up the released code of $a$ in this task with its own components. If the release lacks an artifact, such
    as a retrieval index or an optimized prompt, but includes the code to produce it, we rebuild it with that code.
    \item We run Codex CLI and $a$ on the same backbone model, \texttt{gpt-5.6-sol} at medium reasoning effort, with
    one attempt per instance; criterion (ii) makes the backbone of $a$ replaceable;
    \item We collect all traces and score the general coding agent and the purpose-built agent on $m$, following $\delta$ where it can be reproduced and the official setting of $b$
    otherwise;
    \item We scan the general coding agent's and the purpose-built agent's traces for leaked answers, re-run each leaking instance with the leaking sites
    blocked, and remove it from the general coding agent and the purpose-built agent if the leak persists.
\end{enumerate}

This procedure gives two comparisons: Codex against the published score $s$, which may rest on settings or
instances that we could not reproduce, and Codex against $a$ re-run on the shared backbone, which fixes the backbone
model and the instances. In the re-run, other models of $a$, such as routers and embedding models, are kept as released where
possible, and auxiliary steps that the release gives to a separate model run on the smaller \texttt{gpt-5.6-luna}.
Because the shared backbone is a newer reasoning model, settings written for the original backbone are adjusted or
dropped, such as a sampling temperature that it rejects or an output-token limit too small for its reasoning. These
adjustments, which align $a$ with Codex for a systematic comparison, are recorded in Appendix~\ref{app:alignment}.

\subsection{Paired trace analysis}
\label{sec:method:human}

Scores show whether the general coding agent or the purpose-built agent does better, but not why they succeed or fail. In our pipeline, we explain the differences
using the traces, which record every model call, tool call, and output of an agent. The traces are long and numerous, so we call LLM agents (Claude Code with Opus 5.5) to serve as
annotators that follow human-written guidelines, and a human confirmed every label. Our analysis focuses on
(1)~For each requirement of an instance, such as a table cell that the answer depends on or a condition it must
satisfy, the annotators check whether the general coding agent and the purpose-built agent each saw it, used it, and carried it into their submitted answers. This
identifies where an agent lost what the answer needed.
(2)~For each instance that only the general coding agent or only the purpose-built agent answers correctly, they label the main reason for the win, such as
data or tools that only the winner used, an explicit step that the winner applied to information that the general coding agent and the purpose-built agent
had.
(3)~For each failure of the general coding agent or the purpose-built agent, they label the earliest cause without which the instance would have been
answered correctly in five groups: retrieval failure, processing loss, reasoning error, early termination, and format error. Some failures are the benchmark's rather than the agent's, such as a wrong reference answer or
a scorer that rejects an equivalent answer; the annotators label these apart from the agents' failures.
Finally, we test the explanations by further ablation experiments in Section~\ref{sec:experiments}.

\section{Experiments}
\label{sec:experiments}
\definecolor{takeawayframe}{HTML}{4A6FA5}
\definecolor{takeawaybg}{HTML}{EEF3F9}
\definecolor{fignecodex}{HTML}{2563EB}
\definecolor{fignepb}{HTML}{EA580C}
\providecommand{\cdxup}{\textcolor{fignecodex}{$\blacktriangle$}}
\providecommand{\pbup}{\textcolor{fignepb}{$\blacktriangledown$}}
\providecommand{\takeaway}[1]{\par\medskip\noindent{\setlength{\fboxrule}{0.6pt}\setlength{\fboxsep}{5pt}%
\fcolorbox{takeawayframe}{takeawaybg}{\parbox{\dimexpr\linewidth-2\fboxsep-2\fboxrule\relax}{\small
\textbf{Takeaway.} #1}}}\par\medskip}

\begin{figure}[t]
  \centering
  \includegraphics[width=\textwidth]{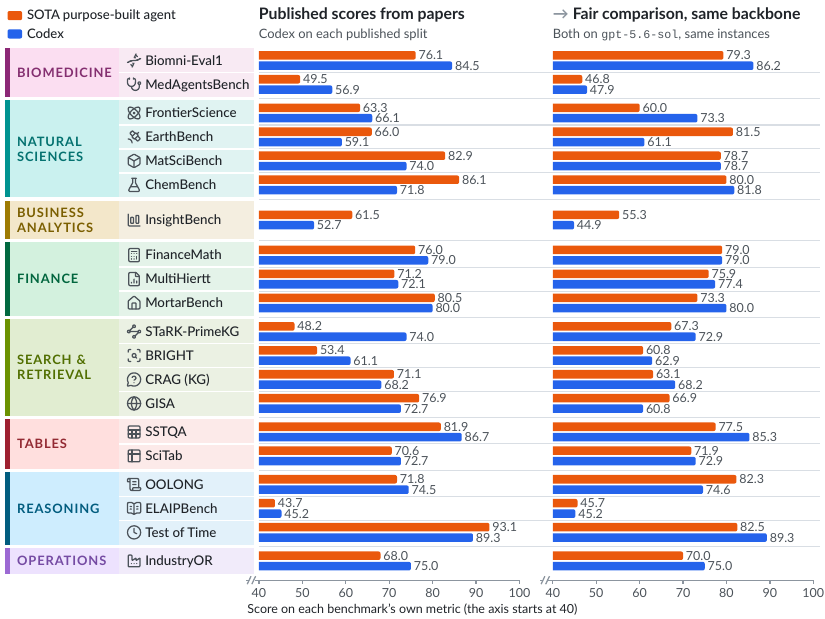}
  \caption{%
  Scores of Codex and the SOTA purpose-built agent on 20 non-coding benchmarks, with the agent's published score (left)
  and with the agent re-run on Codex's backbone (right). After standardization, the SOTA agent no longer leads on five of
  the eight benchmarks where its published score exceeds Codex's. However, the re-run SOTA agents are significantly better than Codex on
  EarthBench, OOLONG, and InsightBench.
  \vspace{-0.1in}}
  \label{fig:main-results}
\end{figure}

\begin{table}[t]
\caption{%
The general coding agent and the purpose-built agent on the same backbone and instances. $\Delta$ is Codex minus the purpose-built agent with its 95\% paired bootstrap
interval, and $n$ is the number of instances compared.
 \textbf{Bold}: $p<.05$, marked \cdxup\ where Codex is significantly better and \pbup\ where the
purpose-built agent is, in the colors of Figure~\ref{fig:main-results}. Rows are grouped by the information each
agent works from (Section~\ref{sec:task-dependence}). Appendix Table~\ref{tab:s4-full} adds each benchmark's metric,
sample, per-instance counts, cost, and notes on individual rows. Appendix~\ref{app:robustness} adds Claude Code and larger samples.
}
\label{tab:l4l}
\centering
\scriptsize
\setlength{\tabcolsep}{2.2pt}
\newcommand{\sigcell}[1]{\textbf{#1}}
\newcommand{\pbcell}[2]{#1 \citep{#2}}
\begin{tabular}{@{}llrrrlr@{}}
\toprule
Benchmark & Purpose-built agent & $n$ & Codex & \shortstack[r]{Purpose-\\built} & $\Delta$ [95\% CI] & $p$ \\
\midrule
\multicolumn{7}{@{}l}{\textit{Purpose-built agent converts or filters input that Codex reads in full}} \\
\pbcell{\sigcell{SSTQA (zh)}}{tang2025straptorllmpoweredsemistructuredtable} & \pbcell{\sigcell{ASTRA}}{guo2026astraadaptivesemantictree} & \sigcell{191} & \sigcell{85.3} & \sigcell{77.5} & \sigcell{\cdxup\,+7.9 [+1.2, +15.9]} & \sigcell{.003} \\
\pbcell{\sigcell{Test of Time}}{fatemi2024testtimebenchmarkevaluating} & \pbcell{\sigcell{REMem-I}}{shu2026rememreasoningepisodicmemory} & \sigcell{280} & \sigcell{89.3} & \sigcell{82.5} & \sigcell{\cdxup\,+6.8 [+2.9, +11.0]} & \sigcell{$<$.001} \\
\pbcell{MortarBench}{toles2026mortarbenchevaluatingmortgageloan} & \pbcell{CRIT}{toles2026mortarbenchevaluatingmortgageloan} & 90 & 80.0 & 73.3 & +6.7 [0.0, +13.0] & .15 \\
\pbcell{\sigcell{STaRK-PrimeKG}}{wu2024starkbenchmarkingllmretrieval} & \pbcell{\sigcell{ARK}}{polonuer2026autonomousknowledgegraphexploration} & \sigcell{700} & \sigcell{72.9} & \sigcell{67.3} & \sigcell{\cdxup\,+5.6 [+2.7, +8.6]} & \sigcell{$<$.001} \\
\pbcell{ELAIPBench}{dai2026elaipbenchbenchmarkexpertlevelartificial} & \pbcell{AgentSPEX}{wang2026agentspexagentspecificationexecution} & 403 & 45.2 & 45.7 & $-$0.5 [$-$5.1, +4.0] & .91 \\
\addlinespace
\multicolumn{7}{@{}l}{\textit{The general coding agent and the purpose-built agents have the same information}} \\
\pbcell{FrontierScience}{wang2026frontierscienceevaluatingaisability} & \pbcell{FrontierAgent}{an2026apodex11scalingagentic} & 15 & 73.3 & 60.0 & +13.3 [0.0, +33.3] & .50 \\
\pbcell{\sigcell{Biomni-Eval1}}{Huang2025.05.30.656746} & \pbcell{\sigcell{S1-NexusAgent}}{nexusagentteam2026s1nexusagentselfevolvingagentframework} & \sigcell{203} & \sigcell{86.2} & \sigcell{79.3} & \sigcell{\cdxup\,+6.9 [+2.5, +11.3]} & \sigcell{.007} \\
\pbcell{\sigcell{CRAG (KG)}}{yang2024cragcomprehensiverag} & \pbcell{\sigcell{CacheRAG}}{sun2026cacheragsemanticcachingretrievalaugmented} & \sigcell{578} & \sigcell{68.2} & \sigcell{63.1} & \sigcell{\cdxup\,+5.0 [+0.9, +9.3]} & \sigcell{.02} \\
\pbcell{IndustryOR}{Huang_2025} & \pbcell{ReLoop}{lian2026reloopstructuredmodelingbehavioral} & 100 & 75.0 & 70.0 & +5.0 [$-$1.0, +11.0] & .18 \\
\pbcell{ChemBench}{mirza2024largelanguagemodelssuperhuman} & \pbcell{S1-NexusAgent}{nexusagentteam2026s1nexusagentselfevolvingagentframework} & 330 & 81.8 & 80.0 & +1.8 [$-$1.2, +4.8] & .31 \\
\pbcell{MultiHiertt}{zhao2022multihierttnumericalreasoningmulti} & \pbcell{MoCA$^*$}{abdallah2026mocaagentmarketofclaimscodeagent} & 261 & 77.4 & 75.9 & +1.5 [$-$1.5, +4.6] & .45 \\
\pbcell{SciTab}{lu2023scitabchallengingbenchmarkcompositional} & \pbcell{CoT+MIPROv2}{du2026analyzingllminstructionoptimization} & 306 & 72.9 & 71.9 & +1.0 [$-$2.3, +4.2] & .70 \\
\pbcell{MatSciBench}{zhang2026matscibenchbenchmarkingreasoningability} & \pbcell{S1-NexusAgent}{nexusagentteam2026s1nexusagentselfevolvingagentframework} & 244 & 78.7 & 78.7 & 0.0 [$-$1.2, +2.7] & 1.00 \\
\pbcell{FinanceMath}{zhao2024financemathknowledgeintensivemathreasoning} & \pbcell{MoCA$^*$}{abdallah2026mocaagentmarketofclaimscodeagent} & 200 & 79.0 & 79.0 & 0.0 [$-$4.5, +4.5] & 1.00 \\
\pbcell{GISA}{zhu2026gisabenchmarkgeneralinformationseeking} & \pbcell{SearchOS}{zhang2026searchosv1robustopendomaininformationseeking} & 50 & 60.8 & 66.9 & $-$6.1 [$-$16.5, +3.5] & .24 \\
\pbcell{\sigcell{OOLONG}}{bertsch2025oolongevaluatinglongcontext} & \pbcell{\sigcell{EnSI-RAG}}{meng2026ensiragentitystructureindexedretrievalaugmentedgeneration} & \sigcell{79} & \sigcell{74.6} & \sigcell{82.3} & \sigcell{\pbup\,$-$7.7 [$-$13.4, $-$2.4]} & \sigcell{.03} \\
\pbcell{\sigcell{InsightBench}}{sahu2025insightbenchevaluatingbusinessanalytics} & \pbcell{\sigcell{DataSTORM}}{liu2026datastormdeepresearchlargescale} & \sigcell{25} & \sigcell{44.9} & \sigcell{55.3} & \sigcell{\pbup\,$-$10.3 [$-$14.5, $-$4.6]} & \sigcell{.004} \\
\addlinespace
\multicolumn{7}{@{}l}{\textit{Purpose-built agent uses data or tools that Codex is not told about}} \\
\pbcell{BRIGHT}{su2025brightrealisticchallengingbenchmark} & \pbcell{RARG}{li2026newrolerelevanceguiding} & 106 & 62.9 & 60.8 & +2.1 [$-$1.6, +5.8] & .27 \\
\pbcell{MedAgentsBench}{shao2026medicalagentsbenchcomplexmedicalreasoning} & \pbcell{GSEM}{han2026gsemgraphbasedselfevolvingmemory} & 432 & 47.9 & 46.8 & +1.2 [$-$1.9, +4.2] & .55 \\
\pbcell{\sigcell{EarthBench}}{feng2026earthagentunlockinglandscapeearth} & \pbcell{\sigcell{Earth-Agent}}{feng2026earthagentunlockinglandscapeearth} & \sigcell{54} & \sigcell{61.1} & \sigcell{81.5} & \sigcell{\pbup\,$-$20.4 [$-$35.2, $-$5.6]} & \sigcell{.02} \\
\addlinespace
\bottomrule
\end{tabular}

\vspace{2pt}
\end{table}

\subsection{Building a Fair Comparison}
\label{sec:rigor}

We built leaderboards for 562 benchmarks from 7{,}944 papers reporting scores for agents, standalone models, and human
baselines. This process revealed two obstacles to finding non-coding benchmarks with a comparable SOTA purpose-built agent. First, building a fully accurate leaderboard
autonomously remains difficult: extracting results from papers is a complex
long-document processing task that requires linking each score to the correct method, benchmark, and metric across text
and tables. Even using a strong model GPT-5.4 to extract, 16\% of the results are still misattributed.
Second, code for candidate agents is often
missing or incomplete: only 21\% of the 3{,}344 verified agent results have a repository judged to implement the
reported method. As a result, we select only 20 of the 562 benchmarks for comparison (Appendix~\ref{app:collection} explains each exclusion).

Across these 20 benchmarks, we first compare Codex (Codex CLI with \texttt{gpt-5.6-sol}) against the strongest
comparable purpose-built agent's published score, evaluating Codex on the instances covered by that score
(Figure~\ref{fig:main-results}). We then re-run each purpose-built agent from its released code with \texttt{gpt-5.6-sol} and evaluate it alongside Codex on the same instances under matched
conditions. The differences between published and reproduced scores illustrate why this controlled comparison matters. The
purpose-built agents' published results use backbones ranging from GPT-4o to Claude Opus 4.6 and
Gemini 3.1 Pro. When re-run with \texttt{gpt-5.6-sol} under our evaluation setup, their scores differ from the published
scores by $-10.6$ to $+19.1$ points (Appendix~\ref{app:s4-shift}).\label{sec:audit}

Controlling information access also requires checking for answer leakage. On benchmarks that permit web search, an
agent may retrieve an instance's own published answer or worked solution rather than solve it. The papers of the three
web-searching purpose-built agents we evaluated---S1-NexusAgent, FrontierAgent, and SearchOS---describe no checks for
such leakage. We therefore inspect every trace, re-run affected instances with the leaking sites blocked, and exclude
any instance with persistent leakage from both sides of the comparison. On MatSciBench, this procedure turns Codex's
3.1-point lead over S1-NexusAgent (78.9 versus 75.8) into a tie at 78.7.

Finally, we grade both agent types with the same scorer and judge using each benchmark's official metric. A common
grading rule, however, does not eliminate sensitivity to answer format. Our trace analysis found that many of Codex's
failures on several benchmarks were substantively correct answers rejected for their format. Adding a single
answer-format instruction from the prompt of TISER, a baseline in the REMem-I paper, raises Codex's score from 89.3 to
98.6---a 9.3-point gain exceeding its original lead over REMem-I. Similar failures occur on GISA, MatSciBench,
FinanceMath, and CRAG. Table~\ref{tab:l4l} retains the official scores without this additional instruction or manual
corrections; we document these format-related failures separately in Appendix~\ref{app:s4-rigor}.

\subsection{Main Results}
\label{sec:main-results}
\label{sec:task-dependence}

Under this evaluation protocol, Codex significantly outperforms the purpose-built agent on 5 benchmarks, shows no
significant difference on 12, and performs significantly worse on 3 (Table~\ref{tab:l4l}). This differs from the
comparison with published scores
(Figure~\ref{fig:main-results}, left). Of the eight benchmarks where Codex falls below published scores, we find it significantly worse on two
(EarthBench and InsightBench) and significantly better on two (Test of Time and CRAG). Of the other twelve, it is
significantly better on three and worse on one (OOLONG). The rest show no significant difference.

We also compare the costs incurred in these runs. The purpose-built agents cost more than Codex on 14 of the 20
benchmarks, but significantly outperform it on only one of those 14: InsightBench, at several times Codex's cost. Their
other two significant wins are less expensive: on OOLONG and EarthBench, they cost 51\% and 78\% as much
as Codex, respectively (Appendix Tables~\ref{tab:s4-full} and~\ref{tab:cost-outcome}).

These results provide evidence that Codex's capabilities extend beyond coding, but scores alone do not explain what
gives either agent an advantage. Instead of grouping the benchmarks by domain, we group according to each SOTA agent's design. A key design difference is how task information reaches the model: Codex can work
directly with the original input, whereas many purpose-built agents determine in code what each model call receives.
On five benchmarks, the purpose-built agent converts or filters inputs that Codex can access
in full. On twelve benchmarks, both agents receive the same task inputs and have the same access to files, APIs, or the
web. On the remaining three benchmarks, the purpose-built agent uses additional data or tools not described to Codex (Table~\ref{tab:l4l}).

\subsection{Strengths of Purpose-Built Agents}
\label{sec:analysis}

\begin{figure}[t]
\centering
\includegraphics[width=\textwidth]{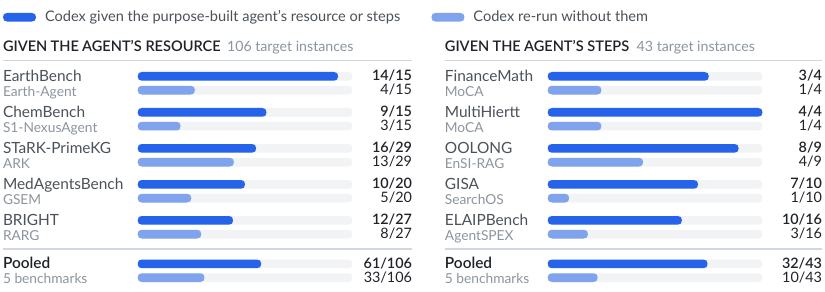}
\caption{%
  \textbf{Recovering the purpose-built agents' wins.} For instances that a purpose-built agent won on a benchmark,
the bars count those that Codex answers correctly when given that agent's resource (left) or steps (right), and when
re-run without them. On BRIGHT, OOLONG, and GISA, Codex recovers an instance by reaching or exceeding the agent's
score on it (Appendix~\ref{app:s4-ablation}).}
\label{fig:ablation}
\end{figure}

The purpose-built agents lead significantly on only three benchmarks, but we analyze the paired traces of all 275
instances that only the purpose-built agent answered correctly, across all 20 benchmarks. A module in an agent's design
can be meaningful on individual instances even on benchmarks where the agent does not outperform Codex overall.
From each agent's design and these traces, we identify the modules behind its wins: its own data and tools, and specific
steps enforced in code. We then test whether these advantages can transfer
to Codex by giving it the corresponding resources or instructions (Figure~\ref{fig:ablation}). Each intervention is
compared with a fresh Codex run on the same instances without the addition, distinguishing its effect from gains due to
re-running alone.

\paragraph{Purpose-built agents bring their own data and tools.}
On three benchmarks, the purpose-built agent uses data or tools not described to Codex: RARG's trained document-ranking
model on BRIGHT, GSEM's memory of 1{,}465 clinical cases drawn from another benchmark's training data on MedAgentsBench,
and Earth-Agent's 104 Earth-observation tools on EarthBench, where it has a significant advantage. Data or tools used
only by the purpose-built agent are the main reason for 41 of the 275 purpose-built-only wins. When given these
resources, ARK's graph-query tools, or S1-NexusAgent's chemistry toolkit, Codex recovers 61 of 106 instances (33
without them; $p<.001$).

\paragraph{Purpose-built agents enforce useful steps that Codex does not reliably adopt on its own.}
On the twelve benchmarks where both agents have the same information, the purpose-built agent leads significantly on OOLONG and
InsightBench. On both benchmarks, its code enforces a systematic procedure that Codex rarely adopts on its own. On
OOLONG, the agent labels every record before counting, whereas Codex often counts by reading the records or considers
only a sample rather than counting every record in code. On InsightBench, the agent explores the dataset through dozens
of questions and reports every finding. These procedures make the extent of the analysis explicit rather than leaving it
to the model. Verification is another part of the workflow that Codex does not reliably perform. It
reads back an answer file or checks its format in 44\% of runs, but executes or recomputes an answer in only 5\% and
rewrites one in only 1.7\%. On ELAIPBench, it often accepts an option without checking an added claim against the source
paper. Even explicit answer constraints can go unchecked: among 315 questions specifying two or three correct options,
Codex submits one option or none in 21 cases. AgentSPEX's fixed re-check catches this type of error: when the agent selects
fewer than two options on a multiple-answer question, it reconsiders the unselected options.
We conduct an ablation study to quantify the effect of these steps. When given EnSI-RAG's record-by-record labeling and exact counting, MoCA's three-stage workflow, SearchOS's query
cleaning and answer reformatting, and AgentSPEX's option judgments and re-check, Codex recovers 32
of 43 instances on which these agents won, compared with 10 in a plain re-run ($p<.001$; Figure~\ref{fig:ablation}). On InsightBench, DataSTORM's steps and an instruction to report more insights narrow the gap, but Codex
still trails DataSTORM (Appendix~\ref{app:s4-steps}). These results suggest that Codex can carry out useful steps but does
not reliably initiate them itself.

\suppressfloats[t]
\begin{figure}[t]
\centering
\includegraphics[width=0.72\textwidth]{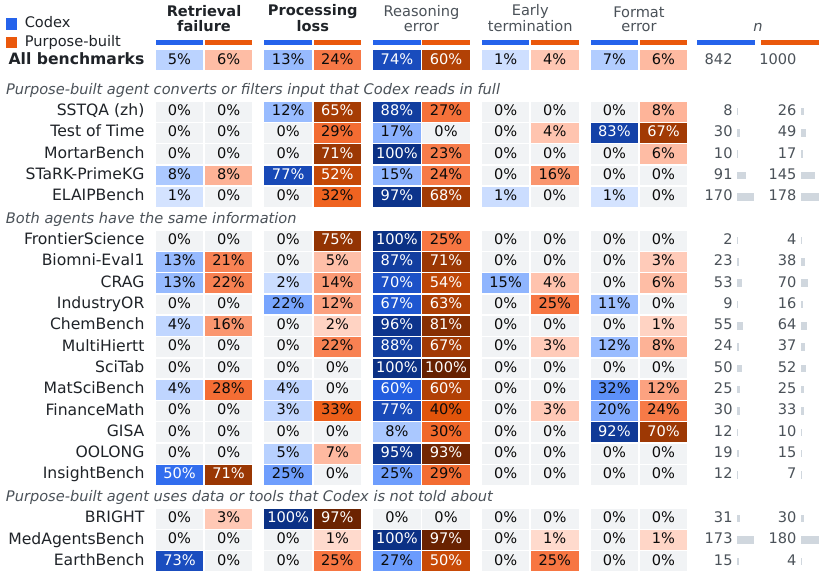}
\caption{\textbf{Where the general coding agent and the purpose-built agents fail.} Each cell is the share of the general coding agent's or the purpose-built agent's failures on a benchmark
that fall into a group. The $n$ is the number of failures (Appendix~\ref{app:s4-failures} defines the groups).
}
\label{fig:failure-families}
\end{figure}

\subsection{Strengths of Coding Agents}
\label{sec:codex-mechanisms}

\paragraph{Coding agents' generic design avoids the information loss of fixed pipelines.}
Codex, for example, lets a single model work directly with the original task input and choose how to use tools such as a shell or web
search. Rather than following a sequence fixed in code, it uses the results of each action to decide what to do next.
Its base instructions remain unchanged across benchmarks and prescribe no benchmark-specific solution steps.
Subsequent calls use the accumulated conversation. Most purpose-built agents we evaluate instead construct
each prompt afresh, passing only variables selected in code between stages. On five benchmarks, the purpose-built agents impose input-processing or answer-selection steps in code: they convert
inputs into trees or memory graphs (ASTRA and REMem-I), pass selected passages or records to later stages (AgentSPEX and
CRIT), or vote over answers from multiple branches (ARK). These steps serve purposes such as making a table's hierarchy
explicit or improving answer robustness. However, they can also discard information needed by a particular question or
eliminate a correct candidate before submission. For one SSTQA workbook, ASTRA's tree retained only 19\% of the table, whereas Codex used code to open the whole
workbook. For one Test of Time question, REMem-I stored a relation under two spellings but counted only one, whereas
Codex answered from the full list of facts.

A coding agent can also transform inputs, divide its work into stages, or compare candidates; the distinction is that
Codex's loop does not require these operations. Processing loss accounts for a larger share of the purpose-built agents'
failures than of Codex's (Figure~\ref{fig:failure-families}). Our trace analysis found that conversion or extraction discarded needed
information in 100 purpose-built-agent failures, compared with 2 for Codex. Agent-imposed step limits and tool errors
terminated 31 purpose-built-agent runs and none of Codex's. Among the 377 instances answered correctly only by Codex,
the purpose-built agent lost the answer within its own pipeline in 166 cases (44\%)---between stages, in an unsubmitted
branch, through a vote or filter, or at a step limit (Appendix~\ref{app:s4-failures}). Codex's generic tools also let it work
directly with raw data: on 211 of these 377 instances, it used code, a data service, or the web for tasks such as reading a
whole workbook, aggregating the records returned by an API, or opening full web pages; on 36 instances, its own data
access or computation was the main reason for its success. These results support a general coding agent as a reasonable starting point for tasks like those evaluated here, when the required information can be provided as files, tables, documents, or graphs. Purpose-built agent design can then focus on transferable modules that provide access to task-specific tools and data resources or support steps the model might otherwise omit, while avoiding rigid processing that discards information from the original task.

\section{Conclusion}
\label{sec:conclusion}
This paper assesses the generalization abilities of general-purpose coding agents by comparing Codex to a state-of-the-art purpose-built agent across 20 benchmarks.
 Using the same underlying model and evaluation methods, Codex significantly outperforms on 5 benchmarks, shows no significant difference on 12, and underperforms on only 3, EarthBench, OOLONG, and InsightBench. Where the purpose-built agents excel, they bring specialized analysis tools or explicit workflow steps, and much of this advantage is portable to Codex.
Many of the advantages previously attributed to purpose-built agents diminish when controlling for the backbone model and evaluation protocols. In certain cases, the additional complexity introduced by staged data processing even results in poorer performance compared to Codex’s direct, end-to-end approach. In conclusion, general coding agents have progressed to the point that specialized solutions are needed mainly where a task depends on domain tools, or on procedures that a coding agent rarely finds on its own. For practitioners, this paper serves as a reference for balancing domain-specific agent efforts with the use of off-the-shelf coding agents. These findings also point to promising avenues for further improvement to coding agents: handing them the purpose-built agents' domain tools and the procedural knowledge encoded in their decisive workflow steps as reusable building blocks.

\subsection*{AI use statement}
We used generative AI tools to refine text written by the authors, to help with parts of the experiment and
analysis code, and to help create figures from our results. The authors reviewed all AI-assisted work and take
full responsibility for the final text, claims, code, and figures.

\subsection*{Ethics statement}
This work studies how well a general-purpose coding agent handles non-coding tasks compared with purpose-built
agents. All benchmarks and agents we use are publicly available, and we use them under their licenses. We
collect no new data, so we do not anticipate IP or privacy concerns. The clinical and financial tasks are
benchmark evaluations only; the scores do not establish clinical safety or fitness for real-world use. We hope
our findings help practitioners decide when a purpose-built agent is worth building.

\subsection*{Reproducibility statement}
We fix the inputs, scorer, dataset version, and model settings of every benchmark task, and we run each
purpose-built agent from a fixed version of its released code, recording every change we make. We keep the
per-instance results of both agents, from which all tables and figures are computed. The appendix describes
the Codex configuration and how each run departs from the published setup. Our code is available at
\url{https://github.com/Orange23334/generalization-beyond-coding}. It covers the
leaderboard construction, the benchmark tasks and their scorers, the scripts that run both agents, the paired
statistics, and the trace analysis.

\subsection*{Acknowledgment}

We thank Jiuding Sun and Priyank Shethia for contributing to the benchmark candidate list. We also thank Harshit Josh, Zikai (Cyrus) Zhou, and Yuchen
Jiang at Stanford and Weili Cao, \mbox{Xunjian} Yin, Yukun Huang, and Sanxing Chen at Duke for discussions that shaped the project. This work was supported in part by the Verdant Foundation, the Hasso Plattner Institute, Itaú Unibanco, BMO Financial Group, the Stanford Human-Centered Artificial Intelligence (HAI) Institute, and Databricks Grounded Reasoning Cup prize credit. We acknowledge the National Artificial Intelligence Research Resource (NAIRR) Pilot and Microsoft Azure for contributing to the results in this work.

\bibliography{references}

\begin{thebibliography}{73}
\providecommand{\natexlab}[1]{#1}
\providecommand{\url}[1]{\texttt{#1}}
\expandafter\ifx\csname urlstyle\endcsname\relax
  \providecommand{\doi}[1]{doi: #1}\else
  \providecommand{\doi}{doi: \begingroup \urlstyle{rm}\Url}\fi

\bibitem[Abdallah et~al.(2026)Abdallah, Elmadany, Natour, Cavusoglu, Jatowt, and Abdul-Mageed]{abdallah2026mocaagentmarketofclaimscodeagent}
Abdelrahman Abdallah, AbdelRahim~A. Elmadany, Sameh~Al Natour, Hasan Cavusoglu, Adam Jatowt, and Muhammad Abdul-Mageed.
\newblock {MoCA-Agent: A Market-of-Claims Code Agent for Financial and Numerical Reasoning}, 2026.
\newblock URL \url{https://arxiv.org/abs/2606.11537}.

\bibitem[Ai et~al.(2026)Ai, Miao, Tang, Gorski, Sun, Liu, Ingolfsson, Lenz, Guo, Yu, Leburu, Molash, Wang, Peterka, Wang, and Liu]{ai2026scivisagentbenchbenchmarkevaluatingscientific}
Kuangshi Ai, Haichao Miao, Kaiyuan Tang, Nathaniel Gorski, Jianxin Sun, Guoxi Liu, Helgi~I. Ingolfsson, David Lenz, Hanqi Guo, Hongfeng Yu, Teja Leburu, Michael Molash, Bei Wang, Tom Peterka, Chaoli Wang, and Shusen Liu.
\newblock Scivisagentbench: A benchmark for evaluating scientific data analysis and visualization agents, 2026.
\newblock URL \url{https://arxiv.org/abs/2603.29139}.

\bibitem[An et~al.(2026)An, Li, Wang, Zhang, Wang, Feng, Wei, Xue, Zhang, Ng, Ye, Min, Chen, Liu, Yang, Ye, Sun, Ji, Xu, Yang, Ye, Zhang, Zhao, Li, Lin, Xia, Jin, Wang, Yang, Bing, Lei, Su, Wang, Wang, Wang, Ren, Yang, Li, Bai, Du, Li, Lin, Nie, Wang, Zhang, Wang, Ge, Fang, Fang, Fang, Li, Zhang, Chen, Li, Tang, Wang, Xu, Zhang, Wang, Wang, Deng, Gao, Hu, Li, Sui, Wang, Xiao, Zhang, Zhou, Chen, Cheng, Feng, Liang, Liu, and Zhang]{an2026apodex11scalingagentic}
B.~An, B.~Li, B.~Wang, B.~Zhang, B.~L. Wang, C.~Feng, C.~Wei, C.~Xue, C.~Zhang, D.~Ng, D.~Ye, E.~Min, F.~Chen, F.~Liu, F.~Yang, F.~Ye, G.~Sun, H.~Ji, H.~Xu, H.~Yang, H.~Ye, H.~Zhang, H.~Zhao, J.~Li, J.~Lin, J.~Xia, K.~Jin, K.~Wang, K.~Yang, L.~Bing, L.~Lei, L.~Su, Le. Wang, Lu. Wang, N.~Wang, Q.~Ren, Q.~Yang, R.~Li, S.~Bai, S.~Du, S.~Li, S.~Lin, S.~Nie, S.~Wang, S.~Zhang, S.~Z. Wang, T.~Ge, Ta.~Q. Fang, Ti.~Q. Fang, W.~Fang, W.~Li, W.~Zhang, X.~Chen, X.~Li, X.~Tang, X.~Wang, X.~Xu, X.~Zhang, X.~Q. Wang, X.~Y. Wang, Y.~Deng, Y.~Gao, Y.~Hu, Y.~Li, Y.~Sui, Y.~Wang, Y.~Xiao, Y.~Zhang, Y.~Zhou, Z.~Chen, Z.~Cheng, Z.~Feng, Z.~Liang, Z.~Liu, and Z.~Zhang.
\newblock {Apodex 1.1: Scaling Agentic Intelligence for Complex Work}, 2026.
\newblock URL \url{https://arxiv.org/abs/2608.23283}.

\bibitem[Aryabumi et~al.(2024)Aryabumi, Su, Ma, Morisot, Zhang, Locatelli, Fadaee, Üstün, and Hooker]{aryabumi2024codecodeexploringimpact}
Viraat Aryabumi, Yixuan Su, Raymond Ma, Adrien Morisot, Ivan Zhang, Acyr Locatelli, Marzieh Fadaee, Ahmet Üstün, and Sara Hooker.
\newblock To code, or not to code? exploring impact of code in pre-training, 2024.
\newblock URL \url{https://arxiv.org/abs/2408.10914}.

\bibitem[Bandel et~al.(2026)Bandel, Yehudai, Eden, Sagron, Perlitz, Venezian, Razinkov, Ergas, Ifergan, Shlomov, Jacovi, Choshen, Ein-Dor, Katz, and Shmueli-Scheuer]{bandel2026generalagentevaluation}
Elron Bandel, Asaf Yehudai, Lilach Eden, Yehoshua Sagron, Yotam Perlitz, Elad Venezian, Natalia Razinkov, Natan Ergas, Shlomit~Shachor Ifergan, Segev Shlomov, Michal Jacovi, Leshem Choshen, Liat Ein-Dor, Yoav Katz, and Michal Shmueli-Scheuer.
\newblock {General Agent Evaluation}, 2026.
\newblock URL \url{https://arxiv.org/abs/2602.22953}.

\bibitem[Bertsch et~al.(2025)Bertsch, Pratapa, Mitamura, Neubig, and Gormley]{bertsch2025oolongevaluatinglongcontext}
Amanda Bertsch, Adithya Pratapa, Teruko Mitamura, Graham Neubig, and Matthew~R. Gormley.
\newblock {Oolong: Evaluating Long Context Reasoning and Aggregation Capabilities}, 2025.
\newblock URL \url{https://arxiv.org/abs/2511.02817}.

\bibitem[Cao et~al.(2026)Cao, Yin, Dhingra, and Zhou]{cao2026codingagentseffectivelongcontext}
Weili Cao, Xunjian Yin, Bhuwan Dhingra, and Shuyan Zhou.
\newblock Coding agents are effective long-context processors, 2026.
\newblock URL \url{https://arxiv.org/abs/2603.20432}.

\bibitem[Cemri et~al.(2025)Cemri, Pan, Yang, Agrawal, Chopra, Tiwari, Keutzer, Parameswaran, Klein, Ramchandran, Zaharia, Gonzalez, and Stoica]{cemri2025multiagentllmsystemsfail}
Mert Cemri, Melissa~Z. Pan, Shuyi Yang, Lakshya~A. Agrawal, Bhavya Chopra, Rishabh Tiwari, Kurt Keutzer, Aditya Parameswaran, Dan Klein, Kannan Ramchandran, Matei Zaharia, Joseph~E. Gonzalez, and Ion Stoica.
\newblock {Why Do Multi-Agent LLM Systems Fail?}, 2025.
\newblock URL \url{https://arxiv.org/abs/2503.13657}.

\bibitem[Chen et~al.(2026)Chen, Huang, Hu, Shi, Li, and Zhou]{chen2026sandboxedcodingagentscompetitive}
Dongping Chen, Xuanao Huang, Zhihan Hu, Qingyuan Shi, Dianqi Li, and Tianyi Zhou.
\newblock Sandboxed coding agents are competitive omni-modal task solvers, 2026.
\newblock URL \url{https://arxiv.org/abs/2606.00579}.

\bibitem[Chen et~al.(2023)Chen, Ma, Wang, and Cohen]{chen2023programthoughtspromptingdisentangling}
Wenhu Chen, Xueguang Ma, Xinyi Wang, and William~W. Cohen.
\newblock {Program of Thoughts Prompting: Disentangling Computation from Reasoning for Numerical Reasoning Tasks}, 2023.
\newblock URL \url{https://arxiv.org/abs/2211.12588}.

\bibitem[Clemedtson \& Shi(2025)Clemedtson and Shi]{clemedtson2025graphraftretrievalaugmentedfinetuning}
Alfred Clemedtson and Borun Shi.
\newblock {GraphRAFT: Retrieval Augmented Fine-Tuning for Knowledge Graphs on Graph Databases}, 2025.
\newblock URL \url{https://arxiv.org/abs/2504.05478}.

\bibitem[Dai et~al.(2026)Dai, Hu, Chen, Li, Jin, Zhang, Li, Shang, and Qi]{dai2026elaipbenchbenchmarkexpertlevelartificial}
Xinbang Dai, Huikang Hu, Yongrui Chen, Jiaqi Li, Rihui Jin, Yuyang Zhang, Xiaoguang Li, Lifeng Shang, and Guilin Qi.
\newblock {ELAIPBench: A Benchmark for Expert-Level Artificial Intelligence Paper Understanding}, 2026.
\newblock URL \url{https://arxiv.org/abs/2510.10549}.

\bibitem[Du et~al.(2026)Du, Hong, Kwan, Saxena, Titov, Minervini, and Allaway]{du2026analyzingllminstructionoptimization}
Xiaotang Du, Giwon Hong, Wai-Chung Kwan, Rohit Saxena, Ivan Titov, Pasquale Minervini, and Emily Allaway.
\newblock {Analyzing LLM Instruction Optimization for Tabular Fact Verification}, 2026.
\newblock URL \url{https://arxiv.org/abs/2602.17937}.

\bibitem[Fatemi et~al.(2024)Fatemi, Kazemi, Tsitsulin, Malkan, Yim, Palowitch, Seo, Halcrow, and Perozzi]{fatemi2024testtimebenchmarkevaluating}
Bahare Fatemi, Mehran Kazemi, Anton Tsitsulin, Karishma Malkan, Jinyeong Yim, John Palowitch, Sungyong Seo, Jonathan Halcrow, and Bryan Perozzi.
\newblock {Test of Time: A Benchmark for Evaluating LLMs on Temporal Reasoning}, 2024.
\newblock URL \url{https://arxiv.org/abs/2406.09170}.

\bibitem[Feng et~al.(2026)Feng, Lv, Ye, Wang, Huo, Yu, Xu, Zhang, Bai, He, and Li]{feng2026earthagentunlockinglandscapeearth}
Peilin Feng, Zhutao Lv, Junyan Ye, Xiaolei Wang, Xinjie Huo, Jinhua Yu, Wanghan Xu, Wenlong Zhang, Lei Bai, Conghui He, and Weijia Li.
\newblock {Earth-Agent: Unlocking the Full Landscape of Earth Observation with Agents}, 2026.
\newblock URL \url{https://arxiv.org/abs/2509.23141}.

\bibitem[Gao et~al.(2023)Gao, Madaan, Zhou, Alon, Liu, Yang, Callan, and Neubig]{gao2023palprogramaidedlanguagemodels}
Luyu Gao, Aman Madaan, Shuyan Zhou, Uri Alon, Pengfei Liu, Yiming Yang, Jamie Callan, and Graham Neubig.
\newblock {PAL: Program-aided Language Models}, 2023.
\newblock URL \url{https://arxiv.org/abs/2211.10435}.

\bibitem[Gao et~al.(2025)Gao, Li, Liu, Yu, Wang, Lin, and Lai]{gao2025singleagentmultiagentsystemsboth}
Mingyan Gao, Yanzi Li, Banruo Liu, Yifan Yu, Phillip Wang, Ching-Yu Lin, and Fan Lai.
\newblock Single-agent or multi-agent systems? why not both?, 2025.
\newblock URL \url{https://arxiv.org/abs/2505.18286}.

\bibitem[Guo et~al.(2026)Guo, Li, Liu, Gong, Liu, Chen, and Zhang]{guo2026astraadaptivesemantictree}
Xiaoke Guo, Songze Li, Zhiqiang Liu, Zhaoyan Gong, Yuanxiang Liu, Huajun Chen, and Wen Zhang.
\newblock {ASTRA: Adaptive Semantic Tree Reasoning Architecture for Complex Table Question Answering}, 2026.
\newblock URL \url{https://arxiv.org/abs/2604.08999}.

\bibitem[Han et~al.(2026)Han, Fan, Zhao, Wang, and Qin]{han2026gsemgraphbasedselfevolvingmemory}
Xiao Han, Yuzheng Fan, Sendong Zhao, Haochun Wang, and Bing Qin.
\newblock {GSEM: Graph-based Self-Evolving Memory for Experience Augmented Clinical Reasoning}, 2026.
\newblock URL \url{https://arxiv.org/abs/2603.22096}.

\bibitem[{Harbor Framework Team}(2026)]{Harbor_Framework}
{Harbor Framework Team}.
\newblock {Harbor: A framework for evaluating and optimizing agents and models in container environments}, 2026.
\newblock URL \url{https://doi.org/10.5281/zenodo.20953922}.

\bibitem[Hou et~al.(2019)Hou, Jochim, Gleize, Bonin, and Ganguly]{hou-etal-2019-identification}
Yufang Hou, Charles Jochim, Martin Gleize, Francesca Bonin, and Debasis Ganguly.
\newblock Identification of tasks, datasets, evaluation metrics, and numeric scores for scientific leaderboards construction.
\newblock In Anna Korhonen, David Traum, and Llu{\'i}s M{\`a}rquez (eds.), \emph{Proceedings of the 57th Annual Meeting of the Association for Computational Linguistics}, pp.\  5203--5213, Florence, Italy, July 2019. Association for Computational Linguistics.
\newblock \doi{10.18653/v1/P19-1513}.
\newblock URL \url{https://aclanthology.org/P19-1513/}.

\bibitem[Huang et~al.(2025{\natexlab{a}})Huang, Tang, Hu, Jiang, Zheng, Ge, Wang, and Wang]{Huang_2025}
Chenyu Huang, Zhengyang Tang, Shixi Hu, Ruoqing Jiang, Xin Zheng, Dongdong Ge, Benyou Wang, and Zizhuo Wang.
\newblock {ORLM: A Customizable Framework in Training Large Models for Automated Optimization Modeling}.
\newblock \emph{Operations Research}, 73\penalty0 (6):\penalty0 2986–3009, November 2025{\natexlab{a}}.
\newblock ISSN 1526-5463.
\newblock \doi{10.1287/opre.2024.1233}.
\newblock URL \url{http://dx.doi.org/10.1287/opre.2024.1233}.

\bibitem[Huang et~al.(2025{\natexlab{b}})Huang, Zhang, Wang, Qu, Lu, Roohani, Li, Qiu, Li, Zhang, Yin, Marwaha, Carter, Zhou, Wheeler, Bernstein, Wang, He, Zhou, Snyder, Cong, Regev, and Leskovec]{Huang2025.05.30.656746}
Kexin Huang, Serena Zhang, Hanchen Wang, Yuanhao Qu, Yingzhou Lu, Yusuf Roohani, Ryan Li, Lin Qiu, Gavin Li, Junze Zhang, Di~Yin, Shruti Marwaha, Jennefer~N. Carter, Xin Zhou, Matthew Wheeler, Jonathan~A. Bernstein, Mengdi Wang, Peng He, Jingtian Zhou, Michael Snyder, Le~Cong, Aviv Regev, and Jure Leskovec.
\newblock {Biomni: A General-Purpose Biomedical AI Agent}.
\newblock \emph{bioRxiv}, 2025{\natexlab{b}}.
\newblock \doi{10.1101/2025.05.30.656746}.
\newblock URL \url{https://www.biorxiv.org/content/early/2025/06/02/2025.05.30.656746}.

\bibitem[Jimenez et~al.(2024)Jimenez, Yang, Wettig, Yao, Pei, Press, and Narasimhan]{jimenez2024swebenchlanguagemodelsresolve}
Carlos~E. Jimenez, John Yang, Alexander Wettig, Shunyu Yao, Kexin Pei, Ofir Press, and Karthik Narasimhan.
\newblock {SWE-bench: Can Language Models Resolve Real-World GitHub Issues?}, 2024.
\newblock URL \url{https://arxiv.org/abs/2310.06770}.

\bibitem[Kapoor et~al.(2024)Kapoor, Stroebl, Siegel, Nadgir, and Narayanan]{kapoor2024aiagentsmatter}
Sayash Kapoor, Benedikt Stroebl, Zachary~S. Siegel, Nitya Nadgir, and Arvind Narayanan.
\newblock {AI Agents That Matter}, 2024.
\newblock URL \url{https://arxiv.org/abs/2407.01502}.

\bibitem[Kapoor et~al.(2025)Kapoor, Stroebl, Kirgis, Nadgir, Siegel, Wei, Xue, Chen, Chen, Utpala, Ndzomga, Oruganty, Luskin, Liu, Yu, Arora, Hahm, Trivedi, Sun, Lee, Jin, Mai, Zhou, Zhu, Bommasani, Kang, Song, Henderson, Su, Liang, and Narayanan]{kapoor2025holisticagentleaderboardmissing}
Sayash Kapoor, Benedikt Stroebl, Peter Kirgis, Nitya Nadgir, Zachary~S Siegel, Boyi Wei, Tianci Xue, Ziru Chen, Felix Chen, Saiteja Utpala, Franck Ndzomga, Dheeraj Oruganty, Sophie Luskin, Kangheng Liu, Botao Yu, Amit Arora, Dongyoon Hahm, Harsh Trivedi, Huan Sun, Juyong Lee, Tengjun Jin, Yifan Mai, Yifei Zhou, Yuxuan Zhu, Rishi Bommasani, Daniel Kang, Dawn Song, Peter Henderson, Yu~Su, Percy Liang, and Arvind Narayanan.
\newblock {Holistic Agent Leaderboard: The Missing Infrastructure for AI Agent Evaluation}, 2025.
\newblock URL \url{https://arxiv.org/abs/2510.11977}.

\bibitem[Kardas et~al.(2020)Kardas, Czapla, Stenetorp, Ruder, Riedel, Taylor, and Stojnic]{kardas-etal-2020-axcell}
Marcin Kardas, Piotr Czapla, Pontus Stenetorp, Sebastian Ruder, Sebastian Riedel, Ross Taylor, and Robert Stojnic.
\newblock {AxCell}: Automatic extraction of results from machine learning papers.
\newblock In Bonnie Webber, Trevor Cohn, Yulan He, and Yang Liu (eds.), \emph{Proceedings of the 2020 Conference on Empirical Methods in Natural Language Processing ({EMNLP})}, pp.\  8580--8594, Online, November 2020. Association for Computational Linguistics.
\newblock \doi{10.18653/v1/2020.emnlp-main.692}.
\newblock URL \url{https://aclanthology.org/2020.emnlp-main.692/}.

\bibitem[Kim et~al.(2026)Kim, Gu, Park, Park, Schmidgall, Heydari, Yan, Zhang, Zhuang, Liu, Malhotra, Liang, Park, Yang, Xu, Du, Patel, Althoff, McDuff, and Liu]{kim2026sciencescalingagentsystems}
Yubin Kim, Ken Gu, Chanwoo Park, Chunjong Park, Samuel Schmidgall, A.~Ali Heydari, Yao Yan, Zhihan Zhang, Yuchen Zhuang, Yun Liu, Mark Malhotra, Paul~Pu Liang, Hae~Won Park, Yuzhe Yang, Xuhai Xu, Yilun Du, Shwetak Patel, Tim Althoff, Daniel McDuff, and Xin Liu.
\newblock {Towards a Science of Scaling Agent Systems}, 2026.
\newblock URL \url{https://arxiv.org/abs/2512.08296}.

\bibitem[Kinney et~al.(2025)Kinney, Anastasiades, Authur, Beltagy, Bragg, Buraczynski, Cachola, Candra, Chandrasekhar, Cohan, Crawford, Downey, Dunkelberger, Etzioni, Evans, Feldman, Gorney, Graham, Hu, Huff, King, Kohlmeier, Kuehl, Langan, Lin, Liu, Lo, Lochner, MacMillan, Murray, Newell, Rao, Rohatgi, Sayre, Shen, Singh, Soldaini, Subramanian, Tanaka, Wade, Wagner, Wang, Wilhelm, Wu, Yang, Zamarron, Zuylen, and Weld]{kinney2025semanticscholaropendata}
Rodney Kinney, Chloe Anastasiades, Russell Authur, Iz~Beltagy, Jonathan Bragg, Alexandra Buraczynski, Isabel Cachola, Stefan Candra, Yoganand Chandrasekhar, Arman Cohan, Miles Crawford, Doug Downey, Jason Dunkelberger, Oren Etzioni, Rob Evans, Sergey Feldman, Joseph Gorney, David Graham, Fangzhou Hu, Regan Huff, Daniel King, Sebastian Kohlmeier, Bailey Kuehl, Michael Langan, Daniel Lin, Haokun Liu, Kyle Lo, Jaron Lochner, Kelsey MacMillan, Tyler Murray, Chris Newell, Smita Rao, Shaurya Rohatgi, Paul Sayre, Zejiang Shen, Amanpreet Singh, Luca Soldaini, Shivashankar Subramanian, Amber Tanaka, Alex~D. Wade, Linda Wagner, Lucy~Lu Wang, Chris Wilhelm, Caroline Wu, Jiangjiang Yang, Angele Zamarron, Madeleine~Van Zuylen, and Daniel~S. Weld.
\newblock {The Semantic Scholar Open Data Platform}, 2025.
\newblock URL \url{https://arxiv.org/abs/2301.10140}.

\bibitem[Li et~al.(2026)Li, Li, Yu, Zhang, and Zhou]{li2026newrolerelevanceguiding}
Jiangnan Li, Yuqing Li, Mo~Yu, Jinchao Zhang, and Jie Zhou.
\newblock {A New Role for Relevance: Guiding Corpus Interaction in Agentic Search}, 2026.
\newblock URL \url{https://arxiv.org/abs/2607.24223}.

\bibitem[Lian et~al.(2026)Lian, Sun, Chen, Zhang, Qin, and Teo]{lian2026reloopstructuredmodelingbehavioral}
Junbo~Jacob Lian, Yujun Sun, Huiling Chen, Chaoyu Zhang, Hanzhang Qin, and Chung-Piaw Teo.
\newblock {ReLoop: Structured Modeling and Behavioral Verification for Reliable LLM-Based Optimization}, 2026.
\newblock URL \url{https://arxiv.org/abs/2602.15983}.

\bibitem[Liu et~al.(2026)Liu, Jiang, Farook, Sanchez, Pena, and Lam]{liu2026datastormdeepresearchlargescale}
Shicheng Liu, Yucheng Jiang, Sajid Farook, Camila~Nicollier Sanchez, David Fernando~Castro Pena, and Monica~S. Lam.
\newblock {DataSTORM: Deep Research on Large-Scale Databases using Exploratory Data Analysis and Data Storytelling}, 2026.
\newblock URL \url{https://arxiv.org/abs/2604.06474}.

\bibitem[Lu et~al.(2023)Lu, Pan, Liu, Nakov, and Kan]{lu2023scitabchallengingbenchmarkcompositional}
Xinyuan Lu, Liangming Pan, Qian Liu, Preslav Nakov, and Min-Yen Kan.
\newblock {SCITAB: A Challenging Benchmark for Compositional Reasoning and Claim Verification on Scientific Tables}, 2023.
\newblock URL \url{https://arxiv.org/abs/2305.13186}.

\bibitem[Meng et~al.(2026)Meng, Sun, Parekh, and Han]{meng2026ensiragentitystructureindexedretrievalaugmentedgeneration}
Xuanyu Meng, Jiashuo Sun, Jash~Rajesh Parekh, and Jiawei Han.
\newblock {EnSI-RAG: Entity-Structure-Indexed Retrieval-Augmented Generation for Long-Document Question Answering}, 2026.
\newblock URL \url{https://arxiv.org/abs/2608.21252}.

\bibitem[Merrill et~al.(2026)Merrill, Shaw, Carlini, Li, Raj, Bercovich, Shi, Shin, Walshe, Buchanan, Shen, Ye, Lin, Poulos, Wang, Nezhurina, Jitsev, Lu, Mastromichalakis, Xu, Chen, Liu, Zhang, Chen, Kashyap, Uslu, Li, Wu, Yan, Bian, Sharma, Sun, Dillmann, Anand, Lanpouthakoun, Koopah, Hu, Guha, Dreiman, Zhu, Krauth, Zhong, Muennighoff, Amanfu, Tan, Pimpalgaonkar, Aggarwal, Lin, Lan, Zhao, Liang, Wang, Wang, Zhou, Heineman, Liu, Trivedi, Yang, Lin, Shetty, Yang, Omi, Raoof, Li, Zhuo, Lin, Dai, Wang, Chai, Zhou, Wahdany, She, Hu, Dong, Zhu, Cui, Saiyed, Kolbeinsson, Hu, Rytting, Marten, Wang, Dimakis, Konwinski, and Schmidt]{merrill2026terminalbenchbenchmarkingagentshard}
Mike~A. Merrill, Alexander~G. Shaw, Nicholas Carlini, Boxuan Li, Harsh Raj, Ivan Bercovich, Lin Shi, Jeong~Yeon Shin, Thomas Walshe, E.~Kelly Buchanan, Junhong Shen, Guanghao Ye, Haowei Lin, Jason Poulos, Maoyu Wang, Marianna Nezhurina, Jenia Jitsev, Di~Lu, Orfeas~Menis Mastromichalakis, Zhiwei Xu, Zizhao Chen, Yue Liu, Robert Zhang, Leon~Liangyu Chen, Anurag Kashyap, Jan-Lucas Uslu, Jeffrey Li, Jianbo Wu, Minghao Yan, Song Bian, Vedang Sharma, Ke~Sun, Steven Dillmann, Akshay Anand, Andrew Lanpouthakoun, Bardia Koopah, Changran Hu, Etash Guha, Gabriel H.~S. Dreiman, Jiacheng Zhu, Karl Krauth, Li~Zhong, Niklas Muennighoff, Robert Amanfu, Shangyin Tan, Shreyas Pimpalgaonkar, Tushar Aggarwal, Xiangning Lin, Xin Lan, Xuandong Zhao, Yiqing Liang, Yuanli Wang, Zilong Wang, Changzhi Zhou, David Heineman, Hange Liu, Harsh Trivedi, John Yang, Junhong Lin, Manish Shetty, Michael Yang, Nabil Omi, Negin Raoof, Shanda Li, Terry~Yue Zhuo, Wuwei Lin, Yiwei Dai, Yuxin Wang, Wenhao Chai, Shang Zhou, Dariush Wahdany, Ziyu She, Jiaming Hu, Zhikang Dong, Yuxuan Zhu, Sasha Cui, Ahson Saiyed, Arinbjörn Kolbeinsson, Jesse Hu, Christopher~Michael Rytting, Ryan Marten, Yixin Wang, Alex Dimakis, Andy Konwinski, and Ludwig Schmidt.
\newblock Terminal-bench: Benchmarking agents on hard, realistic tasks in command line interfaces, 2026.
\newblock URL \url{https://arxiv.org/abs/2601.11868}.

\bibitem[Mialon et~al.(2023)Mialon, Fourrier, Swift, Wolf, LeCun, and Scialom]{mialon2023gaiabenchmarkgeneralai}
Grégoire Mialon, Clémentine Fourrier, Craig Swift, Thomas Wolf, Yann LeCun, and Thomas Scialom.
\newblock {GAIA: a benchmark for General AI Assistants}, 2023.
\newblock URL \url{https://arxiv.org/abs/2311.12983}.

\bibitem[Mirza et~al.(2024)Mirza, Alampara, Kunchapu, Ríos-García, Emoekabu, Krishnan, Gupta, Schilling-Wilhelmi, Okereke, Aneesh, Elahi, Asgari, Eberhardt, Elbeheiry, Gil, Greiner, Holick, Glaubitz, Hoffmann, Ibrahim, Klepsch, Köster, Kreth, Meyer, Miret, Peschel, Ringleb, Roesner, Schreiber, Schubert, Stafast, Wonanke, Pieler, Schwaller, and Jablonka]{mirza2024largelanguagemodelssuperhuman}
Adrian Mirza, Nawaf Alampara, Sreekanth Kunchapu, Martiño Ríos-García, Benedict Emoekabu, Aswanth Krishnan, Tanya Gupta, Mara Schilling-Wilhelmi, Macjonathan Okereke, Anagha Aneesh, Amir~Mohammad Elahi, Mehrdad Asgari, Juliane Eberhardt, Hani~M. Elbeheiry, María~Victoria Gil, Maximilian Greiner, Caroline~T. Holick, Christina Glaubitz, Tim Hoffmann, Abdelrahman Ibrahim, Lea~C. Klepsch, Yannik Köster, Fabian~Alexander Kreth, Jakob Meyer, Santiago Miret, Jan~Matthias Peschel, Michael Ringleb, Nicole Roesner, Johanna Schreiber, Ulrich~S. Schubert, Leanne~M. Stafast, Dinga Wonanke, Michael Pieler, Philippe Schwaller, and Kevin~Maik Jablonka.
\newblock {Are large language models superhuman chemists?}, 2024.
\newblock URL \url{https://arxiv.org/abs/2404.01475}.

\bibitem[Nair et~al.(2026)Nair, Gunsalus, Orcutt-Jahns, Rossen, Lal, De~Donno, {\c C}elik, Fletez-Brant, Xie, Bravo, and Eraslan]{Nair2026.04.06.716850}
Surag Nair, Laura Gunsalus, Brian Orcutt-Jahns, Jordan Rossen, Avantika Lal, Carlo De~Donno, Muhammed~Hasan {\c C}elik, Kipper Fletez-Brant, Xiaoman Xie, Hector~Corrada Bravo, and Gokcen Eraslan.
\newblock Agentic systems are adept at solving well-scoped, verifiable problems in computational biology.
\newblock \emph{bioRxiv}, 2026.
\newblock \doi{10.64898/2026.04.06.716850}.
\newblock URL \url{https://www.biorxiv.org/content/early/2026/04/09/2026.04.06.716850}.

\bibitem[{NexusAgent Team}(2026)]{nexusagentteam2026s1nexusagentselfevolvingagentframework}
{NexusAgent Team}.
\newblock {S1-NexusAgent: a Self-Evolving Agent Framework for Multidisciplinary Scientific Research}, 2026.
\newblock URL \url{https://arxiv.org/abs/2602.01550}.

\bibitem[Pan et~al.(2026)Pan, Arabzadeh, Cogo, Zhu, Xiong, Agrawal, Mao, Shen, Pallerla, Patel, Liu, Shi, Liu, Davis, Lacavalla, Basile, Yang, Castro, Kang, Sen, Song, Gonzalez, Stoica, Zaharia, and Ellis]{pan2026measuringagentsproduction}
Melissa~Z. Pan, Negar Arabzadeh, Riccardo Cogo, Yuxuan Zhu, Alexander Xiong, Lakshya~A Agrawal, Huanzhi Mao, Emma Shen, Sid Pallerla, Liana Patel, Shu Liu, Tianneng Shi, Xiaoyuan Liu, Jared~Quincy Davis, Emmanuele Lacavalla, Alessandro Basile, Shuyi Yang, Paul Castro, Daniel Kang, Koushik Sen, Dawn Song, Joseph~E. Gonzalez, Ion Stoica, Matei Zaharia, and Marquita Ellis.
\newblock {Measuring Agents in Production}, 2026.
\newblock URL \url{https://arxiv.org/abs/2512.04123}.

\bibitem[Park et~al.(2025)Park, Kang, Stanovsky, and Ritter]{park2025llmshelpuncoverinsights}
Jungsoo Park, Junmo Kang, Gabriel Stanovsky, and Alan Ritter.
\newblock Can llms help uncover insights about llms? a large-scale, evolving literature analysis of frontier llms, 2025.
\newblock URL \url{https://arxiv.org/abs/2502.18791}.

\bibitem[Perevalov et~al.(2022)Perevalov, Yan, Kovriguina, Jiang, Both, and Usbeck]{perevalov2022knowledgegraphquestionanswering}
Aleksandr Perevalov, Xi~Yan, Liubov Kovriguina, Longquan Jiang, Andreas Both, and Ricardo Usbeck.
\newblock Knowledge graph question answering leaderboard: A community resource to prevent a replication crisis, 2022.
\newblock URL \url{https://arxiv.org/abs/2201.08174}.

\bibitem[Polonuer et~al.(2026)Polonuer, Vittor, Arango, Noori, Clifton, Corro, and Zitnik]{polonuer2026autonomousknowledgegraphexploration}
Joaquín Polonuer, Lucas Vittor, Iñaki Arango, Ayush Noori, David~A. Clifton, Luciano~Del Corro, and Marinka Zitnik.
\newblock {Autonomous Knowledge Graph Exploration with Adaptive Breadth-Depth Retrieval}, 2026.
\newblock URL \url{https://arxiv.org/abs/2601.13969}.

\bibitem[Saha et~al.(2026)Saha, Lakshmanan, and Ng]{saha2026multiagentapproachclaimverification}
Rudra~Ranajee Saha, Laks V.~S. Lakshmanan, and Raymond~T. Ng.
\newblock {A Multi-Agent Approach for Claim Verification from Tabular Data Documents}, 2026.
\newblock URL \url{https://arxiv.org/abs/2604.17225}.

\bibitem[{\c{S}}ahinu{\c{c}} et~al.(2024){\c{S}}ahinu{\c{c}}, Tran, Grishina, Hou, Chen, and Gurevych]{sahinuc-etal-2024-efficient}
Furkan {\c{S}}ahinu{\c{c}}, Thy~Thy Tran, Yulia Grishina, Yufang Hou, Bei Chen, and Iryna Gurevych.
\newblock Efficient performance tracking: Leveraging large language models for automated construction of scientific leaderboards.
\newblock In Yaser Al-Onaizan, Mohit Bansal, and Yun-Nung Chen (eds.), \emph{Proceedings of the 2024 Conference on Empirical Methods in Natural Language Processing}, pp.\  7963--7977, Miami, Florida, USA, November 2024. Association for Computational Linguistics.
\newblock \doi{10.18653/v1/2024.emnlp-main.453}.
\newblock URL \url{https://aclanthology.org/2024.emnlp-main.453/}.

\bibitem[Sahu et~al.(2025)Sahu, Puri, Rodriguez, Abaskohi, Chegini, Drouin, Taslakian, Zantedeschi, Lacoste, Vazquez, Chapados, Pal, Mudumba, and Laradji]{sahu2025insightbenchevaluatingbusinessanalytics}
Gaurav Sahu, Abhay Puri, Juan Rodriguez, Amirhossein Abaskohi, Mohammad Chegini, Alexandre Drouin, Perouz Taslakian, Valentina Zantedeschi, Alexandre Lacoste, David Vazquez, Nicolas Chapados, Christopher Pal, Sai~Rajeswar Mudumba, and Issam~Hadj Laradji.
\newblock {InsightBench: Evaluating Business Analytics Agents Through Multi-Step Insight Generation}, 2025.
\newblock URL \url{https://arxiv.org/abs/2407.06423}.

\bibitem[Shao et~al.(2026)Shao, Tang, Sohn, Chen, Liao, Zhang, Xiang, Wu, Zhao, Wu, Shi, Cohan, and Gerstein]{shao2026medicalagentsbenchcomplexmedicalreasoning}
Yanjun Shao, Xiangru Tang, Jiwoong Sohn, Jiapeng Chen, Yuxuan Liao, Jiayi Zhang, Jinyu Xiang, Fang Wu, Yilun Zhao, Chenglin Wu, Wenqi Shi, Arman Cohan, and Mark Gerstein.
\newblock {MedicalAgentsBench for Complex Medical Reasoning: Comparing Internalized Reasoning Models versus Externalized Agent-based Frameworks}, 2026.
\newblock URL \url{https://arxiv.org/abs/2503.07459}.

\bibitem[Shu et~al.(2026)Shu, Jonnalagedda, Gao, Gutiérrez, Qi, Das, Sun, and Su]{shu2026rememreasoningepisodicmemory}
Yiheng Shu, Saisri~Padmaja Jonnalagedda, Xiang Gao, Bernal~Jiménez Gutiérrez, Weijian Qi, Kamalika Das, Huan Sun, and Yu~Su.
\newblock {REMem: Reasoning with Episodic Memory in Language Agent}, 2026.
\newblock URL \url{https://arxiv.org/abs/2602.13530}.

\bibitem[Soni et~al.(2025)Soni, Li, Wang, Chen, and Neubig]{soni2025codingagentsmultimodalbrowsing}
Aditya~Bharat Soni, Boxuan Li, Xingyao Wang, Valerie Chen, and Graham Neubig.
\newblock Coding agents with multimodal browsing are generalist problem solvers, 2025.
\newblock URL \url{https://arxiv.org/abs/2506.03011}.

\bibitem[Su et~al.(2025)Su, Yen, Xia, Shi, Muennighoff, Wang, Liu, Shi, Siegel, Tang, Sun, Yoon, Arik, Chen, and Yu]{su2025brightrealisticchallengingbenchmark}
Hongjin Su, Howard Yen, Mengzhou Xia, Weijia Shi, Niklas Muennighoff, {Han-yu} Wang, Haisu Liu, Quan Shi, Zachary~S. Siegel, Michael Tang, Ruoxi Sun, Jinsung Yoon, Sercan~O. Arik, Danqi Chen, and Tao Yu.
\newblock {BRIGHT: A Realistic and Challenging Benchmark for Reasoning-Intensive Retrieval}, 2025.
\newblock URL \url{https://arxiv.org/abs/2407.12883}.

\bibitem[Sun \& Chen(2026)Sun and Chen]{sun2026cacheragsemanticcachingretrievalaugmented}
Yushi Sun and Lei Chen.
\newblock {CacheRAG: A Semantic Caching System for Retrieval-Augmented Generation in Knowledge Graph Question Answering}, 2026.
\newblock URL \url{https://arxiv.org/abs/2604.26176}.

\bibitem[Tang et~al.(2025)Tang, Niu, Zhou, Li, Zhou, Wang, Li, Zhang, and Wu]{tang2025straptorllmpoweredsemistructuredtable}
Zirui Tang, Boyu Niu, Xuanhe Zhou, Boxiu Li, Wei Zhou, Jiannan Wang, Guoliang Li, Xinyi Zhang, and Fan Wu.
\newblock {ST-Raptor: LLM-Powered Semi-Structured Table Question Answering}, 2025.
\newblock URL \url{https://arxiv.org/abs/2508.18190}.

\bibitem[Tao et~al.(2026)Tao, Wang, Song, Luo, Liu, and Liu]{tao2026graspplanguidedgraphretrieval}
Yicheng Tao, Yiqun Wang, Xiangchen Song, Xin Luo, Kai Liu, and Jie Liu.
\newblock {GRASP: Plan-Guided Graph Retrieval with Adaptive Fusion and Reranking on Semi-Structured Knowledge Bases}, 2026.
\newblock URL \url{https://arxiv.org/abs/2605.30237}.

\bibitem[Timmer et~al.(2025)Timmer, Hou, and Wan]{Timmer_2025}
Roelien~C. Timmer, Yufang Hou, and Stephen Wan.
\newblock A position paper on the automatic generation of machine learning leaderboards.
\newblock In \emph{Proceedings of the 2025 Conference on Empirical Methods in Natural Language Processing}, pp.\  30749–30772. Association for Computational Linguistics, 2025.
\newblock \doi{10.18653/v1/2025.emnlp-main.1566}.
\newblock URL \url{http://dx.doi.org/10.18653/v1/2025.emnlp-main.1566}.

\bibitem[Toles et~al.(2026)Toles, Lu, Munjal, Liu, Deng, Selig, Rindner, Li, and Yu]{toles2026mortarbenchevaluatingmortgageloan}
Matthew Toles, Yunan Lu, Manav Munjal, Bojun Liu, Yuanhao Deng, Stephanie Selig, Derek Rindner, Cheng Li, and Zhou Yu.
\newblock {MortarBench: Evaluating Mortgage Loan Origination Agents}, 2026.
\newblock URL \url{https://arxiv.org/abs/2606.19416}.

\bibitem[Wang et~al.(2026{\natexlab{a}})Wang, Lin, Hu, Jiao, Chowdhury, Chang, and Patwardhan]{wang2026frontierscienceevaluatingaisability}
Miles Wang, Robi Lin, Kat Hu, Joy Jiao, Neil Chowdhury, Ethan Chang, and Tejal Patwardhan.
\newblock {FrontierScience: Evaluating AI's Ability to Perform Expert-Level Scientific Tasks}, 2026{\natexlab{a}}.
\newblock URL \url{https://arxiv.org/abs/2601.21165}.

\bibitem[Wang et~al.(2026{\natexlab{b}})Wang, Huang, Yao, Pan, Niu, Liu, Wang, Lu, Guo, and Zhang]{wang2026agentspexagentspecificationexecution}
Pengcheng Wang, Jerry Huang, Jiarui Yao, Rui Pan, Peizhi Niu, Yaowenqi Liu, Ruida Wang, Renhao Lu, Yuwei Guo, and Tong Zhang.
\newblock {AgentSPEX: An Agent SPecification and EXecution Language}, 2026{\natexlab{b}}.
\newblock URL \url{https://arxiv.org/abs/2604.13346}.

\bibitem[Wang et~al.(2024)Wang, Chen, Yuan, Zhang, Li, Peng, and Ji]{wang2024executablecodeactionselicit}
Xingyao Wang, Yangyi Chen, Lifan Yuan, Yizhe Zhang, Yunzhu Li, Hao Peng, and Heng Ji.
\newblock {Executable Code Actions Elicit Better LLM Agents}, 2024.
\newblock URL \url{https://arxiv.org/abs/2402.01030}.

\bibitem[Wang et~al.(2025)Wang, Li, Song, Xu, Tang, Zhuge, Pan, Song, Li, Singh, Tran, Li, Ma, Zheng, Qian, Shao, Muennighoff, Zhang, Hui, Lin, Brennan, Peng, Ji, and Neubig]{wang2025openhandsopenplatformai}
Xingyao Wang, Boxuan Li, Yufan Song, Frank~F. Xu, Xiangru Tang, Mingchen Zhuge, Jiayi Pan, Yueqi Song, Bowen Li, Jaskirat Singh, Hoang~H. Tran, Fuqiang Li, Ren Ma, Mingzhang Zheng, Bill Qian, Yanjun Shao, Niklas Muennighoff, Yizhe Zhang, Binyuan Hui, Junyang Lin, Robert Brennan, Hao Peng, Heng Ji, and Graham Neubig.
\newblock {OpenHands: An Open Platform for AI Software Developers as Generalist Agents}, 2025.
\newblock URL \url{https://arxiv.org/abs/2407.16741}.

\bibitem[Wang et~al.(2026{\natexlab{c}})Wang, Cheng, Zuo, Zeng, He, Jiang, Yang, Wang, Zhao, Huang, Tian, Yuan, Zhong, Wang, Ding, Zhou, and Zhang]{wang2026naturebenchcodingagentsmatch}
Yuru Wang, Lejun Cheng, Yuxin Zuo, Sihang Zeng, Bingxiang He, Che Jiang, Junlin Yang, Yuchong Wang, Kaikai Zhao, Weifeng Huang, Kai Tian, Zhenzhao Yuan, Jincheng Zhong, Weizhi Wang, Ning Ding, Bowen Zhou, and Kaiyan Zhang.
\newblock Naturebench: Can coding agents match the published sota of nature-family papers?, 2026{\natexlab{c}}.
\newblock URL \url{https://arxiv.org/abs/2606.24530}.

\bibitem[Wu et~al.(2024)Wu, Zhao, Yasunaga, Huang, Cao, Huang, Ioannidis, Subbian, Zou, and Leskovec]{wu2024starkbenchmarkingllmretrieval}
Shirley Wu, Shiyu Zhao, Michihiro Yasunaga, Kexin Huang, Kaidi Cao, Qian Huang, Vassilis~N. Ioannidis, Karthik Subbian, James Zou, and Jure Leskovec.
\newblock {STaRK: Benchmarking LLM Retrieval on Textual and Relational Knowledge Bases}, 2024.
\newblock URL \url{https://arxiv.org/abs/2404.13207}.

\bibitem[Xia et~al.(2024)Xia, Deng, Dunn, and Zhang]{xia2024agentlessdemystifyingllmbasedsoftware}
Chunqiu~Steven Xia, Yinlin Deng, Soren Dunn, and Lingming Zhang.
\newblock {Agentless: Demystifying LLM-based Software Engineering Agents}, 2024.
\newblock URL \url{https://arxiv.org/abs/2407.01489}.

\bibitem[Xiao et~al.(2026)Xiao, Zhong, Zhu, Feng, Wang, Zhang, and Wei]{xiao2026geoforgenonparametricselfevolvingagents}
Xin Xiao, Jiang Zhong, Junnan Zhu, Yingchao Feng, Peijin Wang, Yidan Zhang, and Kaiwen Wei.
\newblock {GeoForge: Non-Parametric Self-Evolving Agents for Earth-Observation Reasoning}, 2026.
\newblock URL \url{https://arxiv.org/abs/2608.10494}.

\bibitem[Xie(2026)]{xie2026orpilotproductionorientedagenticllmforor}
Guangrui Xie.
\newblock {ORPilot: A Production-Oriented Agentic LLM-for-OR Tool for Optimization Modeling}, 2026.
\newblock URL \url{https://arxiv.org/abs/2605.02728}.

\bibitem[Xu et~al.(2025)Xu, Song, Li, Tang, Jain, Bao, Wang, Zhou, Guo, Cao, Yang, Lu, Martin, Su, Maben, Mehta, Chi, Jang, Xie, Zhou, and Neubig]{xu2025theagentcompanybenchmarkingllmagents}
Frank~F. Xu, Yufan Song, Boxuan Li, Yuxuan Tang, Kritanjali Jain, Mengxue Bao, Zora~Z. Wang, Xuhui Zhou, Zhitong Guo, Murong Cao, Mingyang Yang, Hao~Yang Lu, Amaad Martin, Zhe Su, Leander Maben, Raj Mehta, Wayne Chi, Lawrence Jang, Yiqing Xie, Shuyan Zhou, and Graham Neubig.
\newblock Theagentcompany: Benchmarking llm agents on consequential real world tasks, 2025.
\newblock URL \url{https://arxiv.org/abs/2412.14161}.

\bibitem[Yang et~al.(2024{\natexlab{a}})Yang, Jimenez, Wettig, Lieret, Yao, Narasimhan, and Press]{yang2024sweagentagentcomputerinterfacesenable}
John Yang, Carlos~E. Jimenez, Alexander Wettig, Kilian Lieret, Shunyu Yao, Karthik Narasimhan, and Ofir Press.
\newblock {SWE-agent: Agent-Computer Interfaces Enable Automated Software Engineering}, 2024{\natexlab{a}}.
\newblock URL \url{https://arxiv.org/abs/2405.15793}.

\bibitem[Yang et~al.(2024{\natexlab{b}})Yang, Sun, Xin, Sun, Bhalla, Chen, Choudhary, Gui, Jiang, Jiang, Kong, Moran, Wang, Xu, Yan, Yang, Yuan, Zha, Tang, Chen, Scheffer, Liu, Shah, Wanga, Kumar, Yih, and Dong]{yang2024cragcomprehensiverag}
Xiao Yang, Kai Sun, Hao Xin, Yushi Sun, Nikita Bhalla, Xiangsen Chen, Sajal Choudhary, Rongze~Daniel Gui, Ziran~Will Jiang, Ziyu Jiang, Lingkun Kong, Brian Moran, Jiaqi Wang, Yifan~Ethan Xu, An~Yan, Chenyu Yang, Eting Yuan, Hanwen Zha, Nan Tang, Lei Chen, Nicolas Scheffer, Yue Liu, Nirav Shah, Rakesh Wanga, Anuj Kumar, {Wen-tau} Yih, and Xin~Luna Dong.
\newblock {CRAG -- Comprehensive RAG Benchmark}, 2024{\natexlab{b}}.
\newblock URL \url{https://arxiv.org/abs/2406.04744}.

\bibitem[Yu et~al.(2026)Yu, Zhou, Dong, Barath, Staunton, Yoon, Qian, Caverlee, and Ji]{yu2026multiagentsystemshelpinformation}
Wendi Yu, Lianhao Zhou, Xiangjue Dong, Sai~Sudarshan Barath, Declan Staunton, Byung-Jun Yoon, Xiaoning Qian, James Caverlee, and Shuiwang Ji.
\newblock When do multi-agent systems help? an information bottleneck perspective, 2026.
\newblock URL \url{https://arxiv.org/abs/2607.16133}.

\bibitem[Zhang et~al.(2026{\natexlab{a}})Zhang, Gan, Wang, Jia, Gu, Chen, Zhu, Ma, Zhou, Li, and Wang]{zhang2026matscibenchbenchmarkingreasoningability}
Junkai Zhang, Jingru Gan, Xiaoxuan Wang, Zian Jia, Changquan Gu, Jianpeng Chen, Yanqiao Zhu, Mingyu~Derek Ma, Dawei Zhou, Ling Li, and Wei Wang.
\newblock {MatSciBench: Benchmarking the Reasoning Ability of Large Language Models in Materials Science}, 2026{\natexlab{a}}.
\newblock URL \url{https://arxiv.org/abs/2510.12171}.

\bibitem[Zhang et~al.(2026{\natexlab{b}})Zhang, Gao, Wu, Fan, Zhang, Ma, Yao, Qi, Jin, Ma, Xu, Yang, Wen, and Dou]{zhang2026searchosv1robustopendomaininformationseeking}
Yuyao Zhang, Junjie Gao, Zhengxian Wu, Jiaming Fan, Jin Zhang, Shihan Ma, Yao Yao, Weiran Qi, Chuyan Jin, Guiyu Ma, Xingzhong Xu, Kai Yang, Ji-Rong Wen, and Zhicheng Dou.
\newblock {SearchOS-V1: Towards Robust Open-Domain Information-Seeking Agent Collaboration}, 2026{\natexlab{b}}.
\newblock URL \url{https://arxiv.org/abs/2607.15257}.

\bibitem[Zhao et~al.(2022)Zhao, Li, Li, and Zhang]{zhao2022multihierttnumericalreasoningmulti}
Yilun Zhao, Yunxiang Li, Chenying Li, and Rui Zhang.
\newblock {MultiHiertt: Numerical Reasoning over Multi Hierarchical Tabular and Textual Data}, 2022.
\newblock URL \url{https://arxiv.org/abs/2206.01347}.

\bibitem[Zhao et~al.(2024)Zhao, Liu, Long, Zhang, Zhao, and Cohan]{zhao2024financemathknowledgeintensivemathreasoning}
Yilun Zhao, Hongjun Liu, Yitao Long, Rui Zhang, Chen Zhao, and Arman Cohan.
\newblock {FinanceMath: Knowledge-Intensive Math Reasoning in Finance Domains}, 2024.
\newblock URL \url{https://arxiv.org/abs/2311.09797}.

\bibitem[Zhu et~al.(2026)Zhu, Zhang, Zhang, Jin, Zhang, Song, Zhao, Zeng, Tang, Li, Wen, and Dou]{zhu2026gisabenchmarkgeneralinformationseeking}
Yutao Zhu, Xingshuo Zhang, Maosen Zhang, Jiajie Jin, Liancheng Zhang, Xiaoshuai Song, Kangzhi Zhao, Wencong Zeng, Ruiming Tang, Han Li, Ji-Rong Wen, and Zhicheng Dou.
\newblock {GISA: A Benchmark for General Information-Seeking Assistant}, 2026.
\newblock URL \url{https://arxiv.org/abs/2602.08543}.

\end{thebibliography}
\bibliographystyle{iclr2027_conference}

\appendix
\section{Detailed benchmark selection and SOTA identification}
\label{app:collection}

This appendix details how we selected the benchmarks and identified the comparable state of the art summarized in
Section~\ref{sec:method:collection}. We will release the evaluation code and task definitions.

\paragraph{Selection stages.}
Table~\ref{tab:funnel} gives the counts. The audit corpus holds 14{,}215 extracted result records for 562 candidate benchmarks: 556 from our automated
collection and six added by our five reviewers. Each record is one score reported for one method on one benchmark under one metric.
All records but one come from 7{,}944 papers; the remaining record comes from PutnamBench's official leaderboard. The reviewers selected 68 benchmarks after reading their extracted results,
together with the purpose-built agents to compare against, and proposed 19 more in comments. The resulting shortlist of 87 holds 115
pairs of a benchmark and a purpose-built agent; eight of its benchmarks had none yet. We built 31 benchmarks as executable
tasks: an adapter over the released data, the benchmark's own grader, and a run specification (Appendix~\ref{app:alignment}). We admitted a task only
after its grader gave the gold answer full credit and a do-nothing agent the benchmark's null floor; ArXivLean,
FigureBench, and WritingBench ship no gold answer, CritPt's gold is held by its grading service, and PPTEval's judge
gives the reference deck 0.72, so these five were admitted on an evaluator self-test instead. Twenty-five
of the 31 come from the shortlist. Six were added outside it: Biomni-Eval1 and MatSciBench, which S1-NexusAgent, our
purpose-built agent for ChemBench, also reports; InsightBench, with DataSTORM; SSTQA, which replaced HiTab under the same
purpose-built agent (ASTRA); ArXivLean from the PutnamBench entry; and MortarBench from a later search for purpose-built agents with
released code and a fixed-backbone baseline. For 20 of the 31 we could pair Codex with the purpose-built
agent on the same instances by running its released code on the shared backbone; these 20 form the
paired suite (DataSTORM's re-run scores below its published \texttt{gpt-5} predictions on InsightBench, so the
comparison with those predictions is kept as a sensitivity check, Appendix~\ref{app:s4}). Running a
released purpose-built agent on our backbone is not a reproduction of its published score. Some runs need more than a change of backbone: MoCA, on FinanceMath and MultiHiertt, runs without its unreleased
baseline proposer (MoCA$^*$); BRIGHT, CRAG, and InsightBench substitute a component that could not be obtained; and on
MedAgentsBench, Biomni-Eval1, ChemBench, and MatSciBench the purpose-built agent needs our own benchmark loader or
scorer. Table~\ref{tab:nonbackbone}, Appendix~\ref{app:s4-samples}, and the notes to Table~\ref{tab:s4-full} give the
departures that bear on each verdict.
Table~\ref{tab:exclusions} gives the reason for each of the other eleven. RareBench and LLM-SRBench are not paired, because their purpose-built agents cannot be run as published. LongBench v2 is supplementary because DeLM
released no code for it. The other eight are excluded.

\begin{table}[t]
\centering
\small
\begin{tabular}{@{}lrp{0.60\textwidth}@{}}
\toprule
Stage & $n$ & What admits a benchmark \\
\midrule
Audit corpus & 562 & Extracted published results exist (14{,}215 records); 556 from the automated collection, 6 added by the reviewers \\
Reviewer shortlist & 87 & Selected by the five reviewers after reading its results (68) or proposed in their comments (19); 115 pairs of a benchmark and a purpose-built agent, 8 benchmarks without one \\
Executable tasks & 31 & Released data, the benchmark's own grader and a run specification; gold scores correct (an evaluator self-test for five without a usable gold), a do-nothing agent scores the null floor. 25 from the shortlist, 6 added \\
Paired suite & 20 & The purpose-built agent runs from its released code on the shared backbone over Codex's instances \\
\quad Not paired & 2 & RareBench, LLM-SRBench: purpose-built agent cannot be run as published \\
\quad Supplementary & 1 & LongBench v2: purpose-built agent's code for it is unreleased \\
\quad Excluded & 8 & Table~\ref{tab:exclusions} \\
\bottomrule
\end{tabular}
\caption{Benchmark selection. Stages are not strictly nested: six executable tasks entered outside the shortlist
through their purpose-built agents or as replacements. A paired run is not a reproduction of the published score.}
\label{tab:funnel}
\end{table}

\begin{table}[t]
\centering
\scriptsize
\begin{tabular}{@{}llp{0.62\textwidth}@{}}
\toprule
Benchmark & Status & Reason \\
\midrule
RareBench & not paired & DeepRare released 1 of 6 case banks (14.8\% of cases) \\
LLM-SRBench & not paired & FunctionEvolve stops on a threshold calibrated on the ground-truth equation, not described in its paper \\
LongBench v2 & supplementary & DeLM released no LongBench v2 loader, runner or scorer \\
HiTab & replaced by SSTQA & ASTRA's HiTab score is GPT-5-judged accuracy on 1{,}412 of the 1{,}584 test questions, not HiTab's execution accuracy \\
CritPt & excluded & Purpose-built agent evolved on all 70 test problems with official-grader feedback; evolved state unreleased \\
WritingBench & excluded & The purpose-built agent's judge cannot be identified \\
PPTEval & excluded & Purpose-built agent's score has no stated evaluation set; pinned judge unavailable to us \\
FigureBench & excluded & Pinned judge unavailable; published denominators inconsistent \\
RareBench-HMS & excluded & Published bar on 86 of 88 cases; same case-bank gap as RareBench \\
S2-Bench & excluded & Purpose-built agent's answers come from fine-tuned chemistry models whose replacement would change its method \\
ArXivLean & excluded & The candidate purpose-built agent's published score is on PutnamBench; the leading ArXivLean system (AlephProver) is not publicly available \\
\bottomrule
\end{tabular}
\caption{The eleven executable benchmarks outside the paired suite.}
\label{tab:exclusions}
\end{table}

\paragraph{Screening criteria.}
The screen records whether a benchmark's requested outcome is something other than code, whether a usable
purpose-built agent has been published for it, whether papers other than the benchmark's own have evaluated it, and
whether it leaves headroom above the best published score. A purpose-built agent reported only by the benchmark's own
authors is kept and marked as such rather than discarded. Three conditions rule a benchmark out: grading that needs
human raters at scale, simulations whose wall-clock time we cannot support, and proprietary access we do not have.
Paid APIs, live web access, GPU compute, and token demand are recorded as resource requirements, not treated as
grounds for exclusion. These rules do not remove every practical selection effect from the final suite.

\paragraph{Evidence validation.}
We distinguish papers that define a benchmark from papers that only use it. Benchmark identity is resolved through
curated links, citation graphs, full-text search, and web confirmation; identities that remain unresolved go to human
review. A model-extracted label that could exclude a candidate must be backed by a verbatim quotation, which we validate
against the retrieved source. Without a valid quotation the field is recorded as unknown, and unknown evidence cannot
exclude a benchmark.

\paragraph{Search and extraction.}
This paragraph gives the details of the procedure in Section~\ref{sec:method:collection}, in its notation: a
benchmark $b$, its defining paper $p_b$, its official metrics $M_b$, the retrieved papers $P_b$, the results $E_p$
extracted from a paper $p$, and the leaderboard $L_b$. Citation retrieval uses Semantic Scholar paper
identifiers~\citep{kinney2025semanticscholaropendata}: the pipeline pages through the papers that cite $p_b$ and
adds $p_b$ itself. A full-text match on the name of $b$ and its aliases precedes model extraction and keeps 61\% of
the retrieved papers; we did not measure how many relevant papers this filter drops. From each kept citing paper,
the extractor (GPT-5.4-mini) returns one method and one score, and from $p_b$ every row of its results tables. Results that carry
a score or have low confidence are read a second time by a stronger model (GPT-5.4). Full source evidence is retained for
judgment.

In full, the procedure is as follows.
\begin{enumerate}
\item Resolve $p_b$ and the names of $b$ (its name and the aliases that papers use for it) from curated links and
a title search.
\item Read $p_b$ with a dedicated prompt that lists every metric it declares, $M_b$, each with the sentence that
defines it, its direction, and whether $p_b$ leads with it.
\item Collect the papers that cite $p_b$, and add $p_b$.
\item Keep a paper if its text, without comments and related work, contains the name of $b$ or one of its aliases.
\item From each kept citing paper $p$, extract the method it proposes and its score, with the metric as $p$ names
it and the deviations $\delta$: whether the full benchmark was used, whether the protocol was changed, whether the
method was trained on $b$, the sampling regime, and the backbone, each with a quotation; from $p_b$, extract every
row of its results tables.
\item Keep a score only if its quotation contains the number and occurs in the paper; mark each other field as
verified only if its quotation occurs in the paper.
\item Re-read each result that has a score or low confidence with a stronger model.
\item Judge for each score whether it belongs to this method, this benchmark, and this metric.
\item Type each method as multi-agent, single-agent, bare model, or human, with a quotation.
\item Locate the repository of each agent and judge from its README and files whether it implements the method.
\item Map each metric name of $b$ to the official metric in $M_b$ that it measures: the same metric under another
name, a component of one (a single split or category), an aggregate over several, or a different measure. Only
results that report an official metric itself are ranked on it.
\item Mark a row as verified if its attribution, benchmark binding, score quotation, and method name stand, and
mark a verified agent row with such a repository and an unchanged protocol as a candidate.
\item Where $b$ has an official leaderboard, find it by web search, read its table, and keep its entries apart from
the rows above, linked to the row of the same system where there is one. The leaderboard serves the author as an
additional source; its entries have no passage against which to check a number, so they are not candidates.
\end{enumerate}
Statistics on the 556 benchmarks from our automated collection show why each step of the pipeline in Section~\ref{sec:method:collection} is needed.
(1)~Only 57 of the 556 benchmarks have an official leaderboard, so we build leaderboards from papers.
(2)~Of the papers that cite a benchmark's defining paper and mention the benchmark, 61\% report no result on it, so
we keep the papers that report a result.
(3)~Of the extracted results whose supporting quotation occurs in the source paper, 16\% belong to another method,
benchmark, or metric, are not scores, or cannot be attributed, so we use a second pass to check attribution.
(4)~Across benchmarks, results appear under a median of six metric names, with as many as 318 names for one
benchmark, so we map these names to the official metrics.
(5)~About half the papers reporting a result give several evaluation settings, of which a leaderboard keeps one,
while 69\% of all results do not say whether the full benchmark was used and a further 16\% state a subset, so we
record deviations from the official setting and require the exact subset used in a comparison to be documented.
(6)~Of 3{,}344 verified agent results, only 21\% have a repository judged to implement the reported method, and
candidate agents exist on only 187 of the 556 benchmarks, so we require released code when selecting comparable
agents from this pool. The literature also keeps changing: within about two months of retrieval, the defining
papers of the benchmarks we compare on had gained 18\% more citing papers, so we identify the state of the art at
the time of comparison. Four of the 17 purpose-built agents in Table~\ref{tab:l4l} were first released after we fixed
our candidate SOTA agents in July 2026: SearchOS (GISA) on 16 July, RARG (BRIGHT) on 27 July, EnSI-RAG (OOLONG) on 21
August, and FrontierAgent (FrontierScience) on 24 August (dates refer to the first arXiv versions). On OOLONG and
FrontierScience, these newly released agents replaced the agents we had selected earlier.

\paragraph{Score provenance and attribution.}
Every leaderboard row records the method, the score with the quotation and source that support it, and the
metric as the paper names it (98\% of rows). The other fields are filled only where the paper states them: the
backbone model on 41\% of rows, whether the full benchmark or a subset was evaluated on 31\%, and whether the
score is a single run, a mean, or a best of several runs on 19\%. No field records the name of the split or
the number of evaluated instances, so the frame of a selected score is established from its paper when the
agent is designated. Mechanical quotation checks do not guarantee
correct attribution: an automatic check of the 1{,}406 rows extracted for the
highest-priority benchmarks judged 56 to belong to another method, 33 to another benchmark, 6 to another metric and 2 not
to be scores, and could not decide 12, although every one had passed the mechanical quotation check.
Candidate SOTA claims therefore require source-table attribution and an adversarial search for
a stronger claim. Official leaderboards are checked for denominator and protocol consistency.
A later claim replaces the reference only if it is stronger under the same scoring rule
(Table~\ref{tab:stronger}).
The records separate the best score on the full benchmark from the best score in any setting (a subset, split, or
other protocol), and they keep agent, bare-model, and classical-system reference scores apart.

\paragraph{Comparable state of the art.}
We treat a published agentic system as comparable when (i) its released implementation can be instantiated with
Codex's backbone model, and we declare every component we had to restore, substitute, or run without (notes to
Table~\ref{tab:s4-full}); (ii) its paper reports a score on the benchmark's own instances and answer key, on the
full set or on a stated subset or split, and we score Codex on the same instances; (iii) its gains come from its
agentic framework design: systems whose advantage comes from parameter-level changes, such as a model trained or
fine-tuned by their authors, are not comparable, whereas components fitted to labeled benchmark data without
changing model parameters, such as the optimized instruction of SciTab's CoT+MIPROv2, are; we re-fit
such components on Codex's backbone and report their overlap with the scored instances; (iv) it is an agent or
pipeline, not a bare-model baseline; and (v) its score is checked against the table that prints it, or against the
printed cells or released per-instance results it is computed from. Among the comparable systems we found, we designate the highest-scoring one whose release we could run. When a
benchmark's own paper introduces an agent, that agent is the comparable SOTA if it meets these conditions and no
stronger comparable agent has been published. For example, EarthBench's paper introduces Earth-Agent, which reports
66.0; GeoForge later reports 77.1 on the same benchmark but releases no code (Table~\ref{tab:stronger}), so
Earth-Agent is the comparable SOTA. MortarBench's CRIT is likewise introduced by the benchmark's own paper. On BRIGHT, Figure~\ref{fig:main-results} shows RARG+, the strongest configuration in RARG's paper, whose
entry-point module was never released; Table~\ref{tab:l4l} re-runs RARG.

\paragraph{Stronger published results we did not use.}
Table~\ref{tab:stronger} lists the
higher figures that other methods report on the same benchmark version and metric, and why we did not use them.
We do not list figures on a changed benchmark (rewritten or re-annotated instances, derived tasks, or other
metrics), other configurations of the purpose-built agent itself, or single-subset cells. For the other 15 benchmarks we found no higher figure of this kind.

\begin{table}[h]
\centering
\footnotesize
\caption{Higher figures that other methods report on the same benchmark, and why each is not our purpose-built agent.
$\ddagger$: our average of published per-subset cells over the subsets our row uses.}
\label{tab:stronger}
\newcommand{\rrcell}{\raggedright\hspace{0pt}}
\begin{tabular}{@{}p{2.3cm}p{2.2cm}p{3.5cm}p{4.5cm}@{}}
\toprule
\rrcell Benchmark & \rrcell Our purpose-built agent & \rrcell Higher figure & \rrcell Why not used \tabularnewline
\midrule
\rrcell STaRK-PrimeKG & \rrcell ARK 48.2 & \rrcell GRASP 67.8 \citep{tao2026graspplanguidedgraphretrieval}; GraphRAFT 63.7 \citep{clemedtson2025graphraftretrievalaugmentedfinetuning} & \rrcell Trained on STaRK \tabularnewline
\rrcell BRIGHT & \rrcell RARG+ 53.4 (Fig.~\ref{fig:main-results}); RARG 51.8, the configuration Table~\ref{tab:l4l} re-runs & \rrcell Mira-Reasoning-Retrieval 73.3$^\ddagger$ & \rrcell Our average of its per-subset cells; no code or paper. RARG+'s entry-point module is unreleased \tabularnewline
\rrcell SciTab & \rrcell CoT+MIPROv2 70.6 (70.5 macro-F1, on its 429-claim split) & \rrcell Qwen-235B with CoT 73 macro-F1; MACE 71 \citep{saha2026multiagentapproachclaimverification} & \rrcell Qwen-235B is a bare model; MACE has no public code (both on all 1{,}224 claims) \tabularnewline
\rrcell EarthBench & \rrcell Earth-Agent 66.0 & \rrcell GeoForge 77.1 \citep{xiao2026geoforgenonparametricselfevolvingagents} & \rrcell No public code \tabularnewline
\rrcell IndustryOR & \rrcell ReLoop 68.0 & \rrcell ORPilot 75.0 \citep{xie2026orpilotproductionorientedagenticllmforor} & \rrcell Counts an answer within 0.1\% of the reference as correct, $1000\times$ looser than our $10^{-6}$; under that rule Codex scores 82 \tabularnewline
\bottomrule
\end{tabular}
\end{table}

\paragraph{Finder validation.}
Every published score we use is checked against the table that prints it, or against the printed cells or released
per-instance results it is computed from (criterion (v) above). Agreement between two model agents does not measure the
finder's accuracy; that requires a human-adjudicated sample that checks benchmark identity, eligible-system retrieval,
score and method attribution, and metric and frame correctness separately.

\section{Benchmarks and purpose-built agents}
\label{app:benchmarks-agents}

Table~\ref{tab:bench-list} describes the 20 benchmarks of Table~\ref{tab:l4l}, grouped as in Figure~\ref{fig:main-results}, and
Table~\ref{tab:bench-agents} gives the core design of the purpose-built agent paired with each.

\begingroup
\scriptsize
\setlength{\tabcolsep}{3pt}
\newcommand{\bacell}{\raggedright\hspace{0pt}}
\begin{longtable}{@{}p{0.155\textwidth}p{0.15\textwidth}p{0.47\textwidth}p{0.17\textwidth}@{}}
\caption{The 20 benchmarks. The metric is the one used in Table~\ref{tab:l4l}.}
\label{tab:bench-list}\\
\toprule
\bacell Benchmark & \bacell Domain & \bacell What it tests & \bacell Metric \tabularnewline
\midrule
\endfirsthead
\multicolumn{4}{@{}l}{\textit{Table~\ref{tab:bench-list}, continued}} \tabularnewline
\toprule
\bacell Benchmark & \bacell Domain & \bacell What it tests & \bacell Metric \tabularnewline
\midrule
\endhead
\bottomrule
\endlastfoot
\multicolumn{4}{@{}l}{\textit{Natural sciences}} \\*
\bacell FrontierScience \citep{wang2026frontierscienceevaluatingaisability} & \bacell Scientific research (physics, chemistry, biology) & \bacell Solving PhD-level, open-ended sub-problems of scientific research, written and verified by PhD scientists (Research track, 60 problems); a GPT-5 judge grades each answer against a 10-point expert rubric that also credits intermediate reasoning. & \bacell Rubric pass rate (at least 7 of 10 points), open book \tabularnewline
\bacell ChemBench \citep{mirza2024largelanguagemodelssuperhuman} & \bacell Chemistry & \bacell Chemical knowledge and reasoning across nine topics, from analytical, organic, and physical chemistry to materials science, chemical preference, and toxicity and safety (2,785 multiple-choice and numeric questions). & \bacell Accuracy (exact match) \tabularnewline
\bacell MatSciBench \citep{zhang2026matscibenchbenchmarkingreasoningability} & \bacell Materials science & \bacell College-level textbook problems that require domain knowledge, calculation precision, and multi-step reasoning; the answer is a number or a formula (the 1,025 text-only of 1,340 questions). & \bacell Accuracy (5\% numeric tolerance) \tabularnewline
\bacell EarthBench \citep{feng2026earthagentunlockinglandscapeearth} & \bacell Earth observation & \bacell Multi-step, quantitative analysis of Earth-observation images across spectral, product, and RGB modalities, posed as multiple-choice questions (247 expert-curated tasks with 13,729 images). & \bacell Accuracy \tabularnewline
\addlinespace
\multicolumn{4}{@{}l}{\textit{Biomedicine}} \\*
\bacell Biomni-Eval1 \citep{Huang2025.05.30.656746} & \bacell Biomedical research & \bacell Ten biological research tasks, including GWAS causal-gene identification, variant prioritization, rare-disease diagnosis, lab-bench database and sequence questions, and CRISPR delivery selection (433 instances). & \bacell Per-task 0/1 score \tabularnewline
\bacell MedAgentsBench \citep{shao2026medicalagentsbenchcomplexmedicalreasoning} & \bacell Medicine & \bacell Complex multiple-choice medical questions from eight medical QA datasets, kept when fewer than half of the tested models answered them correctly, screened for contamination, and validated by medical professionals (862 questions). & \bacell Accuracy \tabularnewline
\addlinespace
\multicolumn{4}{@{}l}{\textit{Finance}} \\*
\bacell FinanceMath \citep{zhao2024financemathknowledgeintensivemathreasoning} & \bacell Finance & \bacell Knowledge-intensive math problems that require college-level finance knowledge, some with tables; the answer is a number (200-problem validation split). & \bacell Accuracy (0.15\% relative tolerance) \tabularnewline
\bacell MultiHiertt \citep{zhao2022multihierttnumericalreasoningmulti} & \bacell Financial reports & \bacell Multi-step numerical reasoning across several, mostly hierarchical, tables and longer text of a financial report; the answer is a number or a text span. & \bacell Accuracy (1\% relative tolerance) \tabularnewline
\bacell MortarBench \citep{toles2026mortarbenchevaluatingmortgageloan} & \bacell Mortgage lending & \bacell Answering loan-origination underwriting questions from synthetic bank statements and a loan application; answers are yes/no, a list of transaction or account IDs, or a dollar amount. & \bacell Exact match \tabularnewline
\addlinespace
\multicolumn{4}{@{}l}{\textit{Business analytics}} \\*
\bacell InsightBench \citep{sahu2025insightbenchevaluatingbusinessanalytics} & \bacell Business data analytics & \bacell End-to-end analysis of one of 100 business datasets toward a stated goal: formulating questions, interpreting the answers, and summarizing insights, graded against the insights planted in the data. & \bacell Insight-level G-Eval score, \texttt{gpt-4o} judge \tabularnewline
\addlinespace
\multicolumn{4}{@{}l}{\textit{Operations}} \\*
\bacell IndustryOR \citep{Huang_2025} & \bacell Operations research & \bacell Turning 100 industrial optimization problems stated in natural language (linear, integer, mixed-integer, nonlinear, and other programs, at three difficulty levels) into models and solver code that reach the correct optimal value. & \bacell Execution accuracy (relative tolerance $10^{-6}$) \tabularnewline
\addlinespace
\multicolumn{4}{@{}l}{\textit{Search and retrieval}} \\*
\bacell STaRK-PrimeKG \citep{wu2024starkbenchmarkingllmretrieval} & \bacell Biomedical knowledge-graph retrieval & \bacell Retrieving the entities that satisfy a query combining relational constraints and textual properties, from a precision-medicine knowledge base of about 129K nodes and 8.1M relations. & \bacell Hit@1 \tabularnewline
\bacell BRIGHT \citep{su2025brightrealisticchallengingbenchmark} & \bacell Reasoning-intensive retrieval & \bacell Ranking the documents relevant to real-world queries when relevance requires in-depth reasoning rather than keyword or semantic matching (biology, earth science, economics, and robotics subsets; 423 queries). & \bacell nDCG@10 \tabularnewline
\bacell CRAG (KG) \citep{yang2024cragcomprehensiverag} & \bacell Retrieval-augmented factual QA & \bacell Answering short factual questions in five domains (finance, sports, music, movie, open) from the benchmark's mock knowledge-graph search API, where a wrong answer scores below a missing one (the 578 knowledge-graph questions of the public test split). & \bacell Truthfulness (accurate minus hallucinated share) \tabularnewline
\bacell GISA \citep{zhu2026gisabenchmarkgeneralinformationseeking} & \bacell Web information seeking & \bacell Meeting realistic, human-written information needs from the web in tasks that combine deep reasoning with broad aggregation; the answer is a structured item, set, list, or table (373 queries). & \bacell Official per-format score (F1 or exact match) \tabularnewline
\addlinespace
\multicolumn{4}{@{}l}{\textit{Reasoning}} \\*
\bacell OOLONG \citep{bertsch2025oolongevaluatinglongcontext} & \bacell Long-context reasoning & \bacell Classifying each of many short text instances in a 262,144-token context and aggregating these judgments (counts, temporal and user relations) to answer distributional questions (OOLONG-synth). & \bacell Official partial-credit score \tabularnewline
\bacell ELAIPBench \citep{dai2026elaipbenchbenchmarkexpertlevelartificial} & \bacell AI research papers & \bacell Answering expert-written single- and multi-answer multiple-choice questions about a full AI research paper that require reasoning rather than shallow retrieval (403 questions over 137 papers). & \bacell Exact match on the selected options \tabularnewline
\bacell Test of Time \citep{fatemi2024testtimebenchmarkevaluating} & \bacell Temporal reasoning & \bacell Reasoning over given synthetic temporal facts with anonymized entities and relations: ordering events, finding what held at a time, counting events in an interval, and computing durations (ToT-Semantic, 2,800 questions). & \bacell Exact match \tabularnewline
\addlinespace
\multicolumn{4}{@{}l}{\textit{Tables}} \\*
\bacell SSTQA (zh) \citep{tang2025straptorllmpoweredsemistructuredtable} & \bacell Semi-structured tables (Chinese split) & \bacell Answering questions over real-world spreadsheets whose layouts include hierarchical headers and merged cells (764 questions over 102 tables). & \bacell Accuracy, GPT-5 judge \tabularnewline
\bacell SciTab \citep{lu2023scitabchallengingbenchmarkcompositional} & \bacell Scientific tables & \bacell Verifying expert-verified claims from scientific papers against a table from the paper, as supports, refutes, or not enough info; the claims require compositional reasoning (1,224 claims). & \bacell Accuracy \tabularnewline
\end{longtable}

\begin{longtable}{@{}p{0.15\textwidth}p{0.13\textwidth}p{0.68\textwidth}@{}}
\caption{Purpose-built agents and their core design, grouped as in Table~\ref{tab:bench-list} (S1-NexusAgent under the first of its two groups).}
\label{tab:bench-agents}\\
\toprule
\bacell Agent & \bacell Benchmark(s) & \bacell Core design \tabularnewline
\midrule
\endfirsthead
\multicolumn{3}{@{}l}{\textit{Table~\ref{tab:bench-agents}, continued}} \tabularnewline
\toprule
\bacell Agent & \bacell Benchmark(s) & \bacell Core design \tabularnewline
\midrule
\endhead
\bottomrule
\endlastfoot
\multicolumn{3}{@{}l}{\textit{Natural sciences}} \\*
\bacell FrontierAgent \citep{an2026apodex11scalingagentic} & \bacell FrontierScience & \bacell The released scaffold of Apodex~1.1 in Agent Team mode: a coordinator writes its decomposition of the problem to a task board, spawns parallel sub-agents that search the web, read pages, and run code in a sandbox, runs a final verifier sub-agent, which its finish step checks for, and synthesizes their reports; in its FrontierScience mode, the coordinator is instructed to have literature agents locate the paper from which the question comes. The published score uses Apodex~1.1's own model, whose weights are not released. \tabularnewline
\bacell S1-NexusAgent \citep{nexusagentteam2026s1nexusagentselfevolvingagentframework} & \bacell MatSciBench, ChemBench, Biomni-Eval1 & \bacell A hierarchical Plan-and-CodeAct agent: intent recognition, tool retrieval from a 101-tool scientific registry (chosen by an LLM), and a planner that dispatches sub-tasks to a code agent that writes and runs Python calling those tools in a sandbox, with web search always available. The chemistry tools include RDKit and PubChem tools and the biology tools include clients for databases such as UniProt, Ensembl, the GWAS Catalog, and Open Targets; its paper adds a critic agent that distills successful trajectories into reusable skills. \tabularnewline
\bacell Earth-Agent \citep{feng2026earthagentunlockinglandscapeearth} & \bacell EarthBench & \bacell A ReAct tool-calling agent over 104 Earth-observation tools in five kits (index, inversion, perception, analysis, statistics) served through MCP. Its expert-model perception tools look up precomputed outputs in a table shipped with the release; the table covers only some of these tools. \tabularnewline
\addlinespace
\multicolumn{3}{@{}l}{\textit{Biomedicine}} \\*
\bacell GSEM \citep{han2026gsemgraphbasedselfevolvingmemory} & \bacell MedAgentsBench & \bacell Stores clinical experiences in a dual-layer graph (an experience's indication or contraindication label does not reach the answering model), recalls seed experiences using BM25, embedding similarity, and LLM-extracted entities, and has an LLM traverse the graph from the seeds to select a few experiences. These are injected into a ReAct-style physician prompt; the shipped memory holds 1,465 experiences, used without updates (static mode). \tabularnewline
\addlinespace
\multicolumn{3}{@{}l}{\textit{Finance}} \\*
\bacell MoCA$^*$ \citep{abdallah2026mocaagentmarketofclaimscodeagent} & \bacell MultiHiertt, FinanceMath & \bacell MoCA-Agent decomposes a question into at most ten typed atomic claims, lets four trader roles (extractor, formula, accountant, skeptic) buy or sell them, clears the orders into confidence-weighted accept, reject, or uncertain decisions, and synthesizes a Python program from the claims under instructions to prefer accepted ones, which is executed and checked by a verifier with at most one repair round. MoCA$^*$ is the released code, which lacks the baseline proposer and therefore the selector committee and conflict arbiter of the full system. \tabularnewline
\bacell CRIT \citep{toles2026mortarbenchevaluatingmortgageloan} & \bacell MortarBench & \bacell A confidence-calibration layer on the benchmark authors' baseline, which makes one answering call and one answer-cleaning call per question. On transaction-list questions the model lists every plausibly related transaction with a 1--5 confidence rating and only those rated 5 are kept; other answer types run the baseline unchanged, with no retrieval or tools. \tabularnewline
\addlinespace
\multicolumn{3}{@{}l}{\textit{Business analytics}} \\*
\bacell DataSTORM \citep{liu2026datastormdeepresearchlargescale} & \bacell InsightBench & \bacell A deep-research agent over databases and the web. In each of a fixed number of layers, a planner poses new questions based on a global insight bank and a thesis it refines, an SQL agent answers each question over the database (some questions go to web search), and a consistency pass re-asks inconsistent queries; every follow-up finding is summarized and rewritten as an insight, and all of these insights are delivered. \tabularnewline
\addlinespace
\multicolumn{3}{@{}l}{\textit{Operations}} \\*
\bacell ReLoop \citep{lian2026reloopstructuredmodelingbehavioral} & \bacell IndustryOR & \bacell One model extracts the problem's parameters to JSON, writes Gurobi code through a four-stage chain (understand, formalize, synthesize, verify), and checks the executed model at two levels: execution errors, and constraints or objective terms whose perturbation barely changes the optimum and are therefore likely missing. Execution failures trigger up to three regenerations, and warnings trigger up to three rounds of targeted repair; a repair is rolled back if it crashes, lowers the verification status, or shifts the objective by more than 4\% while the status remains unchanged. \tabularnewline
\addlinespace
\multicolumn{3}{@{}l}{\textit{Search and retrieval}} \\*
\bacell ARK \citep{polonuer2026autonomousknowledgegraphexploration} & \bacell STaRK-PrimeKG & \bacell Gives the model two tools over the knowledge graph, BM25 search over node descriptions and one-hop neighborhood expansion that composes into multi-hop traversal, and lets it alternate between breadth and depth without seed selection, a preset hop depth, or retrieval training. Three agents run in parallel for up to 20 steps each, and nodes are ranked by how many agents selected them. \tabularnewline
\bacell RARG \citep{li2026newrolerelevanceguiding} & \bacell BRIGHT & \bacell Explores the raw corpus with ripgrep, while a dense retriever orders the documents that ripgrep traverses so that matches from more relevant documents surface first. The RARG+ and RARG++ variants add query-relevant entry-point paragraphs and re-ranking of matches; both steps are off in RARG. \tabularnewline
\bacell CacheRAG \citep{sun2026cacheragsemanticcachingretrievalaugmented} & \bacell CRAG (KG) & \bacell An LLM planner writes knowledge-graph API calls one round at a time and may chain up to four more rounds, using cached single-call plans for synthetic and earlier questions as examples selected for diversity based on word overlap in the question text. A local Llama-3.1-8B-Instruct model routes each question to its domain, and the released CRAG script substitutes knowledge-graph results retrieved offline by the authors when a check finds the retrieved content insufficient. \tabularnewline
\bacell SearchOS \citep{zhang2026searchosv1robustopendomaininformationseeking} & \bacell GISA & \bacell Casts information seeking as filling entity-by-attribute tables with cited values: an orchestrator dispatches up to eight parallel sub-agents with free-form tasks (searching, enumerating, verifying, or auditing cells), while a shared search state (task queue, evidence graph, coverage map, failure memory) tracks progress. An extraction step writes sourced records into the evidence graph, and strategy skills attached to each dispatch guide the search. An LLM restates the question before the run, and an LLM reformatting stage after the run selects the final answer from the exported table. \tabularnewline
\addlinespace
\multicolumn{3}{@{}l}{\textit{Reasoning}} \\*
\bacell EnSI-RAG \citep{meng2026ensiragentitystructureindexedretrievalaugmentedgeneration} & \bacell OOLONG & \bacell Indexes documents as entity-centered records linked to their source passages, separating evidence localization from answer synthesis. On OOLONG it parses the context into instances, has a smaller extractor model label every instance, computes label, user, and date statistics in Python, and answers from these statistics only. \tabularnewline
\bacell AgentSPEX \citep{wang2026agentspexagentspecificationexecution} & \bacell ELAIPBench & \bacell A language for agent workflows (typed steps, branching, loops, explicit state) that run in a harness providing tools and a sandbox. Its ELAIPBench workflow uses no tools: it skims the paper's structure, analyzes the question, asks for up to five verbatim evidence passages, judges each option, re-checks (at most twice) a multi-answer question for which it selected fewer than two options, and uses a final call to write the answer. \tabularnewline
\bacell REMem-I \citep{shu2026rememreasoningepisodicmemory} & \bacell Test of Time & \bacell Extracts time-scoped facts from the given fact lines using an LLM and indexes them for lexical and embedding search; on Test of Time, its memory holds no gists. Its iterative variant answers with an agentic retriever that, for up to five steps, chooses among lexical retrieval, semantic retrieval, filtering the extracted facts, and answering; if no answer is given, a forced answer call follows. \tabularnewline
\addlinespace
\multicolumn{3}{@{}l}{\textit{Tables}} \\*
\bacell ASTRA \citep{guo2026astraadaptivesemantictree} & \bacell SSTQA (zh) & \bacell Uses an LLM to rebuild each table as a Logical Semantic Tree and produces two independent answers, one by top-down tree navigation guided by an LLM-written path guide and one by symbolic code execution over the tree. Its headline variant adds a Qwen3-8B selector between the textual and symbolic answers; we run this variant, with the selector on \texttt{gpt-5.6-luna}. \tabularnewline
\bacell CoT+MIPROv2 \citep{du2026analyzingllminstructionoptimization} & \bacell SciTab & \bacell One chain-of-thought call per claim, with no tools, that labels the claim from the table and its caption. The instruction is tuned by DSPy's MIPROv2 optimizer on training data sampled from TabFact, PubHealthTab, and SciTab, with no few-shot demonstrations. \tabularnewline
\end{longtable}
\endgroup

Table~\ref{tab:harness-detail} compares the harness of each purpose-built agent with Codex's, aspect by aspect. An agent's design elements (Table~\ref{tab:harness-main}) are its designs
among the 37 in Table~\ref{tab:harness-detail} that differ from Codex's harness.

\begingroup
\scriptsize
\setlength{\tabcolsep}{3pt}
\setlength{\LTcapwidth}{\textwidth}
\newcommand{\hdcell}{\raggedright\hspace{0pt}}
\begin{longtable}{@{}p{0.11\textwidth}p{0.17\textwidth}p{0.45\textwidth}p{0.22\textwidth}@{}}
\caption{Harness designs of the 17 purpose-built agents, grouped by aspect, with Codex's design listed first for each aspect. These are the more detailed designs summarized in Table~\ref{tab:harness-main}. A design is listed when it is active in the configuration we evaluate, whether or not it was used on a given instance. An agent can appear under several designs within one aspect; numbers in parentheses count the agents. The tool designs describe how tools are offered, not whether an agent had information that Codex lacked (Section~\ref{sec:task-dependence}).}
\label{tab:harness-detail}\\
\toprule
\hdcell Aspect & \hdcell Design & \hdcell What it does & \hdcell Agents \tabularnewline
\midrule
\endfirsthead
\multicolumn{4}{@{}l}{\textit{Table~\ref{tab:harness-detail}, continued}} \tabularnewline
\toprule
\hdcell Aspect & \hdcell Design & \hdcell What it does & \hdcell Agents \tabularnewline
\midrule
\endhead
\bottomrule
\endlastfoot
\hdcell \textbf{Loop and stopping} & \hdcell \textit{Codex} & \hdcell The model chooses every step in one loop and ends the run by replying without a tool call. & \hdcell --- \tabularnewline*
 & \hdcell Fixed pipeline & \hdcell The code fixes all stages and their order. Model replies only fill prompts or select options offered by the code; they never determine the next stage or when to stop. & \hdcell MoCA$^*$, CRIT, ReLoop, EnSI-RAG, AgentSPEX, ASTRA, CoT+MIPROv2 (7) \tabularnewline\addlinespace[1pt]
 & \hdcell Fixed stages around a model-driven loop & \hdcell The code runs fixed stages before and often after a loop in which the model chooses its own steps, such as graph moves, retrieval tool calls, knowledge-graph calls, database queries, code cells, or sub-agent dispatches. & \hdcell S1-NexusAgent, GSEM, DataSTORM, CacheRAG, SearchOS, REMem-I (6) \tabularnewline\addlinespace[1pt]
 & \hdcell One model-driven loop, as in Codex & \hdcell The model chooses each step inside one loop. Other rows describe additional designs used with the loop, such as a step limit, a vote over parallel copies, or a call that extracts the answer. & \hdcell FrontierAgent, Earth-Agent, ARK, RARG (4) \tabularnewline\addlinespace[1pt]
 & \hdcell Step limit set in code & \hdcell The code caps the steps, turns, sub-tasks, or model calls in a model-driven loop or a continuation requested by the model, and ends the loop when the cap is reached. & \hdcell FrontierAgent, S1-NexusAgent, Earth-Agent, GSEM, DataSTORM, ARK, RARG, CacheRAG, SearchOS, REMem-I (10) \tabularnewline\addlinespace[1pt]
 & \hdcell Forced wrap-up at the limit & \hdcell Near or at the limit, the code tells the model to finish, removes its tools, or makes one more call for an answer, so that a run reaching the limit still yields an answer. & \hdcell FrontierAgent, RARG, SearchOS, REMem-I (4) \tabularnewline\addlinespace[1pt]
 & \hdcell Rules governing when the model may stop & \hdcell The model's decision to stop does not end the run by itself: the code requires use of a finish tool, withholds the answering tool until something has been retrieved, or checks the run's state and sends the model back to work. & \hdcell FrontierAgent, DataSTORM, ARK, SearchOS, REMem-I (5) \tabularnewline\addlinespace[1pt]
 & \hdcell Repeat loops in code & \hdcell The code repeats a stage a fixed number of times or, up to a bound, while a check on its output fails. Examples include regenerating and repairing a program, rebuilding a table tree, and re-sending an extraction batch. & \hdcell MoCA$^*$, DataSTORM, ReLoop, CacheRAG, EnSI-RAG, AgentSPEX, ASTRA (7) \tabularnewline\addlinespace[1pt]
 & \hdcell Stall and repetition guards & \hdcell The code watches a loop for repeated or unproductive steps and then nudges the model, rolls back a change, re-queues a task, or ends the loop. Several of these guards are the stop conditions of the repeat loops above. & \hdcell FrontierAgent, DataSTORM, ReLoop, CacheRAG, SearchOS (5) \tabularnewline\addlinespace[1pt]
\addlinespace\midrule
\hdcell \textbf{Instructions} & \hdcell \textit{Codex} & \hdcell The same general-purpose base instructions apply on every benchmark. They prescribe no solution steps and contain no worked examples of a task. & \hdcell --- \tabularnewline*
 & \hdcell Separate stage or role prompts & \hdcell The harness uses multiple hand-written prompts, one for each stage or agent role, rather than one prompt throughout. For Earth-Agent, the second prompt only extracts the answer. & \hdcell FrontierAgent, S1-NexusAgent, Earth-Agent, GSEM, MoCA$^*$, DataSTORM, ReLoop, CacheRAG, SearchOS, EnSI-RAG, AgentSPEX, REMem-I, ASTRA (13) \tabularnewline\addlinespace[1pt]
 & \hdcell Prompts written for the benchmark & \hdcell Prompt text targets the benchmark: its answer format or metric, its data sources and question types, or text taken from one of its questions. & \hdcell FrontierAgent, Earth-Agent, CRIT, DataSTORM, ARK, RARG, CacheRAG, SearchOS, EnSI-RAG, AgentSPEX, REMem-I (11) \tabularnewline\addlinespace[1pt]
 & \hdcell Prompts written for the domain only & \hdcell Prompts give roles and rules for the task's domain or task type but no text specific to the benchmark; the same prompts serve other benchmarks. & \hdcell S1-NexusAgent, GSEM, MoCA$^*$, ReLoop, ASTRA, CoT+MIPROv2 (6) \tabularnewline\addlinespace[1pt]
 & \hdcell Worked examples in the prompt & \hdcell The prompt goes beyond format templates by including solved examples or demonstrations that pair an input with its worked output. & \hdcell S1-NexusAgent, DataSTORM, ARK, CacheRAG, SearchOS, REMem-I (6) \tabularnewline\addlinespace[1pt]
 & \hdcell Instruction chosen by a prompt optimizer & \hdcell The task instruction was selected by an optimizer on labeled training data rather than written by hand; the prompt has no demonstrations. & \hdcell CoT+MIPROv2 (1) \tabularnewline\addlinespace[1pt]
 & \hdcell Lead model prompted to delegate & \hdcell The lead model is told to delegate work to sub-agents rather than do it itself, or to dispatch a sub-task before it may finish. In FrontierAgent and SearchOS, the code also checks that sub-agents were used. & \hdcell FrontierAgent, S1-NexusAgent, SearchOS (3) \tabularnewline\addlinespace[1pt]
\addlinespace\midrule
\hdcell \textbf{Context management} & \hdcell \textit{Codex} & \hdcell One growing conversation is resent on every call. Tool outputs above a fixed size are truncated, the conversation is compacted automatically near the context limit, and nothing is kept between instances. & \hdcell --- \tabularnewline*
 & \hdcell Prompts assembled by code per call & \hdcell There is no running conversation: for every call, the code assembles a new prompt from selected parts of the input and earlier outputs. A later step may therefore see an extract, a summary, or a computed table instead of the input. & \hdcell S1-NexusAgent, GSEM, MoCA$^*$, DataSTORM, ReLoop, CacheRAG, EnSI-RAG, AgentSPEX, REMem-I, ASTRA (10) \tabularnewline\addlinespace[1pt]
 & \hdcell Earlier steps shortened by fixed rules & \hdcell Regardless of context size, the code reduces what later calls see of earlier steps: it keeps only the latest results, replaces older tool results with stubs, or has a model summarize each finished sub-task. & \hdcell FrontierAgent, S1-NexusAgent, DataSTORM, SearchOS (4) \tabularnewline\addlinespace[1pt]
 & \hdcell Shared state outside the conversations & \hdcell Several agents work from a common task board or a search state with a task queue, evidence, and coverage. The code maintains this shared state outside their conversations and inserts it into their prompts. & \hdcell FrontierAgent, SearchOS (2) \tabularnewline\addlinespace[1pt]
 & \hdcell Retrieval from the agent's own store & \hdcell The agent keeps a store of its own, such as a case memory, cached plans, facts extracted from the input, or a tool or skill library, and places selected entries into a prompt. & \hdcell S1-NexusAgent, GSEM, CacheRAG, SearchOS, REMem-I (5) \tabularnewline\addlinespace[1pt]
 & \hdcell State carried across instances & \hdcell Something produced for one instance is reused on a later one: plans written back to a cache and shown as examples, a table tree reused for later questions on the same table, or stored model replies returned for identical prompts. & \hdcell CacheRAG, REMem-I, ASTRA (3) \tabularnewline\addlinespace[1pt]
 & \hdcell Tool output reduced by task-specific rules & \hdcell Before the model sees a tool result, the code or a second model trims or reshapes it using rules specific to the tool or task. The resulting output may include capped match lists, sample rows with column statistics, parsed solver fields, or the requested part of a web page. & \hdcell FrontierAgent, S1-NexusAgent, DataSTORM, ReLoop, ARK, RARG, CacheRAG, SearchOS, REMem-I (9) \tabularnewline\addlinespace[1pt]
 & \hdcell None of these designs & \hdcell A single answering call per instance (CRIT, CoT+MIPROv2), or one growing conversation with no truncation or compaction (Earth-Agent). & \hdcell Earth-Agent, CRIT, CoT+MIPROv2 (3) \tabularnewline\addlinespace[1pt]
\addlinespace\midrule
\hdcell \textbf{Tools and reasoning stages} & \hdcell \textit{Codex} & \hdcell General tools chosen by the model: a shell, file edits, image viewing, and an optional plan list. No reasoning stage is fixed in code. & \hdcell --- \tabularnewline*
 & \hdcell No tools for the model & \hdcell Every model call returns text only; the code decides which steps run and runs any program the model writes. & \hdcell MoCA$^*$, CRIT, ReLoop, EnSI-RAG, AgentSPEX, ASTRA, CoT+MIPROv2 (7) \tabularnewline\addlinespace[1pt]
 & \hdcell Tools built for the domain or data & \hdcell The model calls tools built for the task's domain or data, with or without general tools: graph search and graph moves, Earth-observation tools, a scientific tool library, a document-ranking model, memory lookups, or knowledge-graph API functions. & \hdcell S1-NexusAgent, Earth-Agent, GSEM, ARK, RARG, CacheRAG, REMem-I (7) \tabularnewline\addlinespace[1pt]
 & \hdcell General tools only, as in Codex & \hdcell The model calls general tools only: a shell and file tools, web search and browsing, or database queries. & \hdcell FrontierAgent, DataSTORM, SearchOS (3) \tabularnewline\addlinespace[1pt]
 & \hdcell Code forces, limits, or rewrites tool calls & \hdcell The code requires a tool call on every step, chooses which tools a step offers, routes a request to a tool, caps the calls per turn, or rewrites a call before running it. & \hdcell FrontierAgent, S1-NexusAgent, DataSTORM, ARK, RARG, CacheRAG, SearchOS, REMem-I (8) \tabularnewline\addlinespace[1pt]
 & \hdcell Fixed extraction, conversion, or retrieval & \hdcell A stage runs unconditionally or when a condition in the code is met. It transforms the input or retrieves material for it, producing, for example, a table tree, a memory of extracted facts, labels and counts, problem parameters, evidence passages, or case experiences. Later steps use its output. & \hdcell GSEM, ReLoop, CacheRAG, SearchOS, EnSI-RAG, AgentSPEX, REMem-I, ASTRA (8) \tabularnewline\addlinespace[1pt]
 & \hdcell Fixed planning or decomposition & \hdcell A separate model call decomposes the question into sub-questions or claims, or produces a plan of tool calls. Later steps follow its output. & \hdcell S1-NexusAgent, MoCA$^*$, DataSTORM, CacheRAG (4) \tabularnewline\addlinespace[1pt]
 & \hdcell Code runs the model's programs & \hdcell A stage asks the model for a program or query, and the code always executes it. & \hdcell MoCA$^*$, DataSTORM, ReLoop, ASTRA (4) \tabularnewline\addlinespace[1pt]
 & \hdcell Answer rewritten by a separate call & \hdcell After reasoning, a separate model call rewrites, extracts, or selects the delivered answer, for example by mapping option judgments to letters or turning a table into the expected format. Votes and confidence filters are listed under checks. MortarBench's answer-cleaning call is not counted for CRIT because the benchmark's scoring also applies it to Codex's answers. & \hdcell Earth-Agent, DataSTORM, SearchOS, AgentSPEX, ASTRA (5) \tabularnewline\addlinespace[1pt]
\addlinespace\midrule
\hdcell \textbf{Checks before delivery} & \hdcell \textit{Codex} & \hdcell No check outside the model; the model decides whether to check its own answer before it stops. & \hdcell --- \tabularnewline*
 & \hdcell Program run and checked, with repair & \hdcell The code executes the candidate program, tests the run and the program against fixed rules, and sends failures back to the model for repair. & \hdcell MoCA$^*$, ReLoop (2) \tabularnewline\addlinespace[1pt]
 & \hdcell Model re-check at a fixed point & \hdcell At a fixed point, the code has the model judge a candidate answer or result again, and the verdict can trigger a redo. & \hdcell DataSTORM, AgentSPEX (2) \tabularnewline\addlinespace[1pt]
 & \hdcell End-of-run gate on unfinished work & \hdcell When the agent tries to finish, the code checks the state of the run, such as open tasks, running sub-agents, or whether a verifier session ran, and refuses to finish or resumes the run; it checks the process, not the answer. & \hdcell FrontierAgent, SearchOS (2) \tabularnewline\addlinespace[1pt]
 & \hdcell Vote or confidence filter & \hdcell The code ranks or keeps answer items by how many parallel copies chose them or by the model's own confidence rating. & \hdcell CRIT, ARK (2) \tabularnewline\addlinespace[1pt]
 & \hdcell Validity or format check & \hdcell The code checks whether answer items exist, take an allowed value, or have the required shape. On failure, it rejects the items or asks the model again. & \hdcell ARK, SearchOS, CoT+MIPROv2 (3) \tabularnewline\addlinespace[1pt]
 & \hdcell None of these checks & \hdcell None of the checks above runs; some of these agents check intermediate material, such as a table tree, retrieved content, labels, or the status of a sub-task. & \hdcell S1-NexusAgent, Earth-Agent, GSEM, RARG, CacheRAG, EnSI-RAG, REMem-I, ASTRA (8) \tabularnewline\addlinespace[1pt]
\addlinespace\midrule
\hdcell \textbf{Sub-agents and models} & \hdcell \textit{Codex} & \hdcell One model operates in one conversation and also writes the compaction summary. Sub-agent tools are offered, but a fixed instruction that Codex adds to every run tells the model not to start sub-agents unless asked. & \hdcell --- \tabularnewline*
 & \hdcell Sub-agents started by the lead model & \hdcell The lead model decides when to start other agents, each with its own conversation, writes their tasks, and combines their reports; the code runs and limits them. S1-NexusAgent hands one sub-task at a time to a fixed code agent. & \hdcell FrontierAgent, S1-NexusAgent, SearchOS (3) \tabularnewline\addlinespace[1pt]
 & \hdcell Independent copies or judges merged by code & \hdcell The code runs several copies or roles on the same input. They do not see each other's work, and the code merges their outputs using a fixed rule: a vote count, a weighted clearing of orders, or a union. & \hdcell GSEM, MoCA$^*$, ARK (3) \tabularnewline\addlinespace[1pt]
 & \hdcell Fixed roles called by code & \hdcell The code calls the backbone with several role prompts, such as planner, extractor, executor, answerer, and repairer, each in a fresh context and in an order set by the code. The roles pass results as data. & \hdcell S1-NexusAgent, GSEM, MoCA$^*$, DataSTORM, ReLoop, CacheRAG, SearchOS, ASTRA (8) \tabularnewline\addlinespace[1pt]
 & \hdcell A smaller model for supporting steps & \hdcell A model smaller than the backbone routes questions, labels records or extracts facts, condenses web pages, or rewrites or selects the answer. & \hdcell FrontierAgent, Earth-Agent, DataSTORM, CacheRAG, SearchOS, EnSI-RAG, REMem-I, ASTRA (8) \tabularnewline\addlinespace[1pt]
 & \hdcell An embedding model for retrieval & \hdcell An embedding model ranks stored material or documents. The ranking reaches the backbone in GSEM and RARG, and in REMem-I only through a retrieval tool that the model may choose. In ASTRA, the ranking is not included in any prompt. & \hdcell GSEM, RARG, REMem-I, ASTRA (4) \tabularnewline\addlinespace[1pt]
 & \hdcell Material produced by models before evaluation & \hdcell Model outputs made before evaluation are read at test time: an optimized instruction, cached example plans, a distilled case memory, or precomputed outputs of expert vision models. Embedding indexes are not counted here. & \hdcell Earth-Agent, GSEM, CacheRAG, CoT+MIPROv2 (4) \tabularnewline\addlinespace[1pt]
 & \hdcell None of these designs & \hdcell Only the backbone is called, in fixed steps that share one role. & \hdcell CRIT, AgentSPEX (2) \tabularnewline\addlinespace[1pt]
\end{longtable}
\endgroup

\section{Codex configuration and execution protocol}
\label{app:codex-setup}
\label{sec:appendix:setup}

Table~\ref{tab:codex-config} lists the Codex configuration used for every run. Codex denotes this
specific configuration, rather than every possible coding-agent configuration.

\begin{table}[ht]
\centering
\small
\begin{tabular}{@{}p{0.25\textwidth}p{0.69\textwidth}@{}}
\toprule
Field & Configuration or required record \\
\midrule
Agent & Codex CLI, version 0.149.1 \\
Model & \texttt{gpt-5.6-sol} \\
Reasoning effort & \texttt{medium} \\
Attempts & One attempt per instance ($k=1$, pass@1) \\
Scaffold & No domain-specific scaffold or per-benchmark tuning; task instructions are checked for strategy hints \\
Task and grader & The benchmark's task and its own scorer, fixed in the run specification \\
Environment & The data, tools, and network access the benchmark provides or permits, each named in the prompt; exceptions in Appendix~\ref{app:alignment} \\
Agent visibility & The instance workspace; gold answers and other trials' outputs are excluded \\
Network & Only the model endpoint is reachable on closed-book and fixed-corpus tasks; open egress where the benchmark permits web access \\
Built-in web search & Enabled where the benchmark permits web access; set separately from container egress \\
Sampling & No temperature, top-$p$, or seed is set; the provider's defaults apply \\
Resource limits & Per-benchmark turn and compute budgets in the run specification \\
\bottomrule
\end{tabular}
\caption{Codex configuration. Endpoint defaults are not assumed to equal a purpose-built agent's own configuration.}
\label{tab:codex-config}
\end{table}

\subsection{Container execution and checks}
\label{app:execution}

We run every Codex trial in Harbor~\citep{Harbor_Framework}, which provides the container, the task format, the Codex
adapter, and a sidecar that enforces each task's network allowlist. On top of it, we built what makes the general coding
agent and the purpose-built agents comparable: a task adapter per benchmark that states the inputs, tools, and answer
file, keeps gold answers out of the container, and wraps the benchmark's own scorer; checks that every trial ends in a
graded answer or a recorded infrastructure failure; and a logging wrapper that records every model call of the
purpose-built agents and runs their code under the same network rules.

Each trial runs inside a Docker container that holds the instance workspace. The agent phase has no access to the answer
key, the dataset adapter, or other trials' outputs; grading runs separately with access to the answer key. A
purpose-built agent's code runs inside the same container boundary, so that the task's environment and network
restrictions apply to it. On five benchmarks (CRAG, ELAIPBench, FinanceMath, IndustryOR, and MortarBench), the
purpose-built agent ran on the host instead, behind a proxy that admits only the model endpoint, and only its answer
entered the container for grading; we checked the CRAG, ELAIPBench, FinanceMath, and IndustryOR outputs for answer
leakage. A logging proxy records every model call a purpose-built agent makes, and Codex's token usage comes from its
own session records. We price every recorded call of the general coding agent and the purpose-built agents at list rates, with cached input at 10\% of the input
rate.

Before any agent runs, each task passes the following checks: the emitted tasks match their recorded checksums; the
instructions specify the required output; the staged inputs reach the container; a known-correct answer receives full
credit; taking no action receives no unintended credit; and the model is reachable through the configured network path.
After a run, we separate valid grades from sandbox or evaluator failures, check that the agent's behavior follows the
task, and compute the benchmark's own headline metric.

The known-correct and no-action checks test the grader, not the agent, and they do not replace checking for evaluator
errors: a grader that cannot run yields no measurement, not an incorrect answer. A valid execution also does not rule
out that the model saw the benchmark during training, a problem known as knowledge contamination. We record whether each benchmark was released after the model's
training cutoff, but we cannot verify that it was not memorized.

\paragraph{Null baseline and task fidelity.}
A constant-answer baseline measures each task's scoring floor, for example 0.02 on FinanceMath (4 of 200 answers within
the numeric tolerance). These floors characterize the scorer, not agent capability. Each task states its search space,
environment, outputs, and scope. FinanceMath's task, for example, asks for the program as well as the answer, because
the benchmark's official metrics include the program's execution rate as well as accuracy.

\paragraph{Instances and metrics.}
We check each metric against the exact column of the published table, because a benchmark's own scorer can compute a
different statistic from the one a paper reports, such as item-level F1 instead of exact match. The general coding agent and the purpose-built agents make one
attempt per instance (pass@1). Where a source paper does not state its sampling settings, our records leave them
unstated rather than assume them.

\paragraph{Network and tool access.}
Container egress, the model provider's built-in search, and the task instructions are set and checked separately.
Restricting the container's HTTP requests does not disable search performed by the model provider, which needs its own
setting; conversely, a task with open egress can suppress all browsing if its instructions say that no network is
available. Neither restriction removes information stored in the model's parameters.

\section{Purpose-built agent adaptation and alignment declarations}
\label{app:alignment}

A published score and a released agent seldom match the conditions under which we run Codex, which is why
Section~\ref{sec:method:executable} aligns the general coding agent and the purpose-built agents. For instance, the published score of ARK~\citep{polonuer2026autonomousknowledgegraphexploration} uses GPT-4.1 as its
backbone, while Codex runs on \texttt{gpt-5.6-sol}; SearchOS~\citep{zhang2026searchosv1robustopendomaininformationseeking}
reports on GISA the best of three runs on each question, while the general coding agent and the purpose-built agents in our runs make one attempt; and the
release of RARG~\citep{li2026newrolerelevanceguiding} does not include its retrieval index, which
we build with the authors' own script. Appendix~\ref{app:result-details} gives the backbone behind every published
score, and Table~\ref{tab:nonbackbone} every model of a purpose-built agent and what our re-run did with it.

\paragraph{Method versus environment.}
Codex receives the resources that the benchmark's own paper or release provides to every entrant. CRAG provides its mock API; Biomni-Eval1
provides its E1 data lake with open web access; corpus-based benchmarks provide their staged corpus. Where
public web search is permitted, Codex's built-in search tool is enabled and its prompt states the
permission. The general coding agent and the purpose-built agent work from the output of CRAG's mock API. In the open-web ChemBench run of
Figure~\ref{fig:main-results}, Codex's built-in search tool failed on every call, so Codex reached the web only through
shell commands.

Method-specific components remain available to their own purpose-built agent: learned embeddings,
indexes, caches, fitted prompts, evolved populations, or trained checkpoints. They are not
removed to make the purpose-built agent resemble Codex or copied into the baseline. Runtime resources
provided to every entrant belong to the general coding agent and the purpose-built agents. Where a purpose-built agent uses data or tools that
Codex lacks, we still report the paired verdict in either direction, name the asymmetry, and analyze the difference in light of it
(Section~\ref{sec:task-dependence}). For fitted components, we record the data they were fitted on and its overlap with
the evaluation instances (Appendix~\ref{app:s4-samples} reports it for SciTab).

\paragraph{Models other than the shared backbone.}
Table~\ref{tab:nonbackbone} lists, for each purpose-built agent, every model other than the shared backbone
\texttt{gpt-5.6-sol} that its released pipeline uses or configures, and what our re-run did with it. Ten of the 17 purpose-built agents use at least one such model, for example a router or an embedding model. We keep
open-weight routers and embedding models at their released weights; we run on \texttt{gpt-5.6-luna} the auxiliary
LLM steps that the release or its documentation gives to a separate model, and REMem-I's fact extraction, which its
release runs on its question-answering model; and we leave components that are off in the released configuration off.
GSEM's embedding model is the one replacement. GSEM ships its experience memory as vectors from text-embedding-v4,
which Alibaba Cloud serves only through its DashScope API. The model belongs to the Qwen3-Embedding series, but which
open-weight checkpoint and settings it corresponds to is not documented, so vectors computed with an open-weight model
are not guaranteed to match the shipped ones. Since vectors from different embedding models cannot be compared, we
re-embed the memory with NV-Embed-v2 and embed GSEM's queries with the same model.
Judges that grade the general coding agent and the purpose-built agents belong to the benchmark, not to an agent, and are listed at the foot of the table.

\begin{table}[!htbp]
\caption{Models other than the shared backbone \texttt{gpt-5.6-sol} in each purpose-built agent, as released and in
our re-run. Every role not listed runs on the backbone.}
\label{tab:nonbackbone}
\centering
\scriptsize
\setlength{\tabcolsep}{3pt}
\newcommand{\nbcell}{\raggedright\hspace{0pt}}
\begin{tabular}{@{}p{0.15\textwidth}p{0.24\textwidth}p{0.26\textwidth}p{0.29\textwidth}@{}}
\toprule
\nbcell Agent (benchmark) & \nbcell Component & \nbcell As released & \nbcell In our re-run \tabularnewline
\midrule
\nbcell AgentSPEX (ELAIPBench) & \nbcell None & \nbcell One model for every step; no tools on ELAIPBench & \nbcell Backbone only \tabularnewline
\addlinespace
\nbcell ARK (STaRK) & \nbcell None; global search is BM25 & \nbcell Optional embedding search and a fine-tuned Qwen3-8B variant, both off by default & \nbcell Off \tabularnewline
\addlinespace
\nbcell ASTRA (SSTQA) & \nbcell Path-retrieval embedding model & \nbcell Multilingual-E5-Large & \nbcell Same model, run locally \tabularnewline
 & \nbcell Answer selector (Adaptive Selection) & \nbcell Qwen3-8B in the paper; GPT-4o-mini in the code & \nbcell \texttt{gpt-5.6-luna} \tabularnewline
\addlinespace
\nbcell CacheRAG (CRAG) & \nbcell Per-question router & \nbcell Llama-3.1-8B-Instruct, local & \nbcell Same weights, bf16 on our GPU \tabularnewline
 & \nbcell Plan caches, pre-retrieved KG results (offline) & \nbcell Shipped with the code & \nbcell Used as shipped \tabularnewline
\addlinespace
\nbcell CoT+MIPROv2 (SciTab) & \nbcell None; the optimizer's instruction proposer is the task model & \nbcell GPT-4o for both; no optimized program released & \nbcell Backbone for both; we ran the released optimizer \tabularnewline
\addlinespace
\nbcell CRIT (MortarBench) & \nbcell None & \nbcell Every call, including the benchmark's answer-cleaning pass, uses the model under test & \nbcell Backbone only \tabularnewline
\addlinespace
\nbcell DataSTORM (InsightBench) & \nbcell Per-insight rewrite before grading & \nbcell gpt-4o & \nbcell \texttt{gpt-5.6-luna} \tabularnewline
 & \nbcell Location linking, warm start, article retrieval, SUQL & \nbcell gpt-4o, text-embedding-3-small, MiniLM, and others & \nbcell Not reached with the released InsightBench flags \tabularnewline
\addlinespace
\nbcell Earth-Agent (EarthBench) & \nbcell Answer extraction before scoring & \nbcell GPT-4o & \nbcell \texttt{gpt-5.6-luna} \tabularnewline
 & \nbcell Eight perception expert models & \nbcell Precomputed outputs in a shipped table (live weights on another branch) & \nbcell Same table, with the SM3Det look-up the published runs used; Strip-R-CNN and ChangeOS return no output, as released \tabularnewline
\addlinespace
\nbcell EnSI-RAG (OOLONG) & \nbcell Record extractor & \nbcell gpt-4.1-mini & \nbcell \texttt{gpt-5.6-luna} \tabularnewline
 & \nbcell Embedding retrieval & \nbcell Off (all records are used) & \nbcell Off \tabularnewline
\addlinespace
\nbcell FrontierAgent (FrontierScience) & \nbcell Web-page condenser & \nbcell Unset, so the primary model; the documentation recommends a small model & \nbcell \texttt{gpt-5.6-luna} \tabularnewline
 & \nbcell Image reader & \nbcell Unset & \nbcell Unset \tabularnewline
\addlinespace
\nbcell GSEM (MedAgentsBench) & \nbcell Experience and query embedding model & \nbcell text-embedding-v4 (DashScope, hosted); vectors shipped & \nbcell NV-Embed-v2; memory re-embedded \tabularnewline
 & \nbcell Answer judge for test-time learning & \nbcell Backbone; learning mode only & \nbcell Not run (static mode, as in the paper's MedAgentsBench results) \tabularnewline
\addlinespace
\nbcell MoCA (FinanceMath, MultiHiertt) & \nbcell Baseline proposer, selector committee, arbiter & \nbcell Backbone; the proposer's code is not released & \nbcell Absent; selector and arbiter never reached \tabularnewline
\addlinespace
\nbcell RARG (BRIGHT) & \nbcell Dense retriever (corpus index, query encoder) & \nbcell llama-nv-embed-reasoning-3b; index not shipped & \nbcell Same model; index built with the authors' script \tabularnewline
 & \nbcell Paragraph and match re-rankers & \nbcell Qwen3-4B-Instruct, Qwen3-Embedding-4B; off in RARG & \nbcell Off \tabularnewline
\addlinespace
\nbcell ReLoop (IndustryOR) & \nbcell None & \nbcell One model generates, verifies, and repairs & \nbcell Backbone only \tabularnewline
\addlinespace
\nbcell REMem-I (Test of Time) & \nbcell Fact extraction & \nbcell GPT-4.1-mini, also the question-answering model & \nbcell \texttt{gpt-5.6-luna}; question answering on the backbone \tabularnewline
 & \nbcell Retrieval embedding model & \nbcell NV-Embed-v2 & \nbcell Same weights, served by us \tabularnewline
\addlinespace
\nbcell S1-NexusAgent (MatSciBench, ChemBench, Biomni-Eval1) & \nbcell Tool-retrieval embedding model, image-description model, EVO2, ESM3, MassSpec & \nbcell Embedding store never queried; model endpoints unset; expert tools not registered & \nbcell Never called \tabularnewline
\addlinespace
\nbcell SearchOS (GISA) & \nbcell Evidence extraction, alias resolution, skill runtime & \nbcell Qwen3.5-35B-A3B & \nbcell \texttt{gpt-5.6-luna} \tabularnewline
\midrule
\multicolumn{4}{@{}p{0.96\textwidth}@{}}{\nbcell\textit{Benchmark scorers (grade the general coding agent and the purpose-built agents; not part of any agent).}
CRAG: \texttt{claude-sonnet-4.5} judge. SSTQA: \texttt{gpt-5} with ASTRA's released judge prompt.
FrontierScience: GPT-5 rubric judge. InsightBench: G-Eval with \texttt{gpt-4o}. MortarBench's scoring includes
the benchmark's answer-cleaning pass, run on the general coding agent's and the purpose-built agent's own models. The other 15 benchmarks use deterministic
scorers.} \tabularnewline
\bottomrule
\end{tabular}
\end{table}

\paragraph{Run specification and alignment declaration.}
For each benchmark, a run specification records the evaluated split and size, the metric and its exact scoring
implementation, the selected published reference and its source, tool access, network mode, sampling, turn budget, and
the purpose-built agent's repository and pinned commit. For each purpose-built agent, an alignment declaration covers ten
variables: instance set, answer key, grader, backbone, reasoning effort, sampling, execution environment, network policy,
tool surface, and compute budget. For each variable it gives the general coding agent's and the purpose-built agent's values, the evidence, and whether they are
identical, equivalent, different, or not applicable; an omitted variable counts as undeclared. A deliberate method
difference is marked as such, and any other difference is corrected or reported. An automatic check verifies the schema,
missing variables, undeclared deviations, and selected cross-field constraints, but it cannot establish that a
declaration describes the executed code; the code audit (Appendix~\ref{app:audit-breakdown}) addresses that.

\paragraph{Backbone substitution and patches.}
The shared backbone's endpoint rejects a sampling temperature other than its default of 1.0, so purpose-built agents that
request another value run with the endpoint's default sampling. This changes a method's operating conditions, especially when it votes or repeats
attempts, and we did not measure its effect on the score. Every patch we apply to a purpose-built agent records the
upstream behavior, the change, its reason, and any expected direction of effect. A shared backbone also does not mean that
every call uses it: seven agents run an auxiliary step on \texttt{gpt-5.6-luna}, and the benchmark judges that grade both
agents use their own models (Table~\ref{tab:nonbackbone}).
We also examined each release for code tailored to its published backbone. Most of it sits in the client that calls
the model: routing by model name, fixed sampling temperatures, output caps and timeouts sized for models that do not
reason, and switches that turn off a model's thinking. A few components were tuned on the published model: CRIT chose
its confidence threshold on Gemini 3.1 Pro, FrontierAgent calibrated its sampling profile on its own Apodex model, and
CoT+MIPROv2 fits its instruction to each model; its GPT-4o instruction is not released, so we re-ran the optimizer on
\texttt{gpt-5.6-sol}. Running the agents on \texttt{gpt-5.6-sol} changed client settings, and two agents needed a parsing fix.
The only prompt that changed with the backbone is CoT+MIPROv2's instruction, which we re-fitted with its own optimizer
because the GPT-4o instruction is not released. Independently of the backbone, S1-NexusAgent's sandbox had a default
limit of 30 seconds per code cell, shorter than its tools' calls of 30 to 90 seconds; our patch raises this limit to 300
seconds and tells the model that a cell that did not run has an unknown result and should be retried in a smaller step,
rather than reporting an error in its code. S1-NexusAgent's executor expects the model to stop after writing code, but
\texttt{gpt-5.6-sol} wrote the code and a predicted result in one reply, so we cut each reply after the code. A CacheRAG
plan with a closing tag escaped by \texttt{gpt-5.6-sol} crashed the release's parser; we now guard against this.
REMem-I's question-answering prompt leaves the answer form to the model; on \texttt{gpt-5.6-sol}, the agent writes
durations with a unit, which the exact-match scorer rejects (Appendix~\ref{app:s4-shift}).

\paragraph{Reasoning effort.}
The general coding agent and the purpose-built agents run at medium reasoning effort. Every purpose-built agent sets it
explicitly through its own configuration or our patch, except for CacheRAG and MoCA-Agent on FinanceMath. These two send
no effort setting, so they run at the endpoint's default, which is documented as medium.

\section{Review interface and trace analysis}
\label{app:review}

Reviewers read the extracted records in a web interface that shows each benchmark's and method's records, the source
evidence, and comments. Comments are anchored to the benchmark, the method, and the source paper rather than to a table
position or a score, so they stay attached when records are corrected.

\paragraph{Trace analysis.}
Section~\ref{sec:method:human} describes the paired trace analysis, and Appendices~\ref{app:s4-mechanisms}
and~\ref{app:s4-failures} give its labels and agreement checks. A paired case requires the same instance, valid grades,
and the execution traces of the general coding agent and the purpose-built agent. Answers in the wrong place or format are labeled as a failure pattern of their own, apart from the agents' reasoning,
and failures caused by our deployment are set aside.

\section{Further details of the study design}
\label{app:method-details}

\paragraph{Scoring, cost, and time.}
We take each metric from existing sources by a fixed rule, so that Codex is measured in the same way as
the published score it is compared with: we score the general coding agent and the purpose-built agent with the metric of the purpose-built agent's paper,
else its repository, else the benchmark's official metric; only CRAG and GISA depart from this rule.
We test each paired difference with an
exact McNemar test, or a sign-flip test for continuous metrics, and we report 95\% paired bootstrap
intervals that resample clusters of instances sharing a source, such as a paper, table, or
textbook. We price every
recorded model call of the general coding agent and the purpose-built agents, including auxiliary calls, at list rates, and we time each run of Codex or a purpose-built agent
without setup and grading (Appendix~\ref{app:s4-samples}).

\paragraph{Cases that need a special rule.}
Four benchmarks need a rule beyond the procedure of Section~\ref{sec:method:executable}.
(1)~On BRIGHT, the strongest configuration in RARG's paper is RARG+, which adds a module that seeds the agent with a
few query-relevant paragraphs as an entry point; this module was never released. RARG itself meets all three
conditions of Section~\ref{sec:method:collection}, and its published score, 51.8, is only 1.6 points below the
53.4 of RARG+ on the same four subsets, so we re-run RARG; Figure~\ref{fig:main-results} keeps the published score
of RARG+.
(2)~On MultiHiertt, MoCA-Agent reports answer accuracy, the benchmark's exact match with a tolerance: it accepts a
number within 1\% of the reference, or the same value written as a percentage or as a fraction. Following the rule
above, we score the general coding agent and the purpose-built agent with it, on the development split, whose answers are public.
For both agents, we also count a prediction whose absolute value matches a positive reference as correct, as does the
benchmark's official scorer, which drops a prediction's minus sign.
(3)~CRAG's official judges are retired, so \texttt{claude-sonnet-4.5}, from a different model family than the
shared backbone, judges every answer we score on CRAG.
(4)~SearchOS reports a separate metric for each answer type of GISA, such as Table Item F1 on table questions. In
the shared-backbone comparison, we therefore score each GISA question with the official metric of its answer type.

\paragraph{Trace annotation.}
Scores show which agent does better, but not why. To explain the differences, Claude Code (Opus 5.5) acting as annotators read the traces of
the general coding agent and the purpose-built agents, Codex's session logs and the purpose-built agents' stage records, following a written codebook.
For each requirement of a task, such as a table cell the answer depends on
or a condition it must satisfy, the annotators check whether the agent saw it, used it, and carried it into the
submitted answer.
On all 20 benchmarks, they label each instance
that only the general coding agent or only the purpose-built agents answer correctly with one primary mechanism (RQ2), and each failure of the general coding agent or the purpose-built agents
with one of eleven failure patterns in five groups (RQ3). We count a gold answer or scorer as disputable only when the
benchmark's own materials support it. To check the failure patterns, a second annotator independently labeled a
stratified sample and a third adjudicated the disagreements; another annotator re-read a sample of the mechanism
labels (Appendices~\ref{app:s4-failures} and~\ref{app:s4-mechanisms} report the agreement).

\section{Alignment audit findings}
\label{app:audit-details}
\label{app:audit-breakdown}

We audited the 25 pairings of a benchmark with a published purpose-built agent that no earlier check
had verified. For each pairing, an LLM agent checked the run specification
(Section~\ref{sec:method:alignment}) against our adapters, the purpose-built agent's released code,
and the saved runs, and a second LLM agent tried to refute each finding. Of the 308 findings raised,
303 survived this check (Table~\ref{tab:audit}). The audit judged 22 of the 25 pairings misaligned;
two (HiTab and LongBench v2) had no runnable purpose-built agent, and one (CritPt) could not be
assessed. Five pairings that an earlier check had verified (STaRK-PrimeKG, BRIGHT, SciTab,
LLM-SRBench, and IndustryOR) were not audited again, so the 22 of 25 describes the audited set, not
every published comparison. A finding records a mismatch in the setup, not a measured change in score.

Some findings concern the benchmarks' own scorers. FinanceMath's official matcher, which grades both
agents in Table~\ref{tab:l4l}, compares absolute values and accepts any exact power-of-ten ratio to the
gold answer, so it accepts 8184 for a gold answer of $-8184$.

\begin{table}[t]
\caption{The 303 findings of the alignment audit of 25 benchmark--agent pairings, by severity, axis,
and direction. A critical finding prevents a valid comparison until it is corrected. Direction is the
agent that a finding favors: correcting the finding would move the comparison against that agent. The
last column restricts the direction split to the 62 critical findings.}
\label{tab:audit}
\centering
\footnotesize
\setlength{\tabcolsep}{3pt}
\begin{tabular}{@{}lr@{\hskip 0.75em}lr@{\hskip 0.75em}lrr@{}}
\toprule
\multicolumn{2}{@{}l}{\emph{by severity}} & \multicolumn{2}{l}{\emph{by axis}} &
\multicolumn{1}{l}{\emph{by direction}} & all 303 & of 62 critical \\
\midrule
critical & 62  & protocol             & 50 & favors the purpose-built agent & 95  & 19 \\
material & 145 & metric               & 38 & favors Codex                   & 65  & 15 \\
minor    & 96  & outdated result      & 35 & neutral or unknown             & 140 & 27 \\
         &     & tool access          & 33 & both directions                & 3   & 1  \\
         &     & undeclared change    & 27 &                                &     &    \\
         &     & other                & 26 &                                   &     &    \\
         &     & backbone             & 21 &                                   &     &    \\
         &     & denominator          & 20 &                                   &     &    \\
         &     & judge                & 16 &                                   &     &    \\
         &     & dataset version      & 13 &                                   &     &    \\
         &     & contamination        & 13 &                                   &     &    \\
         &     & instances            & 8  &                                   &     &    \\
         &     & embedding model      & 3  &                                   &     &    \\
\bottomrule
\end{tabular}
\end{table}

\section{Per-benchmark comparison with published scores}
\label{app:result-details}
\begin{figure}[t]
  \centering
  \includegraphics[width=\textwidth]{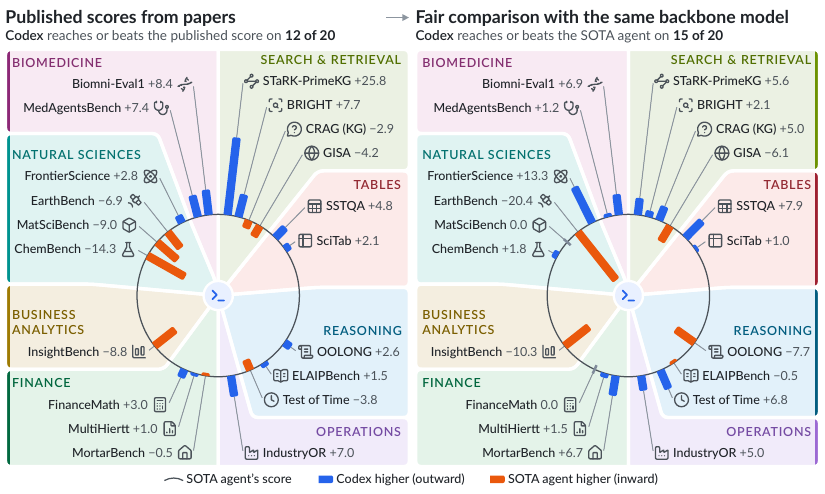}
  \caption{%
  Gaps between Codex and the SOTA purpose-built agent on 20 non-coding benchmarks in two settings. The left
  compares Codex's scores with the SOTA agents' published scores on the instances covered by each published score. The right compares Codex with the same
  agents re-run from their released code on Codex's backbone (\texttt{gpt-5.6-sol}) under our standardized protocol. The figure shows gaps
  rather than absolute scores. It also shows how much the gaps change when the comparison is standardized: five of the
  eight SOTA agents whose published scores exceed Codex's no longer lead after standardization. However, the re-run SOTA
  agents are significantly better than Codex on EarthBench, OOLONG, and InsightBench.}
  \label{fig:gap-wheels}
\end{figure}

Table~\ref{tab:fig1-full} gives every row of Figure~\ref{fig:main-results}, and Figure~\ref{fig:gap-wheels} shows the
gaps in both settings. Few published gaps survive a shared
backbone: only 5 of the 20 keep a significant difference in the same direction. Of the 12 benchmarks on which Codex
reaches the published score in Figure~\ref{fig:main-results}, 3 remain significant Codex wins in Table~\ref{tab:l4l}
(SSTQA, STaRK-PrimeKG, and Biomni-Eval1), 8 become not distinguishable, and 1 turns into a significant loss (OOLONG). Of
the 8 on which Codex falls short, 2 remain significant losses (EarthBench and InsightBench), 4 become not
distinguishable, and 2 reverse: Codex trails the published scores of REMem-I on Test of Time and CacheRAG on CRAG but
beats both agents on the same model and instances.

\begin{table}[!htbp]
\caption{Figure~\ref{fig:main-results} in full: Codex against each benchmark's purpose-built agent as reported in
that agent's paper. Codex ($n$): Codex's score and the number of instances it is scored on. $\Delta$: Codex minus the
published score, in points; $\Delta$\%: the same gap relative to the published score.}
\label{tab:fig1-full}
\centering\scriptsize
\setlength{\tabcolsep}{3pt}
\begin{tabular}{@{}p{2.1cm}p{0.17\textwidth}p{1.2cm}p{0.17\textwidth}rrrr@{}}
\toprule
Benchmark & \raggedright Purpose-built agent & \raggedright Latest arXiv version & \raggedright Metric & Codex ($n$) & Published & $\Delta$ & $\Delta$\% \\
\midrule
\multicolumn{8}{@{}l}{\textit{Natural sciences} (Codex at or above the published score on 1 of 4)} \\
\raggedright FrontierScience \citep{wang2026frontierscienceevaluatingaisability} & \raggedright FrontierAgent \citep{an2026apodex11scalingagentic} & \raggedright 2026-08-25 & \raggedright rubric pass rate (open book) & 66.1 (59) & 63.3 & +2.8 & +4\% \\
\raggedright EarthBench \citep{feng2026earthagentunlockinglandscapeearth} & \raggedright Earth-Agent \citep{feng2026earthagentunlockinglandscapeearth} & \raggedright 2026-03-03 & \raggedright answer accuracy & 59.1 (247) & 66.0 & $-$6.9 & $-$10\% \\
\raggedright MatSciBench \citep{zhang2026matscibenchbenchmarkingreasoningability} & \raggedright S1-NexusAgent \citep{nexusagentteam2026s1nexusagentselfevolvingagentframework} & \raggedright 2026-02-10 & \raggedright accuracy (text-only) & 74.0 (1025) & 82.9 & $-$9.0 & $-$11\% \\
\raggedright ChemBench \citep{mirza2024largelanguagemodelssuperhuman} & \raggedright S1-NexusAgent \citep{nexusagentteam2026s1nexusagentselfevolvingagentframework} & \raggedright 2026-02-10 & \raggedright overall score (open web, stratified 25\% sample) & 71.8 (699) & 86.1 & $-$14.3 & $-$17\% \\
\addlinespace
\multicolumn{8}{@{}l}{\textit{Biomedicine} (Codex at or above the published score on 2 of 2)} \\
\raggedright MedAgentsBench$^*$ \citep{shao2026medicalagentsbenchcomplexmedicalreasoning} & \raggedright GSEM \citep{han2026gsemgraphbasedselfevolvingmemory} & \raggedright 2026-03-23 & \raggedright mean of the 5 subsets GSEM reports & 56.9 (489) & 49.5 & +7.4 & +15\% \\
\raggedright Biomni-Eval1 \citep{Huang2025.05.30.656746} & \raggedright S1-NexusAgent \citep{nexusagentteam2026s1nexusagentselfevolvingagentframework} & \raggedright 2026-02-10 & \raggedright task macro & 84.5 (419) & 76.1 & +8.4 & +11\% \\
\addlinespace
\multicolumn{8}{@{}l}{\textit{Finance} (Codex at or above the published score on 2 of 3)} \\
\raggedright FinanceMath \citep{zhao2024financemathknowledgeintensivemathreasoning} & \raggedright MoCA-Agent \citep{abdallah2026mocaagentmarketofclaimscodeagent} & \raggedright 2026-06-17 & \raggedright accuracy & 79.0 (200) & 76.0 & +3.0 & +4\% \\
\raggedright MultiHiertt \citep{zhao2022multihierttnumericalreasoningmulti} & \raggedright MoCA-Agent \citep{abdallah2026mocaagentmarketofclaimscodeagent} & \raggedright 2026-06-17 & \raggedright answer accuracy & 72.1 (1044) & 71.2 & +1.0 & +1\% \\
\raggedright MortarBench$^*$ \citep{toles2026mortarbenchevaluatingmortgageloan} & \raggedright CRIT \citep{toles2026mortarbenchevaluatingmortgageloan} & \raggedright 2026-08-25 & \raggedright exact match (released 90 cases; paper used 188) & 80.0 (90) & 80.5 & $-$0.5 & $-$1\% \\
\addlinespace
\multicolumn{8}{@{}l}{\textit{Business analytics} (Codex at or above the published score on 0 of 1)} \\
\raggedright InsightBench$^*$ \citep{sahu2025insightbenchevaluatingbusinessanalytics} & \raggedright DataSTORM \citep{liu2026datastormdeepresearchlargescale} & \raggedright 2026-08-26 & \raggedright insight score (69 of 100 datasets; authors' released per-dataset scores) & 52.7 (69) & 61.5 & $-$8.8 & $-$14\% \\
\addlinespace
\multicolumn{8}{@{}l}{\textit{Operations} (Codex at or above the published score on 1 of 1)} \\
\raggedright IndustryOR \citep{Huang_2025} & \raggedright ReLoop \citep{lian2026reloopstructuredmodelingbehavioral} & \raggedright 2026-08-16 & \raggedright accuracy & 75.0 (100) & 68.0 & +7.0 & +10\% \\
\addlinespace
\multicolumn{8}{@{}l}{\textit{Search and retrieval} (Codex at or above the published score on 2 of 4)} \\
\raggedright STaRK-PrimeKG \citep{wu2024starkbenchmarkingllmretrieval} & \raggedright ARK \citep{polonuer2026autonomousknowledgegraphexploration} & \raggedright 2026-04-28 & \raggedright Hit@1 & 74.0 (2801) & 48.2 & +25.8 & +53\% \\
\raggedright BRIGHT \citep{su2025brightrealisticchallengingbenchmark} & \raggedright RARG+ \citep{li2026newrolerelevanceguiding} & \raggedright 2026-08-03 & \raggedright nDCG@10 & 61.1 (423) & 53.4 & +7.7 & +14\% \\
\raggedright CRAG (KG)$^\dagger$ \citep{yang2024cragcomprehensiverag} & \raggedright CacheRAG \citep{sun2026cacheragsemanticcachingretrievalaugmented} & \raggedright 2026-06-08 & \raggedright truthfulness $\times$100 & 68.2 (578) & 71.1 & $-$2.9 & $-$4\% \\
\raggedright GISA$^*$ \citep{zhu2026gisabenchmarkgeneralinformationseeking} & \raggedright SearchOS \citep{zhang2026searchosv1robustopendomaininformationseeking} & \raggedright 2026-07-16 & \raggedright Table Item F1 (table questions of gisa\_100) & 72.7 (59) & 76.9 & $-$4.2 & $-$5\% \\
\addlinespace
\multicolumn{8}{@{}l}{\textit{Reasoning} (Codex at or above the published score on 2 of 3)} \\
\raggedright OOLONG \citep{bertsch2025oolongevaluatinglongcontext} & \raggedright EnSI-RAG \citep{meng2026ensiragentitystructureindexedretrievalaugmentedgeneration} & \raggedright 2026-08-21 & \raggedright official score & 74.5 (192) & 71.8 & +2.6 & +4\% \\
\raggedright ELAIPBench \citep{dai2026elaipbenchbenchmarkexpertlevelartificial} & \raggedright AgentSPEX \citep{wang2026agentspexagentspecificationexecution} & \raggedright 2026-04-14 & \raggedright exact match & 45.2 (403) & 43.7 & +1.5 & +3\% \\
\raggedright Test of Time \citep{fatemi2024testtimebenchmarkevaluating} & \raggedright REMem-I \citep{shu2026rememreasoningepisodicmemory} & \raggedright 2026-02-28 & \raggedright accuracy & 89.3 (280) & 93.1 & $-$3.8 & $-$4\% \\
\addlinespace
\multicolumn{8}{@{}l}{\textit{Tables} (Codex at or above the published score on 2 of 2)} \\
\raggedright SSTQA \citep{tang2025straptorllmpoweredsemistructuredtable} & \raggedright ASTRA \citep{guo2026astraadaptivesemantictree} & \raggedright 2026-05-26 & \raggedright judge accuracy (Chinese split) & 86.7 (764) & 81.9 & +4.8 & +6\% \\
\raggedright SciTab \citep{lu2023scitabchallengingbenchmarkcompositional} & \raggedright CoT+MIPROv2 \citep{du2026analyzingllminstructionoptimization} & \raggedright 2026-02-20 & \raggedright accuracy (paper's 429-question test split) & 72.7 (429) & 70.6 & +2.1 & +3\% \\
\addlinespace
\bottomrule
\end{tabular}

\vspace{3pt}
\parbox{\textwidth}{\scriptsize
The sections correspond to the eight groups in Figure~\ref{fig:main-results}. A benchmark built around one field is grouped by that field (natural sciences, biomedicine, finance, business analytics, or operations). The others are grouped by the skill they test (search and retrieval, reasoning, or tables). Three benchmarks whose material comes from a field but whose task tests a general skill are also grouped by skill: STaRK-PrimeKG, which tests retrieval on a biomedical knowledge graph; SciTab, which checks claims against tables from scientific papers; and ELAIPBench, which asks questions about AI research papers. The groups describe these 20 benchmarks only. Codex falls furthest below the published score on
ChemBench, InsightBench, and MatSciBench. Three rows do not use the paper's main result: on BRIGHT the published agent is RARG+, the strongest configuration
in RARG's paper; on MedAgentsBench the published score is 49.5, the mean of GSEM's five MedAgentsBench cells (GSEM's
printed averages, 69.24 and 70.90, also cover MedR-Bench); on InsightBench it is 61.5, the mean of the authors' released per-dataset scores over 69 of the 100 datasets (the
paper prints 61.9, the mean over all 100); the other 31 datasets share one data file in which no pattern was planted
(Appendix~\ref{app:s4-rigor}). On BRIGHT,
Table~\ref{tab:l4l} runs RARG, because RARG+'s entry-point module was never released
(Appendix~\ref{app:s4-samples}). $^*$Codex is scored on the purpose-built agent's subset or released cases (the metric column
says which). $^\dagger$Truthfulness: the share of correct answers minus the share of hallucinated answers,
$\times 100$. Notes on individual rows follow the table.}
\end{table}

\paragraph{Published backbones.}
Each published score in Table~\ref{tab:fig1-full} was obtained with its agent's own backbone model: ARK with GPT-4.1
(STaRK-PrimeKG), RARG+ with GPT-5.4-mini (BRIGHT), ASTRA with DeepSeek-V3 (SSTQA), CacheRAG with DeepSeek-V3 (CRAG),
EnSI-RAG with GPT-4.1 and GPT-4.1-mini (OOLONG), SearchOS with GLM-5 and Qwen3.5-35B-A3B (GISA), CoT+MIPROv2 with
GPT-4o (SciTab), Earth-Agent with GPT-5 (EarthBench), S1-NexusAgent with Claude-4.5-Sonnet (MatSciBench, ChemBench,
and Biomni-Eval1), FrontierAgent with Apodex~1.1, whose weights are not released (FrontierScience), AgentSPEX with
GPT-5 at high reasoning effort (ELAIPBench), GSEM with Qwen3.5-35B (MedAgentsBench), ReLoop with Claude Opus 4.6
(IndustryOR), MoCA-Agent with Qwen3.6-27B (FinanceMath and MultiHiertt), DataSTORM with GPT-5 (InsightBench), CRIT
with Gemini 3.1 Pro (MortarBench), and REMem-I with GPT-4.1-mini (Test of Time). Codex runs on \texttt{gpt-5.6-sol}
at medium reasoning effort on every row.

\paragraph{Notes on individual rows.}
\emph{SSTQA.} ASTRA's paper does not name the language of the split it reports; its released code reads only the
Chinese split, on which Codex is scored. Codex's answers are judged by GPT-5 with ASTRA's released judge prompt, and
ASTRA's paper also uses a GPT-5 judge.
\emph{OOLONG.} Codex answers the first 192 questions of the synthetic test split at context length 262{,}144, the
instances EnSI-RAG reports, with the context in its prompt. OOLONG's official partial-credit scorer grades Codex;
EnSI-RAG's published score uses an LLM judge for non-numeric answers.
\emph{SciTab.} CoT+MIPROv2's published score uses prompts optimized on SciTab's labeled training data.
\emph{Test of Time.} Codex answers 280 of the 2{,}800 questions, one for each combination of question type, graph
generator, and ordering. REMem-I's 93.1 is its main-table result with GPT-4.1-mini; the 99.0 that its appendix text
reports with GPT-5-chat has no table entry and is not used.
\emph{ELAIPBench.} AgentSPEX's published score uses high reasoning effort; Codex, and AgentSPEX in
Table~\ref{tab:l4l}, use medium.
\emph{IndustryOR.} Answers are scored at ReLoop's relative tolerance of $10^{-6}$ against the benchmark's original
answer key, which ReLoop's published score uses.
\emph{MultiHiertt.} The metric is MoCA-Agent's answer accuracy on the 1{,}044 questions of the development split,
whose answers are public, rather than the benchmark's exact match and F1.
\emph{CRAG (KG).} Codex works from the benchmark's mock knowledge-graph API, as CacheRAG does, on all 578
knowledge-graph questions. \texttt{claude-sonnet-4.5} judges Codex's answers, since CRAG's official judges are
retired; CacheRAG's published score was judged by Llama-3.1-70B-Instruct.
\emph{GISA.} SearchOS's published score takes the best of three runs on each question; Codex's score comes from one run.
On questions whose answer is a table, SearchOS's released evaluation code also gives the agent a format hint for each
column by default. An LLM writes these hints from the gold answer table's header and first five rows and is instructed
not to copy its values. SearchOS's paper does not mention these hints, and our runs of SearchOS turn them off.
\emph{FrontierScience.} Codex is scored on 59 of the 60 research problems; the other was removed because Codex's
trace reached a leaked answer (Section~\ref{sec:rigor}).
\emph{EarthBench.} Earth-Agent's published score, 66.0, is the GPT-5 result in the latest arXiv version of its paper
(v3); versions 1 and 2 print 65.6 in the same cell, which Earth-Agent's released outputs reproduce (162 of 247).
\emph{Biomni-Eval1.} Codex runs in the benchmark's official setting, with the E1 data lake and open web access. It is
scored on 419 of the 433 tasks: screening its traces removed 14, including every task whose trace reached a leaked
answer (Section~\ref{sec:rigor}). The metric is the macro average over the benchmark's ten task types.
\emph{ChemBench.} Codex, with open web access, is scored on a stratified 25\% sample of the 2{,}785 questions, less
one question whose trace reached a leaked answer; S1-NexusAgent's paper does not name the questions its score covers.

\subsection{Benchmarks outside the paired suite}
\label{app:supplementary-results}
Two further benchmarks have a Codex result but no entry in Figure~\ref{fig:main-results} or Table~\ref{tab:l4l},
because their purpose-built agents cannot be run as published (Table~\ref{tab:exclusions}).

\paragraph{LLM-SRBench.} On all 129 problems, Codex meets the benchmark's Acc$_{0.1}$ criterion (relative error at
most 0.1 at every test point) on 116 (89.9\%), against FunctionEvolve's published 87.6\% (113 of 129) with Claude
Opus 4.6; FunctionEvolve's search stops on a threshold calibrated on the ground-truth equation.

\paragraph{LongBench v2.} DeLM, its purpose-built agent, released no code for LongBench v2, which is therefore not in
the paired suite. On the 125 multi-document QA questions that DeLM reports, Codex scores 61.5, the unweighted mean of
its accuracies on the five sub-domains, against DeLM's published 60.1, a mean over three runs with GPT-5.4 and a
DeepSeek-V4-Flash summarizer. Codex receives each document as a file, with an instruction that suggests a strategy
for searching it; LongBench v2's official prompt contains no such strategy.

\section{Details for Section~\ref{sec:experiments}}
\label{app:s4}

This appendix holds the procedural details behind Section~\ref{sec:experiments}: how the paired instances
were drawn, the evaluation checks behind RQ1, how we labeled the reasons for each win, and
the failure patterns behind Figure~\ref{fig:failure-families}. We abbreviate S1-NexusAgent as S1.

\subsection{Paired samples}
\label{app:s4-samples}

\begin{table}[p]
\setlength{\abovecaptionskip}{0pt}%
\caption{%
Full version of Table~\ref{tab:l4l}: the general coding agent and the purpose-built agent on the same instances and backbone. Scores are on a 0--100 scale in each
benchmark's own metric. $\Delta$ is Codex minus the purpose-built agent, with its 95\% paired bootstrap
interval. \textbf{Bold} rows differ at $p<.05$, and the sign of $\Delta$ shows which agent is better.
$n$: instances compared, with their share of the benchmark ($2\times25\%$: two disjoint 25\% samples). C/P:
instances that only Codex, or only the purpose-built agent, answers correctly (for continuous metrics,
scores higher on). $p$: exact McNemar test, or a paired sign-flip test for continuous metrics.
Cost$\times$: the purpose-built agent's model cost divided by Codex's, on instances both answer correctly
(GISA and InsightBench: all paired instances; $^\dagger$: whole-run totals). Rows are grouped by the
information the general coding agent and the purpose-built agents work from (Section~\ref{sec:task-dependence}).}
\label{tab:s4-full}
\centering
\scriptsize
\setlength{\tabcolsep}{2.2pt}
\renewcommand{\arraystretch}{0.9}
\newcommand{\sigcell}[1]{\textbf{#1}}
\newcommand{\pbcell}[2]{\raggedright #1 \citep{#2}}
\begin{tabular}{@{}p{1.85cm}p{1.9cm}rlrrlrrr@{}}
\toprule
Benchmark & Purpose-built agent & $n$ (sample) & Metric & Codex & \shortstack[r]{Purpose-\\built} & $\Delta$ [95\% CI] & C/P & $p$ & Cost$\times$ \\
\midrule
\multicolumn{10}{@{}l}{\textit{Purpose-built agent converts or filters input that Codex reads in full}} \\
\pbcell{\sigcell{SSTQA (zh)$^{a}$}}{tang2025straptorllmpoweredsemistructuredtable} & \pbcell{\sigcell{ASTRA}}{guo2026astraadaptivesemantictree} & \sigcell{191 (25\%)} & \sigcell{acc.} & \sigcell{85.3} & \sigcell{77.5} & \sigcell{+7.9 [+1.2, +15.9]} & \sigcell{19/4} & \sigcell{.003} & \sigcell{1.60} \\
\pbcell{\sigcell{Test of Time}}{fatemi2024testtimebenchmarkevaluating} & \pbcell{\sigcell{REMem-I}}{shu2026rememreasoningepisodicmemory} & \sigcell{280 (10\%)} & \sigcell{EM} & \sigcell{89.3} & \sigcell{82.5} & \sigcell{+6.8 [+2.9, +11.0]} & \sigcell{23/4} & \sigcell{$<$.001} & \sigcell{0.65} \\
\pbcell{MortarBench}{toles2026mortarbenchevaluatingmortgageloan} & \pbcell{CRIT}{toles2026mortarbenchevaluatingmortgageloan} & 90 (100\%) & EM & 80.0 & 73.3 & +6.7 [0.0, +13.0] & 9/3 & .15 & 0.50 \\
\pbcell{\sigcell{STaRK-PrimeKG}}{wu2024starkbenchmarkingllmretrieval} & \pbcell{\sigcell{ARK}}{polonuer2026autonomousknowledgegraphexploration} & \sigcell{700 (25\%)} & \sigcell{Hit@1} & \sigcell{72.9} & \sigcell{67.3} & \sigcell{+5.6 [+2.7, +8.6]} & \sigcell{68/29} & \sigcell{$<$.001} & \sigcell{1.10} \\
\pbcell{ELAIPBench}{dai2026elaipbenchbenchmarkexpertlevelartificial} & \pbcell{AgentSPEX}{wang2026agentspexagentspecificationexecution} & 403 (100\%) & EM & 45.2 & 45.7 & $-$0.5 [$-$5.1, +4.0] & 40/42 & .91 & 1.24 \\
\addlinespace
\multicolumn{10}{@{}l}{\textit{The general coding agent and the purpose-built agents have the same information}} \\
\pbcell{FrontierScience}{wang2026frontierscienceevaluatingaisability} & \pbcell{FrontierAgent}{an2026apodex11scalingagentic} & 15 (25\%) & rubric pass & 73.3 & 60.0 & +13.3 [0.0, +33.3] & 2/0 & .50 & 4.92 \\
\pbcell{\sigcell{Biomni-Eval1}}{Huang2025.05.30.656746} & \pbcell{\sigcell{S1-NexusAgent}}{nexusagentteam2026s1nexusagentselfevolvingagentframework} & \sigcell{203 (47\%)} & \sigcell{EM} & \sigcell{86.2} & \sigcell{79.3} & \sigcell{+6.9 [+2.5, +11.3]} & \sigcell{19/5} & \sigcell{.007} & \sigcell{4.47} \\
\pbcell{\sigcell{CRAG (KG)$^{c}$}}{yang2024cragcomprehensiverag} & \pbcell{\sigcell{CacheRAG}}{sun2026cacheragsemanticcachingretrievalaugmented} & \sigcell{578 (100\%)} & \sigcell{truthfulness} & \sigcell{68.2} & \sigcell{63.1} & \sigcell{+5.0 [+0.9, +9.3]} & \sigcell{34/21} & \sigcell{.02} & \sigcell{1.63} \\
\pbcell{IndustryOR}{Huang_2025} & \pbcell{ReLoop}{lian2026reloopstructuredmodelingbehavioral} & 100 (100\%) & acc. & 75.0 & 70.0 & +5.0 [$-$1.0, +11.0] & 7/2 & .18 & 1.18 \\
\pbcell{ChemBench$^{b}$}{mirza2024largelanguagemodelssuperhuman} & \pbcell{S1-NexusAgent}{nexusagentteam2026s1nexusagentselfevolvingagentframework} & 330 (12\%) & acc. & 81.8 & 80.0 & +1.8 [$-$1.2, +4.8] & 15/9 & .31 & 2.20 \\
\pbcell{MultiHiertt}{zhao2022multihierttnumericalreasoningmulti} & \pbcell{MoCA$^*$}{abdallah2026mocaagentmarketofclaimscodeagent} & 261 (25\%) & acc. & 77.4 & 75.9 & +1.5 [$-$1.5, +4.6] & 10/6 & .45 & 2.73$^\dagger$ \\
\pbcell{SciTab}{lu2023scitabchallengingbenchmarkcompositional} & \pbcell{CoT+MIPROv2}{du2026analyzingllminstructionoptimization} & 306 (25\%) & acc. & 72.9 & 71.9 & +1.0 [$-$2.3, +4.2] & 15/12 & .70 & 0.14 \\
\pbcell{MatSciBench$^{e}$}{zhang2026matscibenchbenchmarkingreasoningability} & \pbcell{S1-NexusAgent}{nexusagentteam2026s1nexusagentselfevolvingagentframework} & 244 (24\%) & acc. & 78.7 & 78.7 & 0.0 [$-$1.2, +2.7] & 8/8 & 1.00 & 2.40 \\
\pbcell{FinanceMath}{zhao2024financemathknowledgeintensivemathreasoning} & \pbcell{MoCA$^*$}{abdallah2026mocaagentmarketofclaimscodeagent} & 200 (100\%) & acc. & 79.0 & 79.0 & 0.0 [$-$4.5, +4.5] & 10/10 & 1.00 & 1.95$^\dagger$ \\
\pbcell{GISA$^{f}$}{zhu2026gisabenchmarkgeneralinformationseeking} & \pbcell{SearchOS}{zhang2026searchosv1robustopendomaininformationseeking} & 50 (50\% of gisa\_100) & per-format & 60.8 & 66.9 & $-$6.1 [$-$16.5, +3.5] & 22/15 & .24 & 17.82 \\
\pbcell{\sigcell{OOLONG}}{bertsch2025oolongevaluatinglongcontext} & \pbcell{\sigcell{EnSI-RAG}}{meng2026ensiragentitystructureindexedretrievalaugmentedgeneration} & \sigcell{79 (41\%)} & \sigcell{partial credit} & \sigcell{74.6} & \sigcell{82.3} & \sigcell{$-$7.7 [$-$13.4, $-$2.4]} & \sigcell{7/17} & \sigcell{.03} & \sigcell{0.51} \\
\pbcell{\sigcell{InsightBench$^{g}$}}{sahu2025insightbenchevaluatingbusinessanalytics} & \pbcell{\sigcell{DataSTORM}}{liu2026datastormdeepresearchlargescale} & \sigcell{25 (25\%)} & \sigcell{G-Eval} & \sigcell{44.9} & \sigcell{55.3} & \sigcell{$-$10.3 [$-$14.5, $-$4.6]} & \sigcell{4/21} & \sigcell{.004} & \sigcell{27.94} \\
\addlinespace
\multicolumn{10}{@{}l}{\textit{Purpose-built agent uses data or tools that Codex is not told about}} \\
\pbcell{BRIGHT}{su2025brightrealisticchallengingbenchmark} & \pbcell{RARG}{li2026newrolerelevanceguiding} & 106 (25\%) & nDCG@10 & 62.9 & 60.8 & +2.1 [$-$1.6, +5.8] & 36/32 & .27 & 0.48 \\
\pbcell{MedAgentsBench}{shao2026medicalagentsbenchcomplexmedicalreasoning} & \pbcell{GSEM}{han2026gsemgraphbasedselfevolvingmemory} & 432 (2$\times$25\%) & acc. & 47.9 & 46.8 & +1.2 [$-$1.9, +4.2] & 25/20 & .55 & 1.78 \\
\pbcell{\sigcell{EarthBench$^{d}$}}{feng2026earthagentunlockinglandscapeearth} & \pbcell{\sigcell{Earth-Agent}}{feng2026earthagentunlockinglandscapeearth} & \sigcell{54 (22\%)} & \sigcell{acc.} & \sigcell{61.1} & \sigcell{81.5} & \sigcell{$-$20.4 [$-$35.2, $-$5.6]} & \sigcell{4/15} & \sigcell{.02} & \sigcell{0.78} \\
\bottomrule
\end{tabular}

\parbox{\textwidth}{\fontsize{6.5}{7.4}\selectfont
Seven purpose-built agents (ASTRA, REMem-I, EnSI-RAG, SearchOS, Earth-Agent, FrontierAgent, and DataSTORM) run one helper step on the smaller \texttt{gpt-5.6-luna}. FrontierAgent is the
released scaffold of Apodex~1.1, the system behind the published score in Figure~\ref{fig:main-results}, whose
model is not released. MoCA$^*$ is the released MoCA-Agent, which lacks one unreleased component.
$^a$ASTRA runs its paper's headline configuration, Adaptive Selection, in which a selector chooses between its textual and symbolic answers.
$^b$The general coding agent and the purpose-built agent had web access, which the benchmark allows.
$^c$The share is of CRAG's 578 knowledge-graph questions, not of the 1,335 in Table~\ref{tab:s4-samples}.
The general coding agent and the purpose-built agent work from the benchmark's official mock knowledge-graph API (KDD Cup 2024). A departure
from our scoring rule: CRAG's official judges are retired, so
\texttt{claude-sonnet-4.5} judges the general coding agent and the purpose-built agent.
$^d$The 54 of 61 sampled tasks on which the benchmark's two released answer keys agree. Scored
against the second key on all 61, the difference is not significant (Codex 62.3, Earth-Agent 73.8,
$p=.21$).
$^e$The seeded 25\% sample (256 questions) without the twelve questions voided for answer leakage
(Section~\ref{sec:rigor}).
$^f$The 50 questions of SearchOS's own 100-question evaluation subset (gisa\_100) that the general coding agent and the purpose-built agent ran.
A departure from our scoring rule: each question is scored with the official scorer's metric for its
answer type.
$^g$Our shared-backbone DataSTORM run on the seeded 25\% sample (25 datasets). Codex receives
InsightBench's official instruction, and the same \texttt{gpt-4o} judge scores the general coding agent and the purpose-built agent. Against the
per-dataset scores that DataSTORM's authors published with the same judge, on the 69 datasets whose tables are
valid, Codex is also significantly behind (52.7 vs.\ 61.5, $\Delta=-8.8$ [$-$12.3, $-$5.1], $p<.001$).}
\end{table}

\paragraph{Instances.}
An \emph{instance} is one test case that a benchmark scores: a question on most
benchmarks, a dataset on InsightBench, a task on EarthBench and Biomni-Eval1, and a search query on BRIGHT. The general coding agent and the purpose-built agents answer the same instances on every benchmark. On CRAG's knowledge-graph subset, ELAIPBench,
FinanceMath, IndustryOR, and MortarBench, the general coding agent and the purpose-built agents ran every instance, so we compare them on the full
set. On the other fifteen benchmarks, we drew a seeded sample before running the purpose-built agent,
stratified by the benchmark's own categories where it has them (Table~\ref{tab:s4-samples}).
For a benchmark $b$ with paired instances $I_b$, let $s^C_i$ and $s^P_i$ be the scores of the general coding agent and
the purpose-built agent on instance $i\in I_b$. We report the mean paired difference
$\Delta_b=\frac{1}{|I_b|}\sum_{i\in I_b}(s^C_i-s^P_i)$ with its 95\% paired bootstrap interval, and count the general
coding agent's and the purpose-built agent's wins, $W^{C}_b=|\{i\in I_b: s^C_i>s^P_i\}|$ and $W^{P}_b=|\{i\in I_b:
s^P_i>s^C_i\}|$.

\paragraph{Draws.}
Table~\ref{tab:s4-samples} lists, for every row of Table~\ref{tab:l4l}, the population, the paired
sample, and the seeds of every draw. Each draw except STaRK's (simple random) is stratified by the
benchmark's own categories, allocates instances to categories in proportion with largest remainders, and
reproduces exactly from its seeds. A second seed shuffles the order in which instances are run. Two
exceptions: 150 of ChemBench's 280 were chosen without a recorded seed, and only the other 130 are seeded;
OOLONG's 79 are drawn at random within its context-window strata,
though not exactly in proportion to them. Every draw in Table~\ref{tab:s4-samples} was fixed before
the purpose-built agent's run that uses it. Codex's results on a sample come either from a full-set run restricted to the sampled instances or
from a run on exactly those instances.

\begin{table}[h]
\caption{Paired instances for the 20 rows of Table~\ref{tab:l4l}.}
\label{tab:s4-samples}
\centering\scriptsize
\setlength{\tabcolsep}{3pt}
\begin{tabular}{@{}lrrp{0.48\textwidth}l@{}}
\toprule
Benchmark & Population & $n$ & Sample & Seeds \\
\midrule
SSTQA (zh) & 764 & 191 & 25\%, question type $\times$ difficulty & 20260920 \\
STaRK-PrimeKG & 2,801 & 700 & 25\%, simple random & 20260917 \\
Test of Time & 2,800 & 280 & one question per question type $\times$ graph generator $\times$ ordering & 20260822 \\
MortarBench & 90 & 90 & full set (the general coding agent and the purpose-built agent ran all 90) & -- \\
ELAIPBench & 403 & 403 & full set (the general coding agent and the purpose-built agent ran all 403) & -- \\
IndustryOR & 100 & 100 & full set (the general coding agent and the purpose-built agent ran all 100) & -- \\
FinanceMath & 200 & 200 & full set (the general coding agent and the purpose-built agent ran all 200) & -- \\
CRAG (KG) & 1,335 & 578 & all 578 knowledge-graph questions (the general coding agent and the purpose-built agent ran all of them) & -- \\
EarthBench & 247 & 54 & 25\% by modality (61); the 54 on which both released keys agree & 20260917 \\
BRIGHT & 423 & 106 & 25\% by domain & 20260917 \\
ChemBench & 2,785 & 330 & 280 by topic $\times$ kind (150 chosen without a recorded seed, 130 seeded) and a disjoint 50 & 20260917, 20260921 \\
Biomni-Eval1 & 433 & 203 & two disjoint 25\% draws by task (216), minus 13 removed in trace screening & 20260917, 20260921 \\
MatSciBench & 1,025 & 244 & 25\% by answer type (256), minus 12 leak voids & 20260917 \\
MultiHiertt & 1,044 & 261 & 25\% by answer type & 20260917 \\
SciTab & 1,224 & 306 & 25\% by gold label & 20260917 \\
MedAgentsBench & 862 & 432 & two disjoint 25\% draws by subset & 20260917, 20260921 \\
OOLONG & 192 & 79 & drawn at random within context-window strata & 20260917, 20260925, 20260926 \\
FrontierScience & 60 & 15 & 25\% by subject; one leaked question replaced by a seeded draw & 20260917, 20260923 \\
GISA & 100 & 50 & 50\% of SearchOS's gisa\_100: 15 from our 25\% draw by question type $\times$ answer type, 35 by answer type & 20260917, 20260924 \\
InsightBench & 100 & 25 & 25\% by domain; published-prediction comparison on the 69 datasets with valid tables & 20260917 \\
\bottomrule
\end{tabular}
\end{table}

\paragraph{Changes to the released agents.}
Seven purpose-built agents (ASTRA, REMem-I, EnSI-RAG, SearchOS, Earth-Agent, FrontierAgent, and DataSTORM) run one helper step on the smaller \texttt{gpt-5.6-luna}. For six of them, the release or its documentation gives that step to a separate model: ASTRA's answer selector is Qwen3-8B in its paper and GPT-4o-mini in its code, EnSI-RAG and SearchOS name a smaller model, Earth-Agent and DataSTORM run the step on GPT-4o, and
FrontierAgent's documentation recommends a small model for it. REMem-I's paper uses one model for both roles,
so its split is ours. With its fact extraction also on the backbone, REMem-I answers 60 of the first 70 Test of Time
questions correctly, the same number as in our run. GSEM's release embeds its memory with DashScope's hosted text-embedding-v4; we
re-embed the shipped memory with NV-Embed-v2. Appendix Table~\ref{tab:nonbackbone} lists every model other
than the backbone that each purpose-built agent uses. CoT+MIPROv2 releases no optimized program, so we run its released optimizer with the
repository defaults on the paper's training data. MoCA$^*$ is the released MoCA, which lacks the
unreleased proposer and therefore its selector committee and arbiter. On SSTQA, ASTRA runs its paper's headline configuration, Adaptive Selection, in which the selector chooses between the textual and the symbolic answer. On BRIGHT we run RARG rather than RARG+, the stronger configuration in the same
paper that Figure~\ref{fig:main-results} shows. RARG+ gives the agent a few query-relevant paragraphs as an
entry point, but the module that selects them is not in the public repository, and the paper does not specify
it (paragraph count, splitting rule, scoring model). Without the module, the released RARG+ configuration
runs as RARG, so it cannot reproduce RARG+'s 53.4.

\paragraph{Width of the intervals.}
We call a difference significant when the paired test (exact McNemar, or sign-flip for continuous metrics) gives
$p<.05$, and call the other benchmarks not distinguishable. Among these 12 benchmarks, the interval stays within about five points on
ChemBench, FinanceMath, MatSciBench, MedAgentsBench, MultiHiertt, and SciTab, and just over five on ELAIPBench
($-5.1$ to $+4.0$) and BRIGHT ($-1.6$ to $+5.8$). On FrontierScience, MortarBench, IndustryOR, and GISA it cannot rule out a difference of
ten points or more.

\paragraph{Sensitivity.}
Three verdicts depend on a reporting choice: EarthBench's on the answer key, and CRAG's and Biomni-Eval1's on the
sample (notes $c$ and $d$ of Table~\ref{tab:s4-full}). Scored
against EarthBench's first released key on all 61 sampled tasks, its verdict is unchanged ($p=.007$), but
against its second key the agents are not distinguishable (Codex 62.3, Earth-Agent 73.8, $p=.21$). On seeded 25\% samples of the five benchmarks compared on their full
sets, every verdict is the same as on the full set except CRAG's, which is not distinguishable on its
145-instance sample ($\Delta=+3.4$ [$-4.8$, $+12.4$], $p=.54$). On all 578 questions, Codex stays ahead
without the 19 questions for which the knowledge-graph results that CacheRAG retrieves in advance are
empty ($\Delta=+5.0$, $p=.03$). For RQ1 we classified all 578 CRAG questions by whether these results
contain the answer: 471 do, 59 do not, and 48 rest on a false premise. On
the false-premise questions, Codex scores higher on 3 and CacheRAG on 5 ($p=1.0$). On one of Biomni-Eval1's
two 25\% draws alone, the agents are not distinguishable (87 vs.\ 85 of 101, $p=.75$). InsightBench's verdict is the same under
both comparisons: DataSTORM is significantly better than Codex both in our shared-backbone run
(Table~\ref{tab:l4l}) and against the per-dataset scores its authors published for the 69 datasets with valid
tables (Table~\ref{tab:s4-full}, note $g$). Other readings leave verdicts unchanged. On GISA, SearchOS's own scorer gives 64.8 vs.\ 68.1
($\Delta=-3.3$, $p=.46$). On one of MedAgentsBench's two 25\% draws alone, the verdict is the same (51.4 vs.\ 48.6, $p=.31$). SciTab's 306 include 21 instances that also appear in CoT+MIPROv2's optimization data. On the
other 285 the difference is $+0.4$ points ($p=1.0$).

\begin{figure}[t]
\centering
\includegraphics[width=\textwidth]{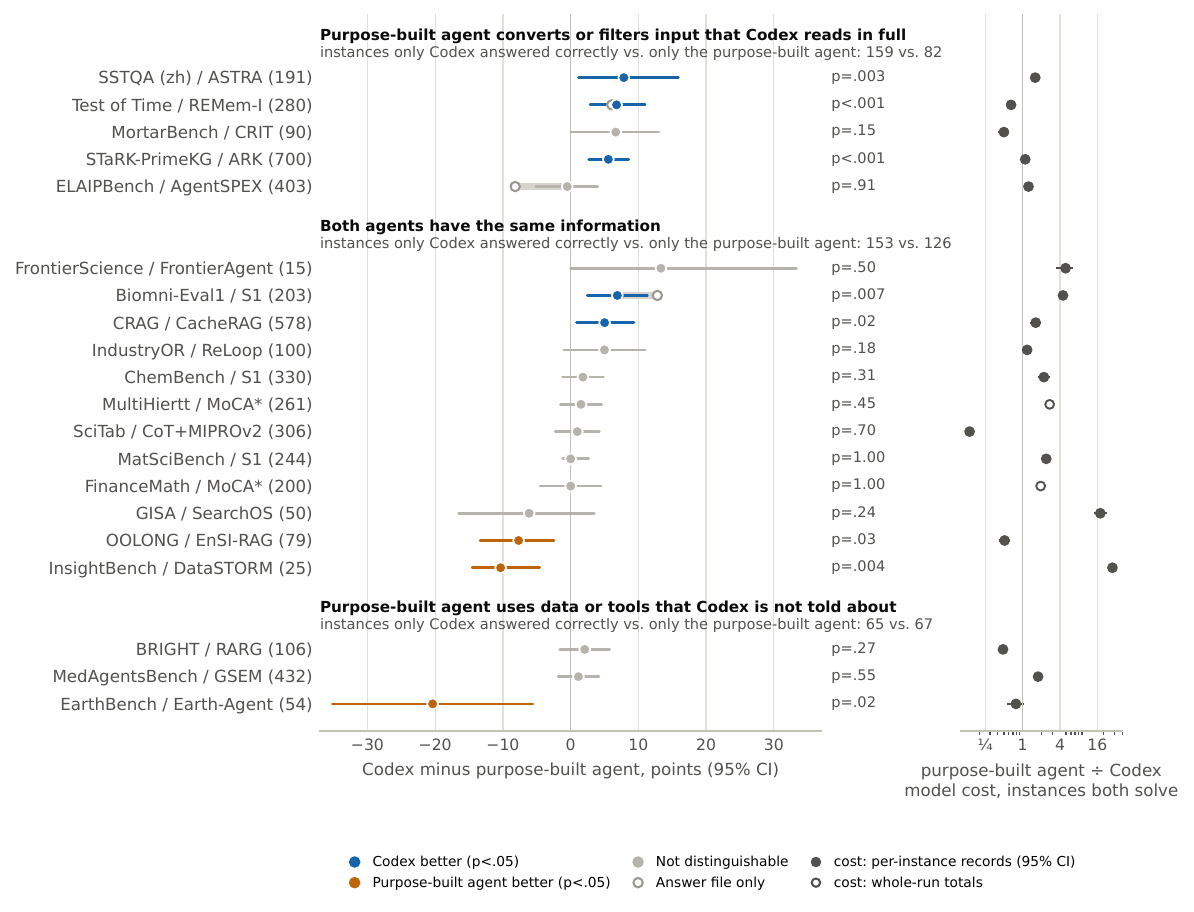}
\caption{\textbf{Paired differences and model cost on the 20 benchmarks.} Left: Codex minus the
purpose-built agent with 95\% CI, grouped as in Table~\ref{tab:l4l}. Each group header gives the pooled
number of instances won by only the general coding agent or only the purpose-built agents. Hollow markers show the difference when only the general coding agent's and the purpose-built agents' answer
files are read. Right: the purpose-built agent's model cost relative to Codex. Filled markers use per-instance
cost records on instances the general coding agent and the purpose-built agents solve, with 95\% CIs. Hollow markers (MultiHiertt, FinanceMath) use whole-run totals over all instances. The
six cheaper agents hand work to a smaller model (REMem-I, EnSI-RAG), a precomputed index (RARG), a
single prompt (CoT+MIPROv2), or a few calls (CRIT, Earth-Agent).}
\label{fig:rq3-tradeoffs}
\end{figure}

\paragraph{Cost and model calls.}
Per-instance cost ratios cover the instances of Table~\ref{tab:l4l} that the general coding agent and the purpose-built agents solve, for example
184 on MatSciBench, 255 on ChemBench, and 156 on Biomni-Eval1. GISA's and InsightBench's cost ratios cover all
paired instances (50 and 25). Where an agent's usage records do not attribute model calls to instances, we assign each call to its instance
from the agent's own logs (by time window, or by matching token counts or request text); MoCA's logs do
not allow this, so its two ratios use whole-run totals.
The purpose-built agent also makes more model calls per instance than Codex on 16 of the 20 benchmarks
(Table~\ref{tab:s4-calls}). Seven agents send part of their calls to the smaller \texttt{gpt-5.6-luna}. Counting only
calls to the shared backbone, the purpose-built agent makes more on 15: EnSI-RAG labels the records with
\texttt{gpt-5.6-luna} and answers with one backbone call. We also compared cost by outcome on five benchmarks:
Biomni-Eval1, ChemBench, EarthBench, IndustryOR, and MatSciBench. There the purpose-built agent spends
2.06 times as much per correct answer (95\% CI 0.98--3.28).
Figure~\ref{fig:rq3-tradeoffs} plots each benchmark's cost ratio beside its paired difference. A higher cost
rarely comes with a higher score. Of the 14 benchmarks on which the purpose-built agent costs more, it is
significantly better on one, InsightBench, where DataSTORM costs 28 times as much as Codex, the largest ratio
of all, and Codex is significantly better on four (SSTQA, STaRK-PrimeKG, CRAG, and Biomni-Eval1). Of the 16 on
which the purpose-built agent makes more model calls, it is significantly better on two, OOLONG and
InsightBench. Two of the three benchmarks on which the purpose-built agent is significantly better, EarthBench
and OOLONG, are ones on which it costs less than Codex. At list price, without the discount for cached input,
the purpose-built agent costs more on 8 of the 20 benchmarks.

\begin{table}[h]
\caption{Model calls per instance, mean over the paired instances of Table~\ref{tab:l4l}. A call is one completed
request to a language model. A purpose-built agent's calls to the shared backbone and to the smaller
\texttt{gpt-5.6-luna} are listed separately. Models that an agent hosts locally (CacheRAG's router, embedding
models) are not counted.}
\label{tab:s4-calls}
\centering\scriptsize
\setlength{\tabcolsep}{4pt}
\begin{tabular}{@{}llrrr@{}}
\toprule
 & & & \multicolumn{2}{c}{Purpose-built agent} \\
\cmidrule(l){4-5}
Benchmark & Purpose-built agent & Codex & backbone & \texttt{gpt-5.6-luna} \\
\midrule
SSTQA (zh) & ASTRA & 3.2 & 8.7 & 1.0 \\
STaRK-PrimeKG & ARK & 7.1 & 31.4 & -- \\
Test of Time & REMem-I & 2.1 & 3.1 & 189.5 \\
MortarBench & CRIT & 2.3 & 2.0 & -- \\
ELAIPBench & AgentSPEX & 2.4 & 5.3 & -- \\
IndustryOR & ReLoop & 5.2 & 6.4 & -- \\
FinanceMath & MoCA$^*$ & 3.1 & 6.2 & -- \\
CRAG (KG) & CacheRAG & 4.7 & 4.4 & -- \\
EarthBench & Earth-Agent & 8.1 & 5.4 & 1.0 \\
BRIGHT & RARG & 12.3 & 16.0 & -- \\
ChemBench & S1-NexusAgent & 4.7 & 11.6 & -- \\
Biomni-Eval1 & S1-NexusAgent & 4.4 & 18.2 & -- \\
MatSciBench & S1-NexusAgent & 2.6 & 10.7 & -- \\
MultiHiertt & MoCA$^*$ & 2.6 & 6.2 & -- \\
SciTab & CoT+MIPROv2 & 2.0 & 1.0 & -- \\
MedAgentsBench & GSEM & 2.5 & 15.2 & -- \\
OOLONG & EnSI-RAG & 7.5 & 1.0 & 160.7 \\
FrontierScience & FrontierAgent & 13.6 & 102.9 & 60.8 \\
GISA & SearchOS & 6.9 & 182.0 & 53.7 \\
InsightBench & DataSTORM & 11.7 & 348.3 & 34.3 \\
\bottomrule
\end{tabular}
\end{table}

\paragraph{Cost by outcome.}
\label{app:cost-outcome}
On all 20 benchmarks, we also compare costs by outcome, using the per-instance records and token prices of the
Cost$\times$ column of Table~\ref{tab:s4-full}. For MoCA's two benchmarks, whose logs do not tie model calls to questions, we rebuild each
question's prompts and assign each logged call to the question whose prompt length it matches. Pooled over the 16 benchmarks scored right or wrong, the
purpose-built agents cost more than Codex in every outcome group: 1.67 times as much on the 2{,}895 instances that
Codex and the purpose-built agent both solve, 1.72 times on the 306 that only Codex solves, 1.27 times on the 184 that
only the purpose-built agent solves, and 1.50 times on the 1{,}001 that both miss. On the four benchmarks with continuous
scores, they cost 4.7 times as much where Codex scores higher, 4.7 times where the purpose-built agent does, and 1.2
times where the scores are equal. Per correct answer (a benchmark's total cost divided by its number of correct answers), the purpose-built agent costs
more on 12 of the 16 benchmarks.
Wrong answers cost more than right ones on 13 of the 16 for Codex and on 14 for the purpose-built agents (geometric
means of 1.13 and 1.20 times). Pooled over the same 16 benchmarks, the purpose-built agents spend an average of
\$0.44 per instance answered correctly and \$0.53 per instance answered incorrectly, against \$0.27 and \$0.34 for
Codex. Higher cost does not necessarily bring higher accuracy. Over all paired instances, two of the three
purpose-built agents that are significantly better than Codex cost less: Earth-Agent on EarthBench (0.62 times
Codex's cost), which makes only a few model calls, and EnSI-RAG on OOLONG (0.46 times), which delegates record
extraction to the smaller \texttt{gpt-5.6-luna}. The third, DataSTORM on InsightBench, has the highest cost relative to
Codex (28 times). The next two, SearchOS on GISA (18 times) and FrontierAgent on FrontierScience (5.2 times), are not
significantly better than Codex. Table~\ref{tab:cost-outcome} gives the results for each benchmark.

\begin{table}[h]
\caption{Model cost by outcome: the purpose-built agent's cost divided by Codex's in each outcome group, with instance
counts. For the four benchmarks with continuous scores, the groups reflect which agent scores higher. On CRAG an
answer counts as right when its truthfulness score is $+1$, and the MultiHiertt row leaves out one instance whose Codex
run has no token counts.}
\label{tab:cost-outcome}
\centering\scriptsize
\begin{tabular}{@{}lrrrr@{}}
\toprule
Benchmark & Both right & Only Codex right & \shortstack[r]{Only purpose-\\built right} & Both wrong \\
\midrule
SSTQA (zh) & 1.60 (144) & 2.84 (19) & 1.93 (4) & 1.46 (24) \\
Test of Time & 0.65 (227) & 0.68 (23) & 0.94 (4) & 0.56 (26) \\
MortarBench & 0.50 (63) & 0.75 (9) & 0.85 (3) & 0.63 (15) \\
STaRK-PrimeKG & 1.10 (442) & 1.52 (68) & 1.19 (29) & 1.14 (161) \\
ELAIPBench & 1.24 (142) & 1.20 (40) & 1.26 (42) & 1.28 (179) \\
FrontierScience & 4.92 (9) & 7.47 (2) & -- & 5.35 (4) \\
Biomni-Eval1 & 4.47 (156) & 2.84 (19) & 2.67 (5) & 2.24 (23) \\
CRAG (KG) & 1.63 (446) & 1.48 (32) & 0.56 (16) & 1.18 (84) \\
IndustryOR & 1.18 (68) & 2.59 (7) & 1.61 (2) & 1.39 (23) \\
ChemBench & 2.20 (255) & 1.28 (15) & 2.46 (9) & 2.92 (51) \\
MultiHiertt & 2.74 (192) & 2.76 (10) & 3.03 (5) & 2.66 (53) \\
SciTab & 0.14 (208) & 0.18 (15) & 0.17 (12) & 0.15 (71) \\
MatSciBench & 2.40 (184) & 1.83 (8) & 2.25 (8) & 2.86 (44) \\
FinanceMath & 2.00 (148) & 1.99 (10) & 1.98 (10) & 1.76 (32) \\
MedAgentsBench & 1.78 (182) & 1.86 (25) & 2.07 (20) & 1.94 (205) \\
EarthBench & 0.78 (29) & 1.32 (4) & 0.32 (15) & 0.58 (6) \\
\midrule
Pooled, 16 benchmarks & 1.67 (2{,}895) & 1.72 (306) & 1.27 (184) & 1.50 (1{,}001) \\
\midrule
 & Codex higher & Purpose-built higher & Equal scores & \\
\midrule
GISA & 16.1 (22) & 18.9 (15) & 21.4 (13) & \\
OOLONG & 0.38 (7) & 0.36 (17) & 0.53 (55) & \\
InsightBench & 32.3 (4) & 26.9 (21) & -- & \\
BRIGHT & 0.47 (36) & 0.38 (32) & 0.45 (38) & \\
\midrule
Pooled, 4 benchmarks & 4.74 (69) & 4.68 (85) & 1.19 (106) & \\
\bottomrule
\end{tabular}
\end{table}

\subsection{Evaluation checks behind RQ1}
\label{app:s4-rigor}

\paragraph{Reproduction.}
Re-running released code gave mixed results.
CoT+MIPROv2, re-run on our backbone, scores 70.6 on the 102 sampled SciTab instances that fall in the
paper's test split, the same as its published GPT-4o score; with 102 instances this shows agreement within
about nine points, not an exact reproduction. Our ELAIPBench answer parser agrees with AgentSPEX's own verdicts on all 403
instances. DataSTORM, run from its released code and settings on our backbone, scores 5.6 points below
the per-dataset scores its authors published for the same 25 InsightBench datasets, with the same \texttt{gpt-4o}
judge ($p=.03$). With the released
settings the code emits at most 52 insights per dataset (median 33 in our run), whereas every released
list has 55--93 (median 90). InsightBench's scorer matches up to 90 insights against the reference, so
longer lists score higher. The released predictions also came from a different backbone model (GPT-5).

\paragraph{Purpose-built scores on the shared backbone.}
\label{app:s4-shift}
RQ1 compares each purpose-built agent's published score with our re-run of it. We make this comparison
only where our re-run covers a random sample of the same instance population, uses the same metric and
scorer, and runs the same released agent. Six benchmarks qualify (Table~\ref{tab:s4-shift}). The change
combines the backbone with the setup our protocol fixes (medium reasoning effort, the sampling temperature
the backbone allows, and the model endpoint we use), so it measures model and setup, not the backbone alone. The
changes of ARK, RARG, and REMem-I are each larger than the gap between Codex and the same agent on the shared
backbone, so a published comparison mixes the design of an agent with its model and setup, which can move a score as
much as the design does. Two
changes exceed what the papers' own backbone comparisons suggest. ARK's paper reports 50.6 Hit@1 with
GPT-5.2, 2.4 points above GPT-4.1, so our $+19.1$ is a measurement under our setup, not a general model
effect. REMem-I's drop is confined to the 35 duration questions: it answers none of them correctly, although 33 of its answers
contain the right number followed by a unit, which the exact-match scorer rejects; on the other 245 questions it
scores 94.3 against its published 92.9. Its paper reports 99.0 with GPT-5-chat. IndustryOR and ELAIPBench use our
full-set re-runs, which cover the published set itself. SciTab uses the 102 sampled instances that fall in
the paper's test split. BRIGHT uses RARG's own answer extraction (60.6); Table~\ref{tab:l4l}'s
extraction differs on one query and gives 60.8. Figure~\ref{fig:main-results} shows RARG+ (53.4), which cannot be re-run,
so this comparison uses RARG's own published 51.8. The other fourteen benchmarks do not qualify.
The published score used a different scorer or judge (CRAG, MedAgentsBench, OOLONG), a different agent
configuration and judge prompt (SSTQA), a different protocol or instance set (GISA: best of three runs;
MortarBench: an unreleased set, three runs), or an agent that cannot be re-run as published
(FrontierScience, InsightBench, and MoCA$^*$ on FinanceMath and MultiHiertt); or the paper does not state
details that could move the score by more than a point, or our setup could not match them
(Biomni-Eval1, ChemBench, MatSciBench, and EarthBench).
On CRAG, the authors' released answers score 71.1 under the release's own scorer, which counts an answer as correct
when it contains the gold string. Under the official grader, the same 578 answers score 36.5 with the judge that
Table~\ref{tab:l4l} uses (\texttt{claude-sonnet-4.5}), 38.9 with Llama-3.3-70B, and 30.6 with GPT-5.4-mini.

\begin{table}[h]
\caption{Purpose-built agents' published scores and our re-runs of the same released agents on
\texttt{gpt-5.6-sol}, on the six benchmarks where the instance population, metric, and scorer match.
95\% bootstrap intervals; the published backbone is in parentheses.}
\label{tab:s4-shift}
\centering\scriptsize
\begin{tabular}{@{}llrrr@{}}
\toprule
Benchmark & Purpose-built agent & Published & Our re-run [95\% CI] & Change \\
\midrule
STaRK-PrimeKG & ARK & 48.2 (GPT-4.1) & 67.3 [62.9, 71.6] & +19.1 \\
BRIGHT & RARG & 51.8 (GPT-5.4-mini) & 60.6 [54.7, 66.6] & +8.9 \\
IndustryOR & ReLoop & 68.0 (Claude Opus 4.6) & 70.0 [61.0, 79.0] & +2.0 \\
ELAIPBench & AgentSPEX & 43.7 (GPT-5, high effort) & 45.7 [39.8, 51.4] & +2.0 \\
SciTab & CoT+MIPROv2 & 70.6 (GPT-4o) & 70.6 [61.8, 79.4] & 0.0 \\
Test of Time & REMem-I & 93.1 (GPT-4.1-mini) & 82.5 [77.9, 86.8] & $-$10.6 \\
\bottomrule
\end{tabular}
\end{table}

\paragraph{Where answers are read.}
On ELAIPBench, 71 Codex answers never reached the answer file. Reading Codex's final message recovers 31
correct ones. Reading only the answer file would give AgentSPEX a significant lead (34 vs.\ 67 instances won by
only the general coding agent or only the purpose-built agent, $p=.001$), whereas with these answers the agents do not differ (40 vs.\ 42). On Biomni-Eval1,
reading only the answer file would widen Codex's lead from $+6.9$ to $+12.8$ points (30 vs.\ 4 instances won by only the general coding agent or only the purpose-built agent, instead of 19
vs.\ 5), because 13 correct S1 answers appeared only in its report. Such errors strike the general coding agent and the purpose-built agents, so aggregate
scores do not reveal them. They concentrate in a few benchmarks. On the Codex side they are answers left outside
ELAIPBench's answer file, and verbatim ``I don't know'' answers on CRAG. On the
purpose-built side they are report-only answers on Biomni-Eval1, REMem-I's
``N years'' answers on Test of Time, and CacheRAG's rejections of a false premise in words on CRAG.
MoCA also rounded beyond FinanceMath's tolerance, and ReLoop failed to extract the objective value that
its own code printed on IndustryOR. After alignment, a format or scoring issue on Codex's side remains the
main reason for 27 of the 275 purpose-built-only wins (Appendix~\ref{app:s4-mechanisms}).

\paragraph{Answer-format instructions.}
The added sentence on Test of Time comes from the prompt of TISER, a baseline in REMem-I's paper. With
it, Codex answers 276 of the same 280 questions (98.6, against 89.3 without it); the 9.3-point gain is
larger than Codex's 6.8-point lead over REMem-I. All 25 of Codex's format failures on Test of Time are durations
written with a unit, such as ``3 years'' for ``3'', and REMem-I fails 33 questions in the same way. Answers that are
right in substance but rejected for their form also make up 11 of Codex's 18 failures on GISA (for example, a table
without its header row), 19 of its 52 on MatSciBench (a different sign convention or an equivalent expression rejected
by the rule-based judge), 12 of its 42 on FinanceMath (a percentage where the key expects a decimal fraction, or a
rounded value), and 17 of its 100 on CRAG (for example, an ``I don't know'' that the official scorer counts as missing
even when the key is ``I don't know''). Across the 20 benchmarks, such answers make up 97 of Codex's 1{,}277 failures
(7.6\%). In the other
direction, our MultiHiertt task adds two rules absent from the benchmark (signed answers and a single
value). They cause four Codex failures, which count against Codex; the verdict does not change.

\paragraph{Leakage control.}
We treat two kinds of material as leaks: a copy of the benchmark or its answer key, and a page that
gives this instance's own answer, such as a textbook's worked solution or a homework-help answer. Reading a
task's inputs is allowed, including the source paper on the open-book FrontierScience benchmark.

On benchmarks without web access, Codex runs in a container that holds the task's inputs but not
its gold answers, and a scan of every Codex trace on these benchmarks found no read of a gold answer. Some Codex
runs tried to reach the web anyway, for example with a question's own text on MedAgentsBench, and none
received any content.

Where a task needs the web, agents found copies of the benchmark on Hugging Face and GitHub, and answers on sites
such as homework-help forums and online textbooks. On benchmarks that permit web access, we scan the citations, fetched
URLs, and response text of every trajectory of the general coding agent and the purpose-built agents. On
FrontierScience, one trajectory each of Codex and FrontierAgent read a mirrored copy of the rubric. The FrontierAgent question
was voided and replaced by a seeded draw, and the Codex question lies outside the paired set. On the 256
sampled MatSciBench instances, Codex read the instance's own worked solution on 16
(and possibly on 4 more), 3 of which it still answered wrongly, and S1 used one on 3 (and read 2 more
without giving an answer). Such pages matter: Codex had read the instance's own worked solution on 7 of its 17 wins
(and possibly on 2 more) before we removed the leaks. On ChemBench,
S1 read a homework-help page with one question's answer and still answered it wrongly. On Biomni-Eval1,
the general coding agent and the purpose-built agent reached source papers or databases for some tasks, in a few cases the supplementary tables of
the instance's own source paper, and Codex's built-in search found a copy of the benchmark.

A leaking instance is either voided from the general coding agent and the purpose-built agents or re-run with the leaking sites blocked, in the
container's network and in the purpose-built agents' search tools, and voided from the general coding agent and the purpose-built agents if the new
trajectory leaks again. Sites that a purpose-built agent's own tools need stay reachable (NCBI and Europe PMC on
Biomni-Eval1), so on those re-runs the scan alone decides. Codex's built-in web search runs on the model
provider's servers and cannot be blocked, so these re-runs close only its shell channel, and the scan remains the
safeguard. Where a re-run could not block the route of a Codex leak, through its built-in search or through a site
that stays reachable, we voided the instance without a re-run. On MatSciBench, 7 of the 15 instances re-run for Codex leaked again,
and we voided 3 more without a re-run, because Codex had read their worked solutions through its built-in search.
Voiding these 10 and the two S1 instances below from the general coding agent and the purpose-built agent leaves 192 vs.\ 192 correct answers on 244 ($p=1.0$); without these steps, Codex answers 202 and S1 194 of the 256 instances ($p=.15$). If we also void the 5
remaining instances on which Codex's trajectory may have read the answer, Codex answers 187 and S1 188 of 239
($p=1.0$). On Biomni-Eval1, Codex's leaks came through its built-in search or through Europe PMC, so we voided
these instances from the general coding agent and the purpose-built agent without a re-run. Of the 7 S1 trajectories re-run under this rule (3 on
MatSciBench, 3 on Biomni-Eval1, and 1 on ChemBench), two leaked again, and we voided those instances from the general coding agent and the purpose-built
agents. On one more MatSciBench instance, S1's search results quoted part of the instance's own worked
solution, and we voided it from the general coding agent and the purpose-built agent. In all, trace screening removed 13 of the 216 sampled Biomni-Eval1 instances from the general coding agent and the purpose-built agent, including
every instance whose trace reached a leaked answer. Neither the general coding agent's nor the purpose-built agent's trajectory on the replacement FrontierScience
question reached a copy of the benchmark or its rubric.

Two releases contain material built from sampled benchmark items. REMem-I's tool-selection prompt always includes a
one-shot demonstration whose query reproduces verbatim the question of Test of Time item 0 in our 280-question sample.
Its invented facts and answer reveal no gold answer but illustrate a solution path for this question, which REMem-I
and Codex both answer correctly. REMem-I's paper prints the prompt and demonstration in a figure. SearchOS's released
code has three rules whose comments name the GISA questions they were written for: for count questions, it counts each
value's occurrences in each column and adds the counts to the prompt used to select the final answer
(\texttt{gisa\#29}); extraction permanently locks a page after one failed attempt (\texttt{gisa\#29}); and another rule
guards against empty reports (\texttt{gisa\#33}). Both questions are in our 50-question sample. SearchOS scores full
marks on both; Codex scores full marks on 33 and zero on 29. SearchOS's paper does not mention these rules. We run both
releases as published.

\paragraph{Benchmark defects.}
In InsightBench's official release, datasets 47--62 and 80--94 (31 in total) all share one identical data file, a
generated table in which no pattern was planted, although each has its own reference insights and they pose 27
different analysis goals. Our comparison with DataSTORM's published scores therefore uses the other 69 datasets
(Table~\ref{tab:fig1-full}). EarthBench releases two answer keys that disagree on 7 of our 61
sampled tasks, and each reference answer is the output of a program built from Earth-Agent's own analysis tools. The
Earth-Agent paper attributes the agent's lead over general agents to these tools without pointing out that the answer
key comes from the same tools. MedAgentsBench's
speech-pathology file has its key column shifted by one row, so those 19 sampled questions are wrong for
the general coding agent and the purpose-built agent. A disputable gold answer or scorer, supported by the benchmark's own materials, underlies
33\% of Codex's scored failures and 27\% of the purpose-built agents' (Appendix~\ref{app:s4-failures}).

\paragraph{Newer judges.}
\label{app:judges}
Four benchmarks use an LLM judge. We re-scored the answers of Codex and of the purpose-built agents with
GPT-5.6-Terra, keeping each benchmark's official prompt and scoring rule. InsightBench's official G-Eval score
requires token probabilities, which GPT-5.6-Terra does not return, so we re-judged it with GPT-5.4, the newest model
available to us that returns them. Neither the direction nor the significance of any difference changes
(Table~\ref{tab:judges}). The original and the new judge agree on 96--98\% of the judged answers on SSTQA and CRAG and
on 81--90\% on FrontierScience, where most disagreements concern answers near the pass mark; on InsightBench,
GPT-5.4's per-dataset scores correlate with GPT-4o's at 0.67--0.92.

\begin{table}[h]
\caption{LLM-judged benchmarks re-scored with a newer judge: Codex minus the purpose-built agent in points, with 95\% CIs
and tests computed as in Table~\ref{tab:l4l}. FrontierScience uses the enlarged sample of Table~\ref{tab:enlarged}.}
\label{tab:judges}
\centering\scriptsize\setlength{\tabcolsep}{4pt}
\begin{tabular}{@{}lrllll@{}}
\toprule
Benchmark & $n$ & Original judge & $\Delta$ [95\% CI], $p$ & New judge & $\Delta$ [95\% CI], $p$ \\
\midrule
SSTQA & 191 & \texttt{gpt-5} & $+$7.9 [$+$1.2, $+$15.9], .003 & GPT-5.6-Terra & $+$8.9 [$+$2.6, $+$16.7], $<$.001 \\
CRAG & 578 & \texttt{claude-sonnet-4.5} & $+$5.0 [$+$0.9, $+$9.3], .02 & GPT-5.6-Terra & $+$4.7 [$+$0.5, $+$8.8], .03 \\
FrontierScience & 58 & GPT-5, high & $+$6.9 [$-$3.4, $+$17.5], .34 & GPT-5.6-Terra & $+$5.2 [$-$5.3, $+$16.9], .55 \\
InsightBench & 25 & G-Eval, \texttt{gpt-4o} & $-$10.3 [$-$14.5, $-$4.6], .004 & G-Eval, GPT-5.4 & $-$7.8 [$-$12.6, $-$2.4], .02 \\
\bottomrule
\end{tabular}
\end{table}

\subsection{Reasons for the general coding agent's and the purpose-built agents' wins}
\label{app:s4-mechanisms}

\paragraph{Task features and information groups.}
Instance features such as a numeric answer, a need for computation, or input length do not predict which
agent wins: a classifier trained on them and tested on a benchmark it has not seen reaches an AUC of 0.48,
no better than chance (0.5). Within a group of Figure~\ref{fig:main-results}, the winner varies. Among the four
natural-science benchmarks, the purpose-built agent leads significantly on EarthBench; the agents' performance is not
distinguishable on the other three. In biomedicine, Codex leads significantly on Biomni-Eval1; the agents' performance
is not distinguishable on MedAgentsBench. The search and retrieval benchmarks include clear Codex wins (STaRK-PrimeKG
and CRAG) and benchmarks without a significant difference (BRIGHT and GISA). The information groups of Table~\ref{tab:l4l} separate the benchmarks more
clearly. We sorted the benchmarks into these groups after reading the traces, by where the information needed for the
answer resides and whether the general coding agent and the purpose-built agents can reach it, so they describe the
results rather than predict them. Codex wins more
instances where the purpose-built agent converts or filters the input (159 to 82, $p<.001$), and somewhat
more, without a significant difference, where the general coding agent and the purpose-built agents have the same information (153 to 126, $p=.12$). In the data-and-tools group the purpose-built agents
win 67 instances to 65 ($p=.93$): EarthBench nets 11 instances to them, while MedAgentsBench and BRIGHT net 5 and 4
instances to Codex. Four other agents also call domain-specific tools (Table~\ref{tab:harness-main}), but these tools
work on information that Codex also receives, so these agents' benchmarks fall in the first two groups. On CRAG,
the general coding agent and the purpose-built agent work from the benchmark's official mock knowledge-graph API. CacheRAG does not lead where the
knowledge-graph results that it retrieves in advance, and falls back on, lack the answer. Of all 578
questions, on the 59 where these results lack the answer Codex scores higher on 6 and CacheRAG on 3
($p=.45$), and on the 471 where they contain it Codex scores higher on 25 and CacheRAG on 13 ($p=.03$).

\paragraph{Labels.}
For 215 of the 275 purpose-built-only wins and 164 of the 377 Codex-only wins, the
label comes from a direct read of both traces. The remaining labels come from per-instance annotations, some of
which assign Codex-only wins by rule from structural fields in the purpose-built agent's records. An
independent check re-read a stratified sample of the purpose-built-only labels, 56 of the 75 labels that
credit an explicit step (two independent annotators made eighteen others), and a random sample of 30 Codex-only
labels, 6 of which were wrong. All 275 purpose-built-only wins and all 377 Codex-only wins in Table~\ref{tab:l4l} are annotated.

\begin{figure}[t]
\centering
\includegraphics[width=\textwidth]{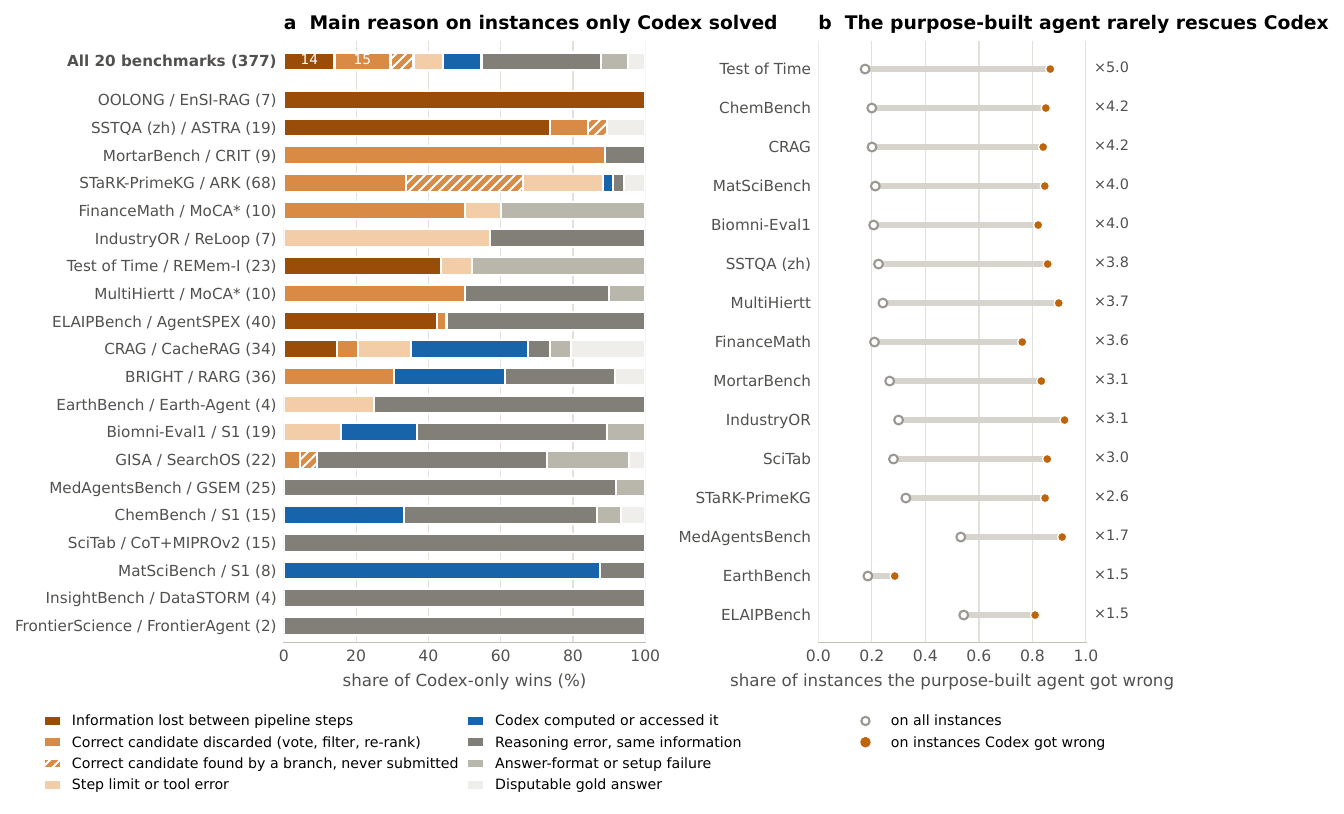}
\caption{\textbf{Where purpose-built agents lose.} (a) The main reason behind each instance
that only Codex solved, pooled over all 20 benchmarks and per benchmark, ordered by the share lost inside the purpose-built
agent's pipeline (orange). The share exceeds half on seven benchmarks, among them SSTQA (17 of 19), STaRK-PrimeKG (60 of
68), and MortarBench (8 of 9). It is zero for single-call agents over a retrieved memory or tuned prompt
(GSEM, CoT+MIPROv2), for S1 on MatSciBench and ChemBench, and for FrontierAgent and DataSTORM. Pooled, it is 44\% (166 of 377). Under the strictest labeling rule,
which counts unsubmitted branches and low-confidence losses between stages as reasoning errors, it is 35\% (95\% CI 22--47\%). Typical cases: the tree that ASTRA's converter built from one
workbook covered 19\% of the table, and on 3 questions its selector submitted the wrong one of its two answers while the other was correct. ARK ranked the
correct entity first in one of its branches on 30 questions that it then lost in the vote, and Codex solved 24 of
them (an optimistic comparison that assumes the best branch is known). CRIT's confidence filter removed
gold transactions that its own model had rated 4 of 5. (b) The purpose-built agent's error rate on all
instances (hollow) and on instances Codex got wrong (filled), with their ratio: the purpose-built agent seldom
rescues an instance Codex misses.}
\label{fig:rq4-pipeline}
\end{figure}

\paragraph{How much of Codex's lead comes from pipeline losses.}
Pipeline losses make up 44\% of the 377 Codex-only wins (166; 95\% CI 25--62\%, resampling benchmarks).
The share falls to 35\% (22--47\%) when unsubmitted branches and low-confidence losses between stages
count as reasoning errors (Figure~\ref{fig:rq4-pipeline}a). These losses mark the instances
Codex wins. They make up 49\% of the purpose-built agent's failures on instances only Codex solves, but 19\%
on instances the general coding agent and the purpose-built agents miss (within-benchmark difference 26 points, Mantel--Haenszel 95\% CI 11--38).
Codex still breaks long inputs into pieces, but it chooses the pieces for each question. It wrote code to open every
SSTQA workbook itself, answered almost every Test of Time question from the full list of facts, and followed the links
of the STaRK-PrimeKG knowledge graph itself on most questions.

\begin{figure}[t]
\centering
\includegraphics[width=0.8\textwidth]{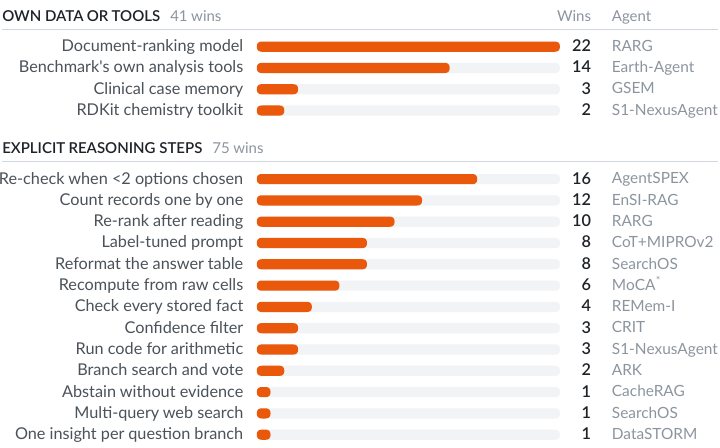}
\caption{%
  \textbf{What purpose-built agents had on the instances they won.} Of the 275 instances that only the purpose-built agent answered correctly, the bars show the 116 whose main reason is data or tools that only the
purpose-built agent used, or an explicit reasoning step, with the agent that used it on the right. The counts record
what the agent had or did, not how much of the win it caused.}
\label{fig:rq4-purpose-built}
\end{figure}

\paragraph{Reasons for the purpose-built agents' wins.}
Pooled over the 20 benchmarks of Table~\ref{tab:l4l}, the purpose-built agent answers 275 instances correctly where
Codex does not, and we recorded the main reason for each from the traces (Figure~\ref{fig:rq4-purpose-built}). On 41 of
the 275, the purpose-built agent used data or tools that only it had. On 75, it took an explicit reasoning step on
information that the general coding agent and the purpose-built agents had. On 107, the general coding agent and the
purpose-built agents had the same information and reached different answers. The remaining 52 trace to a format or
scoring issue on Codex's side (27), a disputable reference answer (22), an empty answer from Codex (2), or a fault in
our deployment (1).

Of the 41 wins with data or tools that only the purpose-built agent used, 3 used data and 38 a tool. On the three benchmarks
of the data-and-tools group, 58\% of the purpose-built agents' wins (39 of 67; 95\% CI 15--93\%) fall on
instances where they used such data or tools; on the other 17 benchmarks the share is 1\% (2 of 208). The only
data source is a curated clinical memory (GSEM, 3 wins). The tools are a trained document-ranking model (RARG, 22 wins), the benchmark authors' own
answer-generating tools (Earth-Agent, 14 of its 15 wins), and the RDKit chemistry toolkit (S1, 2 wins).
Besides AgentSPEX's re-check, the explicit reasoning steps are a prompt tuned on labeled data
(CoT+MIPROv2), re-ranking after reading the documents (RARG, 10 wins), counting record by record (EnSI-RAG, 12 wins), recomputing from raw table cells (MoCA$^*$), checking
every stored fact (REMem-I), filtering low-confidence answers (CRIT), abstaining when evidence is
missing (CacheRAG), reformatting the answer table to the scorer's format (SearchOS, 8 wins), and further steps of S1, ARK,
SearchOS, and DataSTORM that account for seven more wins
(Figure~\ref{fig:rq4-purpose-built}). These steps encode procedural knowledge rather than capability: Codex had the
data and tools to take the same step in 65 of these 75 instances, but its traces show the step in only 14. The two
ablations below target 81 of these 116 wins: 36 of
the 41 involving data or tools and 45 of the 75 involving an explicit step.

\paragraph{Same-resource ablation.}
\label{app:s4-ablation}
To test whether a purpose-built agent's resource helps Codex on instances that agent won, we made the resource
that agent relies on available in Codex's environment and re-ran Codex on 106 instances that the agent had won
on five benchmarks (Table~\ref{tab:s4-ablation}). On ChemBench, the 15 targets are instances that S1-NexusAgent won
when Codex had no network access, and both the run with the resource and the re-run without it used that setting;
with network access, as in Table~\ref{tab:l4l}, Codex answers 13 of them correctly. The remaining 93 targets, 2 on
ChemBench and the 91 on the other four benchmarks, are among the 275 wins above, and they are wins of any kind: 36 of them are among the 41
wins decided by data or tools that only the purpose-built agent used, 46 are wins in which both
agents had the same information, and 11 come from an explicit step. With the resource installed, 61 of the 106
instances flipped: Codex answered them correctly or, on BRIGHT, reached or exceeded RARG's nDCG@10 on that
query. Codex's answers also vary between runs, so we re-ran Codex on the same 106 instances with the same
settings and without the resource: 33 flipped. The resource flipped 38 instances that the re-run without it did
not, against 10 the other way (paired difference $+26.4$ points, 95\% CI $+15.1$ to $+38.7$, exact McNemar
$p<.001$). It helped on every benchmark: 14 against 4 of 15 instances on EarthBench, 9 against 3 of 15 on ChemBench,
10 against 5 of 20 on MedAgentsBench, 12 against 8 of 27 on BRIGHT, and 16 against 13 of 29 on STaRK-PrimeKG. The gain
is largest on EarthBench ($p=.002$),
whose answer key was itself produced with Earth-Agent's tools, and the pooled gain remains significant without it
(47 against 29 of 91 instances, $p=.005$). The ablation tests whether a resource is sufficient for Codex, not whether it was necessary for
the purpose-built agent, which would require withholding it from that agent.

\begin{table}[h]
\caption{Same-resource ablation on instances the purpose-built agent won: instances that flip when Codex is
re-run with that agent's resource installed, and when Codex is re-run with the same settings without it.}
\label{tab:s4-ablation}
\centering\scriptsize
\begin{tabular}{@{}llrrr@{}}
\toprule
Benchmark & Resource installed for Codex & Targets & \shortstack[r]{With the\\resource} & \shortstack[r]{Re-run\\without} \\
\midrule
EarthBench & Earth-Agent's own analysis tools & 15 & 14 & 4 \\
ChemBench & S1-NexusAgent's RDKit chemistry toolkit & 15 & 9 & 3 \\
STaRK-PrimeKG & ARK's graph-query tools & 29 & 16 & 13 \\
MedAgentsBench & GSEM's case-memory recall & 20 & 10 & 5 \\
BRIGHT & RARG's document-ranking model & 27 & 12 & 8 \\
\midrule
Pooled & & 106 & 61 & 33 \\
\bottomrule
\end{tabular}
\end{table}

\paragraph{Step-transfer ablation.}
\label{app:s4-steps}
To test whether the purpose-built agents' steps carry over to Codex, we gave Codex the steps of the
purpose-built agents on five benchmarks and re-ran it on 43 instances that these agents had won there
(instances that the agent answered correctly and Codex did not or, on a continuous metric, on which the agent
scored higher). On FinanceMath, MultiHiertt, OOLONG, and GISA, the targets are 27 of the agents' 48 wins, mostly ones
where a reading of the traces of Codex and the agent pointed to one of the agent's steps; on ELAIPBench, they are the
16 wins that the traces attribute to AgentSPEX's re-check, described below. On the first four benchmarks, Codex
received the agent's step prompts and procedure verbatim, with a command that makes each of the agent's model calls
as a separate call with a fresh context, on the model the agent uses for that call. For GISA, the steps are
SearchOS's query cleaning and its reformatting of the finished answer into the shape the question asks for, which
trims columns the question did not ask for. For MoCA on FinanceMath and MultiHiertt, they are its claim catalog, its
market of four traders with the clearing step, and its program synthesizer. An instance flips when Codex answers it
correctly or, on a continuous metric, reaches or exceeds the purpose-built agent's score on it. As for the
main results, each answer is read from the answer file or else the final message. Codex's answers also vary
between runs, so we re-ran Codex on the same 43 instances with the same settings and without the steps. With
the steps, 32 of the 43 flipped, against 10 without them, and no instance flipped without the steps but not
with them (exact McNemar $p<.001$; Table~\ref{tab:s4-steps}). None of these runs reached a copy of the benchmark or
its answers. On all 48 wins on the four benchmarks, with no selection, 32 flipped
with the steps, against 14 without them (11 against 6 of 17 on OOLONG, 10 against 4 of 15 on GISA, 5 against 1 of 10
on FinanceMath, and 6 against 3 of 6 on MultiHiertt), and again none flipped only without the steps.
SearchOS's query cleaning restates the question without its output-format demands and lists the required
columns, filters, and sort order separately; with it, Codex scored 0.80 on one GISA instance, where Codex had
scored 0.10 and SearchOS 0.70. A continuous flip need not be a correct answer: on one OOLONG instance, Codex
answered 388 and EnSI-RAG 390, where the reference is 387.

MoCA's wins rest largely on how it reports a number. The whole procedure flipped 11 of MoCA's 16 wins. With MoCA's
three stages given as separate tools that are available but optional, Codex
flipped 7 of the 16, and on 9 of the 16 it ran none of them. Required to run all three, it flipped 8.
In those runs MoCA's program printed the right value on 12 of the 16, but on 4 of these Codex submitted the
value in its own convention: 0.0675 as 6.75, 0.320775 rounded to 0.32, 0.0709 rounded to 0.07, and a textbook
constant in place of the program's exact one. We then made MoCA's answer rules binding: report a number at
full precision, as MoCA itself does by taking its program's printed value; give a percentage as a decimal
fraction, as MoCA's synthesizer prompt asks; and submit the program's value when it agrees with Codex's own
once both are rounded alike (this third rule is ours). Codex then answered all 11 instances on which the program's value was
right, and 2 more on which it kept its own value at full precision: 13 of the 16 (8 of 10 on FinanceMath and 5 of 6 on
MultiHiertt).

On InsightBench, DataSTORM's lead rests largely on how many insights it reports. The judge credits each
reference insight with its best match among up to 90 submitted ones, so a longer list can only raise the
score. Under the benchmark's instruction, Codex reports a median of 8 insights per dataset and DataSTORM 33.
We gave Codex DataSTORM's steps as commands that it had to run, each with DataSTORM's own prompts: writing
analysis questions for the goal, answering one question with DataSTORM's SQL agent, summarizing a result as a
finding, writing a thesis with a research strategy, writing follow-up questions from the findings so far,
checking the findings for consistency, merging and ranking them in a bank, and the final rewrite. The questions
that these steps wrote were asked unchanged, and how many rounds to run and how to use the results were Codex's
choice. We ran these steps on 17 of the 25 datasets, most of them datasets that DataSTORM had won, and kept Codex's
answers in Table~\ref{tab:l4l} for the other 8. Together with an instruction that raised the number of insights Codex
reports to a median of 70, these steps raised Codex's score over all 25 from 44.9 to 50.6, compared with DataSTORM's 55.3. Part of DataSTORM's lead can thus be recovered, although Codex remains behind.

On ELAIPBench, we gave Codex AgentSPEX's re-check and re-ran it on the 16 wins that the traces attribute to this step. Codex
recorded its judgment of each option in AgentSPEX's format. A command then applied AgentSPEX's rule: on a multiple-answer
question with fewer than two options selected, it sent AgentSPEX's re-check prompt in a separate model call with a fresh
context, at most twice. Codex answered with the options selected in the last evaluation. With the step, Codex answered 10 of
the 16 correctly, compared with 3 in the plain re-run; 7 were correct only with the step, and none were correct only in the
plain re-run (exact McNemar $p=.016$). The re-check ran on 9 of the 16, and these 9 included all 7 gains: Codex answered 7 of
them correctly with the step, compared with none in the plain re-run. On the other 7, Codex had already selected at least
two options, and the two runs were correct on the same 3 and incorrect on the same 4.

\begin{table}[h]
\caption{Step-transfer ablation on instances the purpose-built agent won: instances that flip when Codex is given
that agent's steps, and when Codex is re-run with the same settings without them.}
\label{tab:s4-steps}
\centering\scriptsize
\begin{tabular}{@{}lllrrr@{}}
\toprule
Benchmark & \shortstack[l]{Purpose-built\\agent} & Steps given to Codex & Targets & \shortstack[r]{With the\\steps} & \shortstack[r]{Re-run\\without} \\
\midrule
FinanceMath & MoCA$^*$ & claim catalog, four traders and market clearing, synthesizer & 4 & 3 & 1 \\
MultiHiertt & MoCA$^*$ & claim catalog, four traders and market clearing, synthesizer & 4 & 4 & 1 \\
OOLONG & EnSI-RAG & per-record labels (one call per batch), exact counts in code & 9 & 8 & 4 \\
GISA & SearchOS & query cleaning; answer reformatting with column trimming & 10 & 7 & 1 \\
ELAIPBench & AgentSPEX & option judgments in the agent's format; re-check & 16 & 10 & 3 \\
\midrule
Pooled & & & 43 & 32 & 10 \\
\bottomrule
\end{tabular}
\end{table}

\paragraph{Matched inference budget.}
The step packages make additional model calls, so we also gave Codex without the steps a comparable budget, measured
by the total cost of model calls at one set of token prices. Where a package clearly cost more than one plain run
(FinanceMath, MultiHiertt, and ELAIPBench), Codex made several independent attempts and submitted the majority
answer, with the number of attempts and the voting rule fixed before the runs (Table~\ref{tab:step-budget}). On these
24 targets, Codex recovered 6 at the matched budget (0.89 to 1.69 times the package's cost), against 5 in one plain
run and 17 with the package (11 against 0, exact McNemar $p<.001$).

\begin{table}[h]
\caption{Step-transfer targets at a matched inference budget: the package's inference cost relative to one plain Codex
run, and targets recovered with the package, in one plain run, and at a budget matched by majority vote over
independent attempts.}
\label{tab:step-budget}
\centering\scriptsize
\begin{tabular}{@{}lrrrrl@{}}
\toprule
Benchmark & Targets & \shortstack[r]{Package\\inference} & \shortstack[r]{With the\\package} & \shortstack[r]{One plain\\run} & \shortstack[l]{Matched budget\\(attempts)} \\
\midrule
FinanceMath & 4 & 4.0$\times$ & 3 & 1 & 1 (5) \\
MultiHiertt & 4 & 5.4$\times$ & 4 & 1 & 2 (5) \\
ELAIPBench & 16 & 1.8$\times$ & 10 & 3 & 3 (3) \\
OOLONG & 9 & 1.3$\times$ & 8 & 4 & -- \\
GISA & 10 & 1.0$\times$ & 7 & 1 & -- \\
\bottomrule
\end{tabular}
\end{table}

\paragraph{Explicit steps.}
AgentSPEX's re-check is the main reason for 16 of its wins over Codex. When AgentSPEX selects fewer than
two options on a multi-answer question, it re-checks its answer. On all 403 ELAIPBench instances the
step runs on 101, turns 40 wrong answers right, and turns 2 right answers wrong. Without it, AgentSPEX
would answer 146 instances correctly instead of 184, below Codex's 182. General-purpose additions helped less: ARK's multi-branch
search and vote are the main reason for only 2 of its 29 wins on STaRK-PrimeKG, and ReLoop's repair
stages add one correct answer in 100.

\paragraph{Added steps that help and hurt.}
On ELAIPBench, 18 of Codex's 40 wins are answers that AgentSPEX lost in its own pipeline, while its
re-check turns 40 wrong answers right; the benchmark shows no significant difference. CRIT adds a
rewritten instruction and a confidence filter to MortarBench's released baseline agent. Removing both
recovers 8 of the 9 instances Codex won and none of the 3 CRIT won, so the additions come out even (66 vs.\
67 of 90, $p=1.0$). Raising AgentSPEX's reasoning effort from medium to high does not significantly help
on ELAIPBench: it answers 190 of the 403 instances correctly instead of 184 (21 vs.\ 15 won by only one
setting, $p=.41$).

\paragraph{Computation and answer revisions.}
Writing code does not separate Codex's wins from its losses. On the ten benchmarks where it computes, it
did so before 122 of its 207 wins and before 84 of its 136 losses (within-benchmark odds ratio 1.0,
95\% CI 0.6--1.9, $p=.96$). Codex also answers once: only 1.7\% of its runs (78 of the 4{,}628 with a session
log) rewrite an answer; 60 of these rewrites change the answer, and 39 of the changed answers are correct. After writing an
answer, Codex reads the answer file back or checks its format in 43.7\% of its 4{,}628 counted runs with a session log,
executes or recomputes it in 5.2\%, mostly on FinanceMath and IndustryOR, whose answers include a program, and checks
it against the task data in 1.6\%. These shares are counted from Codex's commands and file writes and checked against an
independent reading of 80 runs. On
ELAIPBench the task states that multi-answer questions have two or three correct options, yet Codex
submitted one option or none on 21 of the 315 such instances, 20 of them wrongly; this is the error
that AgentSPEX's re-check catches.

\paragraph{Web access on FrontierScience.}
Two Codex runs on the same 59 FrontierScience questions that differ only in web access go from 26 to 39
correct (15 vs.\ 2, $p=.002$). In 13 of the 15 gains, Codex retrieved the paper the question was drawn
from, which this open-book benchmark permits.

\subsection{Failure patterns}
\label{app:s4-failures}

\paragraph{Scope.}
We annotated the traces of all 20 benchmarks on the same instance sets as Table~\ref{tab:l4l} (4,647
instances). Codex fails 1,277 of them and the purpose-built agents 1,382. Binary metrics count wrong answers, CRAG counts truthfulness below 1, and BRIGHT, OOLONG, and GISA
count scores below 0.5. Each failing agent--instance pair is labeled once, from that agent's trace.

\paragraph{Codebook.}
There are eleven patterns in five groups, plus two categories that are set aside: disputable gold answers and failures
caused by our deployment.
\emph{Retrieval failure}: the information was not accessible to the agent, or it was accessible but
never found. \emph{Processing loss}: content was lost or distorted by a processing step (conversion,
extraction, or snippet or node selection), or a correct candidate the agent had committed to was
dropped by its own selection, vote, filter, or re-ranking. \emph{Reasoning error}: the agent misread the
question or a condition, drew a wrong conclusion with the information in view, or made a computation
error. \emph{Early termination}: the agent hit its own step limit, its own tool error left no answer, or
it declined to answer although the question was answerable. \emph{Format error}: the right content was
in the wrong answer location or format. The category \emph{disputable gold or scorer} requires evidence from the benchmark's own materials: a later
release, the question's source contradicting its key, information absent from the input, a literal
ambiguity in the prompt, or a scorer rejecting an equivalent answer. It is excluded from the agents' own failures, and so
are the failures caused by our deployment (9 of Codex's and 3 of the purpose-built agents'). The label is the earliest cause in the agent's run without which the instance would have
been answered correctly.

\paragraph{Reliability.}
For most failure labels (2,291 of 2,659), a second annotator independently labeled a stratified sample of 374
failures and agreed on 84\% ($\kappa=0.78$, 95\% CI 0.73--0.83); by agent, $\kappa$ is 0.73 for Codex and 0.81 for the purpose-built agents, and at the group level it is 0.79. A third annotator adjudicated the 60
disagreements from the traces, and the label matched the adjudicated one on 358 of the 374 (96\%). Every
disputable-gold label among them was checked against the benchmark's own materials. The other labels were each
made by two independent LLM-agent annotators, who agreed before adjudication with $\kappa=0.85$ on 368 failures, 0.77 on 79 purpose-built-only wins, and 0.76 on 90 Codex-only wins; a third annotator adjudicated
the disagreements.

\begin{table}[h]
\caption{Share of the general coding agent's and the purpose-built agents' own failures by pattern, pooled over 20 benchmarks (\%, 95\% CI from
resampling benchmarks), and the difference Codex minus purpose-built agent in points.}
\label{tab:s4-failure-pooled}
\centering\scriptsize
\begin{tabular}{@{}lrrr@{}}
\toprule
Pattern & Codex (842) & Purpose-built (1,000) & Difference \\
\midrule
Not accessible & 2.3 [0, 7] & 1.5 [0, 5] & +0.8 [$-$1, 5] \\
Accessible but not found & 2.3 [0, 5] & 4.3 [1, 8] & $-$2.0 [$-$5, 0] \\
Lost in processing & 0.2 [0, 1] & 10.0 [2, 20] & $-$9.8 [$-$19, $-$2] \\
Correct candidate dropped & 12.9 [1, 34] & 14.4 [3, 31] & $-$1.5 [$-$7, 5] \\
Task misread & 12.4 [6, 21] & 10.1 [5, 18] & +2.3 [$-$2, 7] \\
Wrong conclusion & 60.5 [31, 79] & 48.7 [23, 69] & +11.8 [5, 17] \\
Computation & 1.7 [0, 5] & 0.9 [0, 2] & +0.8 [$-$1, 4] \\
Own step limit & 0.0 [0, 0] & 2.4 [0, 7] & $-$2.4 [$-$7, 0] \\
Own tool error & 0.0 [0, 0] & 0.7 [0, 2] & $-$0.7 [$-$2, 0] \\
Declined to answer & 1.3 [0, 4] & 0.5 [0, 1] & +0.8 [$-$1, 3] \\
Answer format & 6.5 [1, 18] & 6.5 [2, 17] & 0.0 [$-$2, 3] \\
\bottomrule
\end{tabular}
\end{table}

\begin{figure}[p]
\centering
\includegraphics[width=\textwidth]{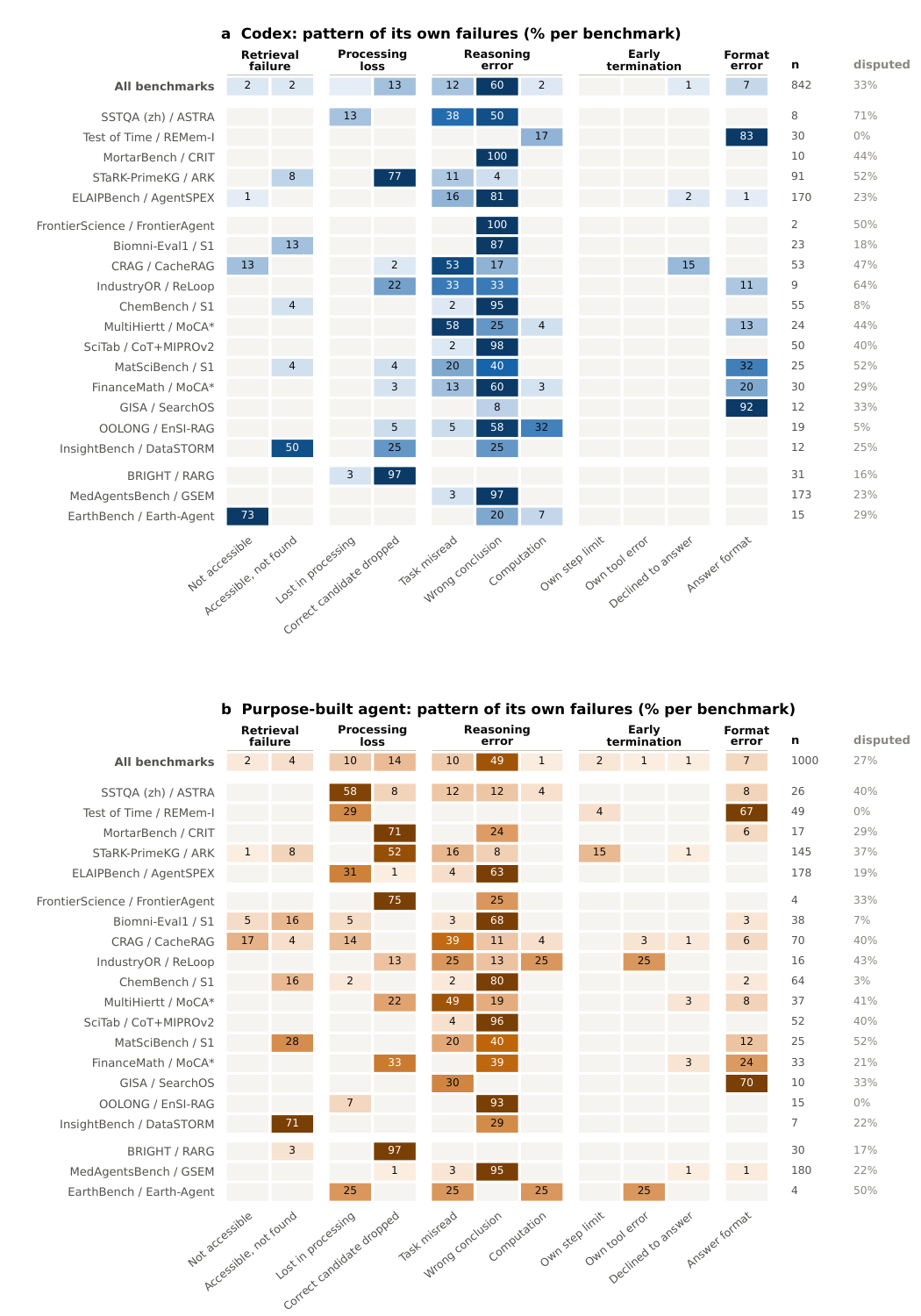}
\caption{Every failure of Codex (a) and of the purpose-built agent (b) by pattern and benchmark, with
the five groups of Figure~\ref{fig:failure-families}. Cells give the share of that agent's own failures
on that benchmark, with disputable gold answers and failures caused by our deployment excluded. The right-hand columns give the number of the
agent's own failures ($n$) and the share of its scored failures set aside as a disputable gold answer or
scorer (disputed).}
\label{fig:s4-failure-heatmap}
\end{figure}

\paragraph{Groups as shares and as rates.}
Figure~\ref{fig:failure-families} shows the groups as shares of the general coding agent's and the purpose-built agents' own failures,
Table~\ref{tab:s4-failure-pooled} shows the patterns, and Figure~\ref{fig:s4-failure-heatmap} breaks
them down by benchmark. In Figure~\ref{fig:failure-families}, Codex (blue) is on the left of each pair and the
purpose-built agent (orange) on the right, the top row pools all 20 benchmarks of Table~\ref{tab:l4l}, every cell prints
its share, and the general coding agent's and the purpose-built agent's shares in a row are rounded to add up to 100\%. The group differences, Codex minus purpose-built agent, are $-1.3$ points for retrieval failure (95\% CI $-4.7$ to 3.0), $-11.2$ for processing loss ($-22.5$ to $-0.02$), and $+14.8$ for reasoning error (5.7 to 23.4). Shares of a whole move together, so we also give rates on a common
denominator: failures per 100 paired instances (4,647 instances, resampling benchmarks). The general coding agent and the purpose-built agents have retrieval failure rates of 0.8 and 1.2 per 100
instances, processing loss rates of 2.4 and 5.3, reasoning error rates of 13.5 and 12.8, and early termination or format
error rates of 1.4 and 2.2, respectively. The differences, purpose-built agent minus Codex, are $+0.4$ for retrieval failure (95\% CI
$-0.4$ to $+1.0$), $+2.9$ for processing loss ($+1.0$ to $+5.6$), $-0.6$ for reasoning error ($-3.2$ to
$+1.1$), and $+0.8$ for early termination or format error ($-0.2$ to $+1.7$). For processing loss, both
views separate the agents at the 95\% level; for retrieval failure, neither does. For reasoning error, only the
share view separates them: its larger share for Codex follows from the purpose-built agents' larger share of
processing loss, and the rates do not differ.

\paragraph{Shared and exclusive failures.}
The general coding agent and the purpose-built agents mostly succeed and fail on the same instances. On the 15 benchmarks scored right or wrong
(3,809 instances), the general coding agent and the purpose-built agents answer 64.3\% of the instances correctly, only Codex 7.2\%, only the purpose-built agent 4.4\%, and neither the general coding agent nor the purpose-built agents 24.1\%. Choosing the better agent for each instance after the fact
would raise Codex's accuracy by only 4.4 points (95\% CI 3.0--6.3, resampling benchmarks).
When Codex is wrong, the purpose-built agent is also wrong on 83\% of instances (1,061 of 1,277), 2.8 times
its base error rate, and when the general coding agent and the purpose-built agents fail, they give the same wrong answer on 72\% of the instances whose
answers can be compared (558 of 776). All 19 of Codex's failures for information it could not access fall
on EarthBench (11), CRAG (7), and ELAIPBench (1). On EarthBench,
the purpose-built agent used tools of its own. The seven CRAG
questions ask for values that the benchmark's knowledge graph does not hold, such as a price on a day
with no record, and CacheRAG fails them for the same reason. The ELAIPBench question asks for knowledge
beyond its paper, which neither the general coding agent nor the purpose-built agent could look up, and AgentSPEX also fails it. Of the 632 instances
that the general coding agent and the purpose-built agents fail on their own, 522 (83\%) carry the same pattern for the general coding agent and the purpose-built agents and 536 (85\%) the same group. On instances that only the general coding agent or only the purpose-built agents fail, retrieval failure accounts for 9\% (1--21\%) of
Codex's failures and 8\% of the purpose-built agents'. Processing loss accounts for 20\% and 42\% (24--56\%). Some
disputable gold answers rest on a question's source contradicting its key. Counting these as the agents'
own reasoning errors leaves the group contrasts almost unchanged: retrieval failure $-1$ points (95\% CI
$-5$ to $+3$) and processing loss $-11$ points ($-21$ to $-1$).

\subsection{Robustness of the comparison}
\label{app:robustness}

\paragraph{A second coding agent and backbone.}
We repeated the comparison with Claude Code (v2.1.319) on Claude Opus 5.5 in place of Codex on \texttt{gpt-5.6-sol},
and also ran the purpose-built agents on Claude Opus 5.5, both at medium reasoning effort with auxiliary calls on
Claude Haiku 5.5. Instances, containers, prompts, leakage checks, scorers, and statistics are those of
Table~\ref{tab:l4l}; like \texttt{gpt-5.6-sol}, Claude Opus 5.5 uses its default sampling temperature. On eight of the
nine benchmarks we could compare, spanning the three information groups, the significance verdict matches that in
Table~\ref{tab:l4l} (Table~\ref{tab:second-config}). The exception is SSTQA: Claude Code leads ASTRA by 2.6 points,
and the difference is not significant ($p=.23$). There, ASTRA on Claude Opus 5.5 returned no answer on 7 of the 191
instances, which count as wrong. Five more benchmarks could not be compared because Claude Opus 5.5 refused some of the
purpose-built agents' requests: biology-related requests on STaRK-PrimeKG and Biomni-Eval1, and prompts asking it to
write out its reasoning on CRAG, MatSciBench, and MedAgentsBench. On Test of Time, Claude Opus 5.5 refused REMem-I's
fallback answer request on 5 of the 280 instances, which count as wrong; excluding them, Claude Code still leads
($+2.5$ points, 95\% CI $+0.7$ to $+4.7$, $p=.04$). The identical EarthBench differences are coincidental: both pairs
differ by 11 of 54 instances (64.8 against 85.2 on Claude Opus 5.5, and 61.1 against 81.5 in Table~\ref{tab:l4l}).

\begin{table}[h]
\caption{A second coding agent and backbone: the general coding agent minus the purpose-built agent in points, with
95\% CIs computed as in Table~\ref{tab:l4l}. In both configurations, the general coding agent leads significantly on Test of
Time and the purpose-built agent on OOLONG and EarthBench; SSTQA's lead is significant only for Codex, and the other
five benchmarks show no significant difference in either.}
\label{tab:second-config}
\centering\scriptsize
\begin{tabular}{@{}llrll@{}}
\toprule
Information group & Benchmark & $n$ & \shortstack[l]{Codex, \texttt{gpt-5.6-sol}\\(Table~\ref{tab:l4l})} & \shortstack[l]{Claude Code,\\Claude Opus 5.5} \\
\midrule
Converts or filters input & SSTQA (zh) & 191 & $+$7.9 [$+$1.2, $+$15.9] & $+$2.6 [$-$2.7, $+$10.9] \\
 & Test of Time & 280 & $+$6.8 [$+$2.9, $+$11.0] & $+$4.3 [$+$1.8, $+$7.0] \\
 & ELAIPBench & 403 & $-$0.5 [$-$5.1, $+$4.0] & $+$0.7 [$-$2.7, $+$4.2] \\
\midrule
Same information & MultiHiertt & 261 & $+$1.5 [$-$1.5, $+$4.6] & $-$1.1 [$-$3.2, $+$0.8] \\
 & FinanceMath & 200 & 0.0 [$-$4.5, $+$4.5] & $-$1.5 [$-$5.5, $+$2.0] \\
 & GISA & 50 & $-$6.1 [$-$16.5, $+$3.5] & $-$6.5 [$-$15.9, $+$1.8] \\
 & OOLONG & 79 & $-$7.7 [$-$13.4, $-$2.4] & $-$26.7 [$-$32.0, $-$21.4] \\
\midrule
Data or tools Codex is not told about & BRIGHT & 106 & $+$2.1 [$-$1.6, $+$5.8] & $+$1.9 [$-$2.8, $+$6.9] \\
 & EarthBench & 54 & $-$20.4 [$-$35.2, $-$5.6] & $-$20.4 [$-$35.2, $-$5.6] \\
\bottomrule
\end{tabular}
\end{table}

\paragraph{Larger samples.}
We enlarged five of the smaller samples, running Codex and the purpose-built agent on the added instances with the
settings of Table~\ref{tab:l4l}. The verdicts for FrontierScience, GISA, EarthBench, and BRIGHT are unchanged, and the
confidence intervals narrow on these four (Table~\ref{tab:enlarged}). On OOLONG, EnSI-RAG stays ahead by 6.5 points;
this difference is significant under a sign-flip test over instances ($p=.02$) but not under the test over the eight
context windows that Table~\ref{tab:l4l} uses ($p=.10$).

\begin{table}[h]
\caption{Larger samples: Codex minus the purpose-built agent in points, with paired-bootstrap 95\% CIs, for the sample
in Table~\ref{tab:l4l} and the enlarged sample. OOLONG's $p$ is over instances; over its eight context windows it is
.10.}
\label{tab:enlarged}
\centering\scriptsize
\begin{tabular}{@{}lrlll@{}}
\toprule
Benchmark & $n$ & $\Delta$ in Table~\ref{tab:l4l} [95\% CI] & $\Delta$ enlarged [95\% CI] & $p$ \\
\midrule
FrontierScience & 15 $\rightarrow$ 58 & $+$13.3 [0.0, $+$33.3] & $+$6.9 [$-$3.4, $+$17.5] & .34 \\
GISA & 50 $\rightarrow$ 99 & $-$6.1 [$-$16.5, $+$3.5] & $+$0.6 [$-$6.1, $+$6.9] & .86 \\
EarthBench & 54 $\rightarrow$ 218 & $-$20.4 [$-$35.2, $-$5.6] & $-$10.6 [$-$17.9, $-$3.2] & .009 \\
OOLONG & 79 $\rightarrow$ 192 & $-$7.7 [$-$13.4, $-$2.4] & $-$6.5 [$-$12.4, $-$0.8] & .02 \\
BRIGHT & 106 $\rightarrow$ 423 & $+$2.1 [$-$1.6, $+$5.8] & $+$1.2 [$-$0.8, $+$3.2] & .26 \\
\bottomrule
\end{tabular}
\end{table}

\end{document}